\PassOptionsToPackage{sort&compress}{natbib}
\documentclass[twocolumn]{fairmeta}
\setcitestyle{numbers,square,comma}
\usepackage{amsmath}
\usepackage{amssymb}
\usepackage{makecell}
\usepackage{colortbl}
\usepackage{pifont}
\usepackage{xspace}
\usepackage{adjustbox}
\usepackage{tikz}
\usetikzlibrary{arrows.meta,positioning,calc,fit,backgrounds,shapes.geometric}

\newcommand{\prov}[1]{#1}
\newcommand{\ours}{Memento\xspace}
\newcommand{\phystwin}{PhysTwin\xspace}
\newcommand{\pgrd}{PGRD\xspace}

\newcommand{\law}{\theta}
\newcommand{\state}{\bm{\delta}}
\newcommand{\vx}{\mathbf{x}}
\newcommand{\vv}{\mathbf{v}}
\newcommand{\vu}{\mathbf{u}}

\newcommand{\cO}{\mathcal{O}}
\newcommand{\cH}{\mathcal{H}}
\newcommand{\cE}{\mathcal{E}}

\newcommand{\cL}{\mathcal{L}}
\newcommand{\cP}{\mathcal{P}}

\newcommand{\sg}{\operatorname{sg}}

\definecolor{bestc}{HTML}{BFDCF2}
\definecolor{secondc}{HTML}{FBE1C6}
\newcommand{\best}[1]{\cellcolor{bestc}#1}
\newcommand{\second}[1]{\cellcolor{secondc}#1}
\newcommand{\bestbox}{{\setlength{\fboxsep}{1pt}\smash{\colorbox{bestc}{best}}}}
\newcommand{\secondbox}{{\setlength{\fboxsep}{1pt}\smash{\colorbox{secondc}{second}}}}

\definecolor{oursrow}{RGB}{232,242,252}

\renewcommand{\paragraph}[1]{\par\noindent\textbf{#1}}
\crefname{section}{Sec.}{Secs.}\Crefname{section}{Section}{Sections}
\crefname{subsection}{Sec.}{Secs.}\Crefname{subsection}{Section}{Sections}
\crefname{table}{Tab.}{Tabs.}\Crefname{table}{Table}{Tables}
\crefname{figure}{Fig.}{Figs.}\Crefname{figure}{Figure}{Figures}
\crefname{equation}{Eq.}{Eqs.}\Crefname{equation}{Equation}{Equations}

\newcommand{\ptRecCD}{3.4}
\newcommand{\ptRecTrk}{2.7}
\newcommand{\ptFutCD}{7.9}
\newcommand{\ptFutTrk}{13.1}
\newcommand{\ptRecIoU}{94.0}
\newcommand{\ptRecPSNR}{32.88}
\newcommand{\ptRecSSIM}{0.973}
\newcommand{\ptRecLPIPS}{0.020}
\newcommand{\ptFutIoU}{81.2}
\newcommand{\ptFutPSNR}{28.01}
\newcommand{\ptFutSSIM}{0.959}
\newcommand{\ptFutLPIPS}{0.039}
\newcommand{\ptRecTrkGain}{61\%}
\newcommand{\ptFutTrkGain}{13\%}
\newcommand{\pgPaperMDE}{\gdJointPaper}
\newcommand{\pgPaperCD}{\prov{1.87}}
\newcommand{\pgPaperEMD}{\prov{0.94}}
\newcommand{\pgFlagMDE}{\gdJointFlag}
\newcommand{\pgFlagCD}{\prov{3.87}}
\newcommand{\pgFlagEMD}{\prov{1.99}}
\newcommand{\pgDusterMDE}{\gdJointDuster}
\newcommand{\pgDusterCD}{\prov{2.43}}
\newcommand{\pgDusterEMD}{\prov{1.33}}
\newcommand{\pgSlothMDE}{\gdJointSloth}
\newcommand{\pgSlothCD}{\prov{2.58}}
\newcommand{\pgSlothEMD}{\prov{1.31}}
\newcommand{\pgTeddyMDE}{\gdJointTeddy}
\newcommand{\pgTeddyCD}{\prov{1.11}}
\newcommand{\pgTeddyEMD}{\prov{0.50}}
\newcommand{\pgRopeMDE}{\gdJointRope}
\newcommand{\pgRopeCD}{\prov{1.82}}
\newcommand{\pgRopeEMD}{\prov{0.93}}
\newcommand{\pgMeanMDE}{\prov{2.05}}
\newcommand{\pgMeanCD}{\prov{2.31}}
\newcommand{\pgMeanEMD}{\prov{1.19}}
\newcommand{\pgTrkMDE}{\gdJointMean}
\newcommand{\pgMDEgain}{\prov{12\%}}
\newcommand{\pgEMDgain}{\prov{13\%}}
\newcommand{\pgPaperJ}{\prov{81.1}}
\newcommand{\pgPaperF}{\prov{72.1}}
\newcommand{\pgPaperLP}{\prov{0.035}}
\newcommand{\pgFlagJ}{\prov{70.8}}
\newcommand{\pgFlagF}{\prov{44.5}}
\newcommand{\pgFlagLP}{\prov{0.065}}
\newcommand{\pgDusterJ}{\prov{74.5}}
\newcommand{\pgDusterF}{\prov{66.0}}
\newcommand{\pgDusterLP}{\prov{0.057}}
\newcommand{\pgSlothJ}{\prov{55.1}}
\newcommand{\pgSlothF}{\prov{61.9}}
\newcommand{\pgSlothLP}{\prov{0.049}}
\newcommand{\pgTeddyJ}{\prov{83.0}}
\newcommand{\pgTeddyF}{\prov{86.5}}
\newcommand{\pgTeddyLP}{\prov{0.011}}
\newcommand{\pgJgain}{\prov{5.0}}
\newcommand{\pgFgain}{\prov{9.9}}
\newcommand{\pgMeanJ}{\prov{72.7}}
\newcommand{\pgMeanF}{\prov{66.8}}
\newcommand{\pgMeanLP}{\prov{0.043}}
\newcommand{\aPZeroLiftIoU}{\prov{70.0}}
\newcommand{\aPZeroRefIoU}{\prov{88.0}}
\newcommand{\abTETPaper}{\prov{0.92}}
\newcommand{\abTETFlag}{\prov{2.51}}
\newcommand{\abTETDuster}{\prov{2.70}}
\newcommand{\abTETSloth}{\prov{2.86}}
\newcommand{\abTETTeddy}{\prov{0.88}}
\newcommand{\abTETRope}{\prov{2.03}}
\newcommand{\abTETMean}{\prov{1.98}}
\newcommand{\gdJointPaper}{\prov{1.19}}
\newcommand{\gdJointFlag}{\prov{2.62}}
\newcommand{\gdJointDuster}{\prov{2.61}}
\newcommand{\gdJointSloth}{\prov{2.98}}
\newcommand{\gdJointTeddy}{\prov{0.95}}
\newcommand{\gdJointRope}{\prov{1.97}}
\newcommand{\gdJointMean}{\prov{2.05}}
\newcommand{\abSwapPaper}{\prov{0.96}}
\newcommand{\abSwapFlag}{\prov{2.53}}
\newcommand{\abSwapDuster}{\prov{2.72}}
\newcommand{\abSwapSloth}{\prov{3.10}}
\newcommand{\abSwapTeddy}{\prov{0.89}}
\newcommand{\abSwapRope}{\prov{2.41}}
\newcommand{\abSwapMean}{\prov{2.10}}
\newcommand{\abPermPaper}{\prov{0.93}}
\newcommand{\abPermFlag}{\prov{2.54}}
\newcommand{\abPermDuster}{\prov{2.71}}
\newcommand{\abPermSloth}{\prov{3.13}}
\newcommand{\abPermTeddy}{\prov{0.79}}
\newcommand{\abPermRope}{\prov{2.52}}
\newcommand{\abPermMean}{\prov{2.10}}
\newcommand{\abMatPaper}{\prov{0.93}}
\newcommand{\abMatFlag}{\prov{2.54}}
\newcommand{\abMatDuster}{\prov{2.72}}
\newcommand{\abMatSloth}{\prov{3.12}}
\newcommand{\abMatTeddy}{\prov{0.79}}
\newcommand{\abMatRope}{\prov{2.50}}
\newcommand{\abMatMean}{\prov{2.10}}
\newcommand{\abMatRestPaper}{\prov{0.91}}
\newcommand{\abMatRestFlag}{\prov{2.52}}
\newcommand{\abMatRestDuster}{\prov{2.71}}
\newcommand{\abMatRestSloth}{\prov{2.90}}
\newcommand{\abMatRestTeddy}{\prov{0.88}}
\newcommand{\abMatRestRope}{\prov{2.26}}
\newcommand{\abMatRestMean}{\prov{2.03}}
\newcommand{\fixRestRecCD}{3.51}
\newcommand{\fixRestRecTrk}{3.37}
\newcommand{\fixRestFutCD}{8.96}
\newcommand{\fixRestFutTrk}{14.32}
\newcommand{\fixRestThirtyFutTrk}{15.7}
\newcommand{\fitBetterScenes}{14}
\newcommand{\stiffWiderScenes}{22}
\newcommand{\stiffIQRCopy}{8.81}
\newcommand{\stiffIQRFit}{3.06}
\newcommand{\rbArm}{Franka Research~3}
\newcommand{\foamReach}{\prov{1.4}}
\newcommand{\fgGsLowFirstIoU}{\prov{90.5}}
\newcommand{\fgGsLowFirstPSNR}{\prov{39.79}}
\newcommand{\fgGsLowIoU}{\prov{64.8}}
\newcommand{\fgGsLowPSNR}{\prov{26.64}}
\newcommand{\fgGsLowLP}{\prov{0.058}}
\newcommand{\fgGsHighFirstIoU}{\prov{93.3}}
\newcommand{\fgGsHighFirstPSNR}{\prov{47.40}}
\newcommand{\fgGsHighIoU}{\prov{58.5}}
\newcommand{\fgGsHighPSNR}{\prov{25.59}}
\newcommand{\fgGsHighLP}{\prov{0.064}}
\newcommand{\fgFoamAdamFirstIoU}{\prov{97.9}}
\newcommand{\fgFoamAdamFirstPSNR}{\prov{39.13}}
\newcommand{\fgFoamAdamIoU}{\prov{78.9}}
\newcommand{\fgFoamAdamPSNR}{\prov{27.00}}
\newcommand{\fgFoamAdamLP}{\prov{0.053}}
\newcommand{\fgIsoLowFirstIoU}{\prov{88.4}}
\newcommand{\fgIsoLowFirstPSNR}{\prov{37.03}}
\newcommand{\fgIsoLowIoU}{\prov{71.2}}
\newcommand{\fgIsoLowPSNR}{\prov{26.95}}
\newcommand{\fgIsoLowLP}{\prov{0.061}}
\newcommand{\fgFoamFirstIoU}{\prov{98.9}}
\newcommand{\fgFoamFirstPSNR}{\prov{41.49}}
\newcommand{\fgFoamIoU}{\prov{80.4}}
\newcommand{\fgFoamLP}{\prov{0.042}}
\newcommand{\fgFoamPSNR}{\prov{27.30}}
\newcommand{\fgFullIoU}{81.1}
\newcommand{\fgFullPSNR}{28.02}
\newcommand{\fgFullLP}{0.040}
\newcommand{\fgFoamDefIoU}{\prov{75.6}}
\newcommand{\fgParamsFoam}{417}
\newcommand{\fgParamsGs}{59}
\newcommand{\geoRecCD}{\poRecCD}
\newcommand{\geoRecTrk}{\poRecTrk}
\newcommand{\geoFutCD}{\poFutCD}
\newcommand{\geoFutTrk}{\poFutTrk}
\newcommand{\geoRecIoU}{\prov{89.3}}
\newcommand{\geoRecLP}{\prov{0.032}}
\newcommand{\geoFutIoU}{\prov{76.8}}
\newcommand{\geoFutLP}{\prov{0.051}}
\newcommand{\fgCageLowIoU}{\prov{52.4}}
\newcommand{\fgCageLowPSNR}{\prov{25.45}}
\newcommand{\fgCageLowLP}{\prov{0.080}}
\newcommand{\fgCageHighIoU}{\prov{47.5}}
\newcommand{\fgCageHighPSNR}{\prov{24.42}}
\newcommand{\fgCageHighLP}{\prov{0.095}}
\newcommand{\trOnlyPaper}{\prov{0.93}}
\newcommand{\trOnlyFlag}{\prov{2.54}}
\newcommand{\trOnlyDuster}{\prov{2.72}}
\newcommand{\trOnlySloth}{\prov{3.12}}
\newcommand{\trOnlyTeddy}{\prov{0.79}}
\newcommand{\trOnlyRope}{\prov{2.49}}
\newcommand{\trOnlyMean}{\prov{2.10}}
\newcommand{\pgBestDyn}{\prov{14}}
\newcommand{\pgBestApp}{\prov{13}}
\newcommand{\pgLPgain}{\prov{19\%}}
\newcommand{\fgFoamDefPSNR}{\prov{26.13}}
\newcommand{\fgFoamDefLP}{\prov{0.073}}
\newcommand{\ctTeddy}{\prov{3.16}}
\newcommand{\ctSloth}{\prov{3.07}}
\newcommand{\poRecCD}{3.76}
\newcommand{\poRecTrk}{2.69}
\newcommand{\poFutCD}{7.94}
\newcommand{\poFutTrk}{12.63}
\newcommand{\agreeGap}{5}
\newcommand{\lenSpreadMin}{3}
\newcommand{\lenSpreadMax}{13\%}
\newcommand{\ablDMFut}{16.57}
\newcommand{\ablDMBase}{15.44}
\newcommand{\ablDMGain}{1.1}
\newcommand{\ablDMEpochs}{80}
\newcommand{\pgsPaperMDE}{\prov{1.24}}
\newcommand{\pgsPaperCD}{\prov{1.94}}
\newcommand{\pgsPaperEMD}{\prov{0.97}}
\newcommand{\pgsPaperJ}{\prov{80.9}}
\newcommand{\pgsPaperF}{\prov{73.0}}
\newcommand{\pgsPaperLP}{\prov{0.034}}
\newcommand{\pgsFlagMDE}{\prov{2.56}}
\newcommand{\pgsFlagCD}{\prov{3.75}}
\newcommand{\pgsFlagEMD}{\prov{1.92}}
\newcommand{\pgsFlagJ}{\prov{71.7}}
\newcommand{\pgsFlagF}{\prov{45.7}}
\newcommand{\pgsFlagLP}{\prov{0.062}}
\newcommand{\pgsDusterMDE}{\prov{2.30}}
\newcommand{\pgsDusterCD}{\prov{2.24}}
\newcommand{\pgsDusterEMD}{\prov{1.22}}
\newcommand{\pgsDusterJ}{\prov{76.2}}
\newcommand{\pgsDusterF}{\prov{69.3}}
\newcommand{\pgsDusterLP}{\prov{0.056}}
\newcommand{\pgsSlothMDE}{\prov{3.46}}
\newcommand{\pgsSlothCD}{\prov{2.97}}
\newcommand{\pgsSlothEMD}{\prov{1.56}}
\newcommand{\pgsSlothJ}{\prov{51.4}}
\newcommand{\pgsSlothF}{\prov{58.8}}
\newcommand{\pgsSlothLP}{\prov{0.052}}
\newcommand{\pgsTeddyMDE}{\prov{0.89}}
\newcommand{\pgsTeddyCD}{\prov{1.05}}
\newcommand{\pgsTeddyEMD}{\prov{0.47}}
\newcommand{\pgsTeddyJ}{\prov{83.2}}
\newcommand{\pgsTeddyF}{\prov{87.2}}
\newcommand{\pgsTeddyLP}{\prov{0.011}}
\newcommand{\pgsRopeMDE}{\prov{1.88}}
\newcommand{\pgsRopeCD}{\prov{1.91}}
\newcommand{\pgsRopeEMD}{\prov{0.99}}
\newcommand{\rwEpisodes}{1000}
\newcommand{\rwK}{8}
\newcommand{\rwSuccThr}{3\,cm}
\newcommand{\rwCDOurs}{3.4}
\newcommand{\rwEMDOurs}{4.3}
\newcommand{\rwSuccOurs}{56}
\newcommand{\rwColorW}{5\,cm}
\newcommand{\rwCDNoMom}{3.5}
\newcommand{\rwEMDNoMom}{4.4}
\newcommand{\rwSuccNoMom}{52}
\newcommand{\rwImgOnePT}{4.1}
\newcommand{\rwImgThreePT}{3.2}
\newcommand{\rwCDPT}{4.1}
\newcommand{\rwEMDPT}{4.9}
\newcommand{\rwSuccPT}{51}
\newcommand{\rwImgOnePG}{5.0}
\newcommand{\rwImgThreePG}{4.0}
\newcommand{\rwCDPG}{4.3}
\newcommand{\rwEMDPG}{5.3}
\newcommand{\rwSuccPG}{40}
\newcommand{\rwImgOneNoMom}{3.4}
\newcommand{\rwImgThreeNoMom}{2.7}
\newcommand{\rwImgOneOurs}{3.3}
\newcommand{\rwImgThreeOurs}{2.6}
\newcommand{\stiffWiderP}{10^{-6}}
\newcommand{\rwsd}[1]{$_{#1}$}
\newcommand{\rwImgOneNoPol}{3.4}
\newcommand{\rwImgThreeNoPol}{2.5}
\newcommand{\rwCDNoPol}{3.8}
\newcommand{\rwEMDNoPol}{5.0}
\newcommand{\rwSuccNoPol}{44}
\newcommand{\psPaper}{\prov{0.87}}
\newcommand{\psFlag}{\prov{2.14}}
\newcommand{\psDuster}{\prov{1.73}}
\newcommand{\psSloth}{\prov{2.80}}
\newcommand{\psTeddy}{\prov{0.89}}
\newcommand{\psRope}{\prov{1.97}}
\newcommand{\psMean}{\prov{1.74}}
\newcommand{\psClips}{\prov{81}}
\newcommand{\psEMD}{\prov{0.96}}
\newcommand{\psBandEarlyAll}{\prov{40}}
\newcommand{\psBandEarlySwL}{\prov{40}}
\newcommand{\psBandEarlySwH}{\prov{25}}
\newcommand{\psBandEarlySwap}{\prov{23}}
\newcommand{\psLifeEarly}{\prov{40\%}}
\newcommand{\psLifeLate}{\prov{16\%}}
\newcommand{\psLifeEarlyClips}{\prov{106}}
\newcommand{\psLifeLateClips}{\prov{73}}
\newcommand{\psLifeEarlyP}{10^{-17}}
\newcommand{\psLifeLateP}{\prov{10^{-4}}}
\newcommand{\psMeanTTT}{\prov{1.74}}
\newcommand{\psHoldZero}{\prov{14.7}}
\newcommand{\psHoldOurs}{\prov{9.0}}
\newcommand{\psHoldClips}{\prov{95}}
\newcommand{\psHoldCorr}{\prov{0.83}}
\newcommand{\psAgreeLowMin}{\prov{0.09}}
\newcommand{\psAgreeLowMax}{\prov{0.77}}
\newcommand{\psAgreeHighMin}{\prov{0.02}}
\newcommand{\psAgreeHighMax}{\prov{0.24}}
\newcommand{\psStateRMS}{\prov{0.8\%}}
\newcommand{\psNoRestPaper}{\prov{0.89}}
\newcommand{\psNoRestFlag}{\prov{2.51}}
\newcommand{\psNoRestDuster}{\prov{1.96}}
\newcommand{\psNoRestSloth}{\prov{3.12}}
\newcommand{\psNoRestTeddy}{\prov{1.63}}
\newcommand{\psNoRestRope}{\prov{2.51}}
\newcommand{\psNoRestMean}{\prov{2.10}}
\newcommand{\psCopyPaper}{\prov{0.98}}
\newcommand{\psCopyFlag}{\prov{2.52}}
\newcommand{\psCopyDuster}{\prov{1.90}}
\newcommand{\psCopySloth}{\prov{2.91}}
\newcommand{\psCopyTeddy}{\prov{0.95}}
\newcommand{\psCopyRope}{\prov{1.91}}
\newcommand{\psCopyMean}{\prov{1.86}}
\newcommand{\psKOnePaper}{\prov{1.18}}
\newcommand{\psKOneFlag}{\prov{2.53}}
\newcommand{\psKOneDuster}{\prov{3.83}}
\newcommand{\psKOneSloth}{\prov{3.71}}
\newcommand{\psKOneTeddy}{\prov{1.01}}
\newcommand{\psKOneRope}{\prov{2.59}}
\newcommand{\psKOneMean}{\prov{2.48}}
\newcommand{\psKOneNoStatePaper}{\prov{1.39}}
\newcommand{\psKOneNoStateFlag}{\prov{2.69}}
\newcommand{\psKOneNoStateDuster}{\prov{5.06}}
\newcommand{\psKOneNoStateSloth}{\prov{5.27}}
\newcommand{\psKOneNoStateTeddy}{\prov{3.96}}
\newcommand{\psKOneNoStateRope}{\prov{2.86}}
\newcommand{\psKOneNoStateMean}{\prov{3.54}}
\newcommand{\psKOneCopyPaper}{\prov{1.01}}
\newcommand{\psKOneCopyFlag}{\prov{2.54}}
\newcommand{\psKOneCopyDuster}{\prov{2.81}}
\newcommand{\psKOneCopySloth}{\prov{3.30}}
\newcommand{\psKOneCopyTeddy}{\prov{0.76}}
\newcommand{\psKOneCopyRope}{\prov{2.64}}
\newcommand{\psKOneCopyMean}{\prov{2.18}}
\newcommand{\psTrOnlyPaper}{\prov{0.96}}
\newcommand{\psTrOnlyFlag}{\prov{2.38}}
\newcommand{\psTrOnlyDuster}{\prov{1.90}}
\newcommand{\psTrOnlySloth}{\prov{3.34}}
\newcommand{\psTrOnlyTeddy}{\prov{0.94}}
\newcommand{\psTrOnlyRope}{\prov{3.67}}
\newcommand{\psTrOnlyMean}{\prov{2.20}}
\newcommand{\psSwapPaper}{\prov{0.99}}
\newcommand{\psSwapFlag}{\prov{2.21}}
\newcommand{\psSwapDuster}{\prov{1.89}}
\newcommand{\psSwapSloth}{\prov{3.18}}
\newcommand{\psSwapTeddy}{\prov{0.94}}
\newcommand{\psSwapRope}{\prov{2.84}}
\newcommand{\psSwapMean}{\prov{2.01}}
\newcommand{\psBandLowPaper}{\prov{0.95}}
\newcommand{\psBandLowFlag}{\prov{2.34}}
\newcommand{\psBandLowDuster}{\prov{1.88}}
\newcommand{\psBandLowSloth}{\prov{3.32}}
\newcommand{\psBandLowTeddy}{\prov{0.91}}
\newcommand{\psBandLowRope}{\prov{3.66}}
\newcommand{\psBandLowMean}{\prov{2.18}}
\newcommand{\psBandHighPaper}{\prov{0.87}}
\newcommand{\psBandHighFlag}{\prov{2.14}}
\newcommand{\psBandHighDuster}{\prov{1.73}}
\newcommand{\psBandHighSloth}{\prov{2.81}}
\newcommand{\psBandHighTeddy}{\prov{0.89}}
\newcommand{\psBandHighRope}{\prov{2.05}}
\newcommand{\psBandHighMean}{\prov{1.75}}
\newcommand{\psBandSwLPaper}{\prov{0.86}}
\newcommand{\psBandSwLFlag}{\prov{2.15}}
\newcommand{\psBandSwLDuster}{\prov{1.74}}
\newcommand{\psBandSwLSloth}{\prov{2.82}}
\newcommand{\psBandSwLTeddy}{\prov{0.88}}
\newcommand{\psBandSwLRope}{\prov{2.01}}
\newcommand{\psBandSwLMean}{\prov{1.74}}
\newcommand{\psBandSwHPaper}{\prov{0.97}}
\newcommand{\psBandSwHFlag}{\prov{2.23}}
\newcommand{\psBandSwHDuster}{\prov{1.87}}
\newcommand{\psBandSwHSloth}{\prov{3.16}}
\newcommand{\psBandSwHTeddy}{\prov{0.91}}
\newcommand{\psBandSwHRope}{\prov{2.70}}
\newcommand{\psBandSwHMean}{\prov{1.97}}
\newcommand{\psNoRestGain}{\prov{21\%}}
\newcommand{\psCopyWholeGain}{\prov{6.6\%}}
\newcommand{\psCopyWholeClips}{\prov{78}}
\newcommand{\psCopyWholeP}{\prov{0.0004}}
\newcommand{\psCopyEarlyLoss}{\prov{3.0\%}}
\newcommand{\psCopyEarlyP}{\prov{0.055}}
\newcommand{\psCopyLateGain}{\prov{7.6\%}}
\newcommand{\psCopyLateP}{\prov{0.0008}}
\newcommand{\psKOneNoRestObjects}{\prov{all six}}
\newcommand{\psSweepSmoothSF}{\prov{4}}
\newcommand{\psSweepRandSF}{\prov{0}}
\newcommand{\psSweepSmoothAll}{\prov{14}}
\newcommand{\psSweepRandAll}{\prov{3}}
\newcommand{\isPaper}{\prov{0.87}}
\newcommand{\isFlag}{\prov{2.23}}
\newcommand{\isDuster}{\prov{1.79}}
\newcommand{\isSloth}{\prov{2.84}}
\newcommand{\isTeddy}{\prov{1.07}}
\newcommand{\isRope}{\prov{2.34}}
\newcommand{\isMean}{\prov{1.86}}
\newcommand{\isWholeP}{\prov{0.0002}}
\newcommand{\isEarlyGain}{\prov{9.3\%}}
\newcommand{\isEarlyClips}{\prov{79}}
\newcommand{\isEarlyP}{\prov{0.0001}}
\newcommand{\isCopyGain}{\prov{0.3\%}}
\newcommand{\isCopyClips}{\prov{68}}
\newcommand{\isCopyP}{\prov{0.16}}
\newcommand{\isWholeClips}{\prov{75}}
\newcommand{\rwCDPolOnly}{3.9}
\newcommand{\rwEMDPolOnly}{5.0}
\newcommand{\rwSuccPolOnly}{46}
\newcommand{\psNoRestClips}{\prov{91}}
\newcommand{\hoMDEOurs}{2.70}
\newcommand{\hoMDENoMom}{2.90}
\newcommand{\hoMDEPT}{3.01}
\newcommand{\hoMDEPG}{3.74}
\newcommand{\hoCDOurs}{2.6}
\newcommand{\hoCDNoMom}{2.8}
\newcommand{\hoCDPT}{3.0}
\newcommand{\hoCDPG}{3.6}
\newcommand{\rwGoalsObj}{30}
\newcommand{\rwGoals}{90}
\newcommand{\coPaper}{0.98}
\newcommand{\coFlag}{2.47}
\newcommand{\coDuster}{2.11}
\newcommand{\coSloth}{2.79}
\newcommand{\coTeddy}{0.99}
\newcommand{\coRope}{2.06}
\newcommand{\coMean}{1.90}
\newcommand{\coCopyP}{0.78}
\newcommand{\rwCDRule}{8.2}
\newcommand{\rwEMDRule}{9.6}
\newcommand{\rwSuccRule}{16}
\newcommand{\coMementoTenClips}{82}
\newcommand{\coMementoTenP}{0.0001}
\newcommand{\stiffRatioCopy}{6{,}700}
\newcommand{\stiffRatioFit}{21}
\newcommand{\pgStiffOurs}{3.4}
\newcommand{\pgStiffCopy}{8.9}
\newcommand{\pgStiffWider}{five}

\title{Memento: Separating the Object from the Moment in Deformable Digital Twins}

\author[1,2,*]{Xinying Guo}
\author[1,*]{Yuhang Han}
\author[2]{Ying Sun}
\author[1,\dagger]{Jianfei Yang}

\affiliation[1]{MARS Lab, Nanyang Technological University}
\affiliation[2]{A*STAR Institute of Advanced Intelligence and Computing}

\contribution[*]{Equal contribution}
\contribution[\dagger]{Corresponding author}

\abstract{
A recording of a deformable object shows more than the object. Its first frame also holds a moment: the pull of a grasp, the weight that presses it onto a table, the creases of earlier handling.
Digital twins store this moment in the object: a twin that copies its rest shape from the first frame matches the observed surface more closely than one that fits its own, yet learns a stiffness scattered over orders of magnitude.
We present \ours, a twin that separates the object from the moment. Every quantity is learned for the span over which it stays fixed: a law of how appearance follows deformation shared across objects, the material for all interactions of an object, and the rest shape, contacts and initial look for one interaction, read from its first frames. A Power Foam bound to the simulated matter renders the twin.
One method leads two benchmarks, cutting the best published tracking error on \phystwin by \ptRecTrkGain{} in reconstruction and \ptFutTrkGain{} in prediction, and the error on \pgrd by \pgMDEgain{}, and renders stretching and cutting beyond any recording.
Kept apart, the moment leaves a cleaner object, of more uniform stiffness on both benchmarks, while one rest-shape correction for all interactions stores their moments in the object and predicts every object worse. The correction of one interaction is spring-scale detail that fades over seconds. The object lasts: the twin plays with it without recordings. On a real robot, a policy trained on this play proposes actions that the twin imagines: on three new objects, it imagines closer to reality than \phystwin and \pgrd even without this correction, and with the moment re-taken reaches the most goals.%

}

\correspondence{Jianfei Yang at \email{jianfei.yang@ntu.edu.sg}}
\metadata[Project page]{\href{https://gxyes.github.io/memento}{\texttt{https://gxyes.github.io/memento}}}
\metadata[Code]{\href{https://github.com/gxyes/memento}{\texttt{https://github.com/gxyes/memento}}}

\titlespacing*{\section}{0pt}{9pt plus 3pt minus 1pt}{3pt plus 1pt}
\titlespacing*{\subsection}{0pt}{7pt plus 2pt minus 1pt}{2pt plus 1pt}
\AtBeginDocument{\setlength{\abovedisplayskip}{5pt plus 2pt minus 2pt}\setlength{\belowdisplayskip}{5pt plus 2pt minus 2pt}}

\begin{document}

\maketitle

\begin{figure*}[t]
\centering
\includegraphics[width=\textwidth]{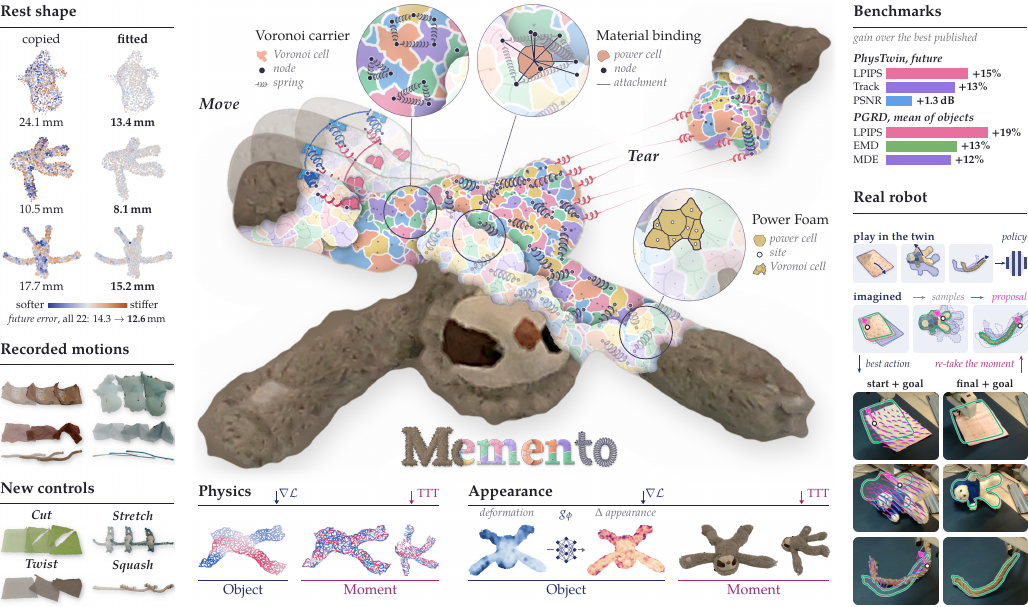}
\caption{\textbf{\ours learns the object once and takes the moment anew in every interaction.} Center, one twin peeled into power cells, Voronoi cells and springs, with a simulated tear. Below, training learns what interactions share ($\nabla\mathcal{L}$), and each interaction refines its moment by test-time training (TTT). Left, copying the first frame as rest shape scatters the stiffness and raises the mean future error (\cref{fig:evidence}, physics trained from points); below, renders of recorded motions and of new controls. Right, our gain over the best published value (\cref{tab:main}) and the twin as a world model (\cref{sec:exp_robot}).}
\label{fig:teaser}
\end{figure*}

\section{Introduction}
\label{sec:intro}

Lift a plush toy by one arm in front of RGB-D cameras. The first frame shows the toy, and with it the pull of the hand, the weight that presses its back onto the table and the creases left by earlier handling. Next time, all of these will differ, the toy will not. Digital twins of deformable objects are built from such recordings of hands or robots handling cloth, ropes and plush toys~\cite{jiang2025phystwin,zhang2025pgnd,zhang2024gsdynamics}, and they serve robot planning~\cite{zhang2025pgnd,patel2026pgrd} and policy evaluation~\cite{zhang2025realtosimeval}. A twin is useful when it predicts and renders interactions it has never seen, so it has to tell the object (what all interactions share) from the moment (what holds for one interaction alone).

\begin{figure}[t]
\centering
\includegraphics[width=\linewidth]{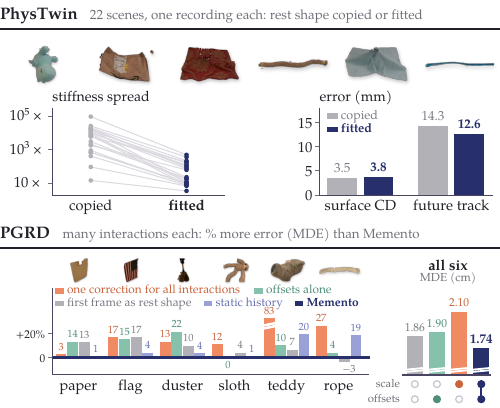}
\caption{\textbf{The moment stored in the object.} \phystwin, 22 scenes: the first frame copied as rest shape widens the stiffness spread (third over first quartile) on every scene, and fits the surface more closely (surface CD) but tracks the future worse. \pgrd, physics from points: MDE above \ours for one correction for all interactions, offsets alone, the first frame as rest shape, and a static history (first frame repeated); right, MDE (cm) with scale and offsets off or on. \ours errs less on \psNoRestClips, \coMementoTenClips, \psCopyWholeClips{} and \isWholeClips{} of 120 clips, in order.}
\label{fig:evidence}
\end{figure}

Physical twins built from video~\cite{jiang2025phystwin,zhang2025pgnd,patel2026pgrd} copy the first frame into the rest lengths of the simulator~\cite{zhong2024springgaus,jiang2025phystwin,patel2026pgrd} and into the shapes of the render primitives~\cite{jiang2025phystwin,zhang2024gsdynamics} as if it showed the object at rest. Where hands load the object in that frame, what the copy gets wrong has nowhere to go but into the parameters of the object. Over the 22 scenes of \phystwin, our twin with rest lengths copied from the first frame fits the observed surface more closely than with fitted rest lengths, yet it learns a stiffness that scatters more widely on every scene, and tracks the future worse (\fixRestFutTrk{} against \poFutTrk{}\,mm, trained from points alone, \cref{fig:teaser,fig:evidence}). Gaussians fitted longer to the first frame repeat the pattern in appearance: they render it better, the future worse (\cref{sec:exp_app}).

The quantities of a twin stay fixed over different spans: the law of how appearance follows deformation over all objects, the material over all interactions of one object, the rest shape, the contacts and the initial look over one interaction, and the positions over one step.
We present \ours (\cref{fig:teaser,fig:overview}), a twin that learns each quantity once for the span over which it stays fixed, in physics and appearance.
Its material is identified from coarse to fine, down to every spring. The rest lengths of an interaction are those of its first frame, corrected by a per-spring scale that all interactions share and by its own offsets, which are refined through the simulator with the material fixed, in training as in testing; its contacts are read from where the object rests on the table.
Instead of primitives shaped by the first frame, a Power Foam~\cite{govindarajan2026powerfoam} bound to the cells of the simulator rebuilds its geometry from the simulated matter at every step. A learned optimizer reads the initial look of each interaction, and one law shared by all objects changes it as the matter deforms.

A single method leads all compared methods in physics and appearance on two kinds of benchmark, identification from one recording on \phystwin~\cite{jiang2025phystwin} and dynamics learned from many interactions on \pgrd~\cite{patel2026pgrd}. PGND~\cite{zhang2025pgnd}, built for the second, falls far behind on the first (\cref{tab:main}).

Kept apart, the moment leaves a cleaner object, as \pgrd shows, where an object is seen in many interactions (\cref{fig:evidence,fig:bands}). With the first frame copied, the learned stiffness is again wider, on \pgStiffWider{} of six objects, and the future is predicted worse. One correction for all interactions stores their moments in the object: with the shared scale alone, every object errs more than under \ours, by \psNoRestGain{} in the mean. The offsets are fine detail: they act at the scale of single springs, their smooth part partly recurs across interactions, and their effect fades: against zero offsets at test time, they remove \psLifeEarly{} of the error in the first 0.6\,s, \psLifeLate{} after 2.4\,s.

What outlives the moment is the object, with which the twin plays without a recording, and a goal-conditioned policy~\cite{singh2026defflow} trained only on this play proposes actions. On a real robot, the twin re-takes the moment from what the cameras see, imagines candidate actions, and the robot executes the one imagined closest to the goal. On a new rope, towel and plush bear, the twin imagines closer to what happens than \phystwin and \pgrd already with zero rest offsets, and with the re-taken moment it reaches the most goals (\cref{sec:exp_robot}).

The main contributions are:
\begin{itemize}
\setlength\itemsep{0pt}
\item We show that copying the first frame absorbs its moment into the object, scattering the material, and that the rest offsets act at the scale of single springs and fade.
\item We introduce \ours, which learns every quantity, in physics and appearance, for the span over which it stays fixed, and renders the twin with a material-bound Power Foam.
\item With one method, we lead every metric of \phystwin and \pgrd, in physics and appearance: the best published tracking error falls by 12--61\% and LPIPS by 15--20\%. %
\item On a real robot, the twin serves as a world model: it imagines the actions that a policy trained on its play proposes.
\end{itemize}

\section{Related Work}
\label{sec:related}

\paragraph{Physical twins from video.}
Differentiable simulators identify materials from images, radiance fields and Gaussians~\cite{bhat2003cloth,hu2020difftaichi,hu2019chainqueen,du2021diffpd,li2023pacnerf,chen2022virtualelastic,zhang2024physdreamer,cai2024gic}. \phystwin~\cite{jiang2025phystwin} fits a spring-mass model~\cite{zhong2024springgaus} to one video and renders it with Gaussians that follow the springs, and follow-up work refines its material, graph and training~\cite{neuspring2026,matphys2026,physpring2026,bendtwin2026,aim2026,deformmaster2026,physreal2026,physcore2026,boxtwin2026,realsimloop2026}. All take rest lengths and render primitives from the first frame.

\paragraph{Dynamics learned from many interactions.}
Graph and particle networks~\cite{li2019dpinet,shi2022robocraft,zhang2024adaptigraph,zhang2024gsdynamics,zhang2025pgnd} and neural simulators~\cite{soma2026,zhang2026physldm} learn deformable dynamics from many interactions and serve model-based planning~\cite{shi2022robocraft,zhang2025pgnd}. \pgrd~\cite{patel2026pgrd} adds a neural velocity residual to a spring-mass model with rest lengths copied from the first frame of each clip, which copies the moment of each clip. Particle world models also rank sampled actions~\cite{huang2026pointworld}, and DefFlow~\cite{singh2026defflow} learns to shape deformable objects into goal point clouds from episodes scripted in hand-built simulators. We train such a policy in each twin and adopt its goal-shaping task.

\paragraph{Identification across experiments and adaptation at test time.}
System identification from multiple experiments separates the parameters common to all from those of each~\cite{ljung1999system}. Test-time training adapts a model to each test sample~\cite{sun2020ttt,wang2025tttvideo,sun2024learning}, meta-learning runs this inner loop during training~\cite{finn2017maml,nichol2018reptile}, learned optimizers amortize it~\cite{andrychowicz2016learning,li2017learningtooptimize,amos2023amortized,chen2024g3r,liu2025quicksplat}. \ours adapts rest offsets through a simulator with the material fixed, in training and testing.

\paragraph{Rest shapes from loaded observations.}
Inverse statics~\cite{twigg2011sagfree,chen2014asymptotic,hsu2022twostage,derouetjourdan2013inversehair,ly2018inverseshell,govindjee1996inverse,gee2010prestressing} computes the rest shape under which an object of known material matches a shape observed under load, or also its material~\cite{li2024diffavatar,wang2015deformation}, from one image~\cite{guo2024physcompatible} or under gravity~\cite{wada2025mphygs}. \ours corrects the rest shape of each interaction from its first frames, with fixed material.

\paragraph{Rendering deformable matter.}
Physical twins fit Gaussians~\cite{kerbl20233dgs} to the first frame and carry them with the simulated body~\cite{jiang2025phystwin,zhang2025pgnd,patel2026pgrd}, stretch them with the deformation gradient $F$~\cite{xie2024physgaussian,zhang2024physdreamer} or embed them in a mesh or cage~\cite{zheng2024physavatar,jiang2024vrgs,gao2024meshgs}, and PhysConvex simulates deformable convex primitives~\cite{wang2026physconvex}. Radiant Foam~\cite{govindarajan2025radiantfoam} ray-traces a Voronoi diagram and Power Foam~\cite{govindarajan2026powerfoam} a bounded power diagram~\cite{taveira2026scalablevoronoi,taveira2026vorotracing}, and the concurrent PowerSim~\cite{nguyen2026powersim} moves and scales the cells of a static foam with MPM. \ours binds a Power Foam to its sparse spring network, trains both end to end, and adds an initial look per interaction and a shared appearance law.

\section{Method}
\label{sec:method}

\begin{figure*}[t]
\centering
\includegraphics[width=\textwidth]{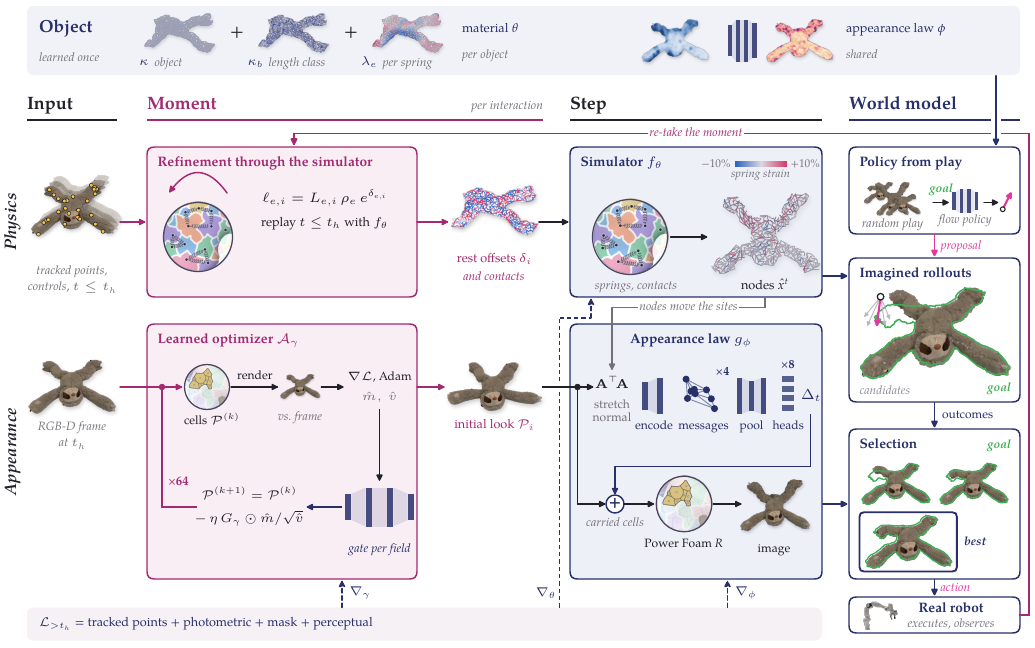}
\caption{\textbf{Overview of \ours.} Object: the material $\law$ of one object (an object-wide value, one per class of spring length and one per spring) and the appearance law $\phi$ of all objects are learned once. Moment: from the first frames of an interaction, the rest offsets are refined through the simulator with $\law$ fixed, the contacts read from the footprint, and the learned optimizer $\mathcal{A}_\gamma$ gates 64 render-and-compare Adam steps to read the initial look. Step: the simulator moves the nodes, the nodes move the sites, the law $g_\phi$ corrects the look of the cells from their deformation, and the rebuilt Power Foam renders the image. World model: a policy trained on play of the object alone proposes an action, the twin imagines the outcomes of candidate actions in shape and color, the robot executes the one closest to the goal, and from its frames the twin re-takes the moment (\cref{sec:method_wm}). Training updates $\law$, $\phi$ and $\gamma$ from the loss on later frames.}
\label{fig:overview}
\end{figure*}

\subsection{Object and Moment}
\label{sec:method_problem}

We observe an object in one or several interactions.
Interaction $i$ provides tracked surface points $\cO^t_i$ and images $I^t_i$ from multi-view RGB-D frames and a control signal $\vu^t_i$, the pose of a hand or a gripper.
A twin receives as its history $\cH_i = \{\cO^t_i, I^t_i\}_{t_0 \le t \le t_h}$ the frames from the first, $t_0$, to the frame $t_h$ at which its simulation starts, together with the controls, and predicts points and images after $t_h$ by
\begin{equation}
\big(\hat{\vx}^{t+1}_i, \hat{\vv}^{t+1}_i\big) = f_{\law,\state_i,\mathcal{C}_i}\big(\hat{\vx}^t_i, \hat{\vv}^t_i, \vu^t_i\big),
\quad
\hat{I}^t_i = R_{\phi,\cP_i}\big(\hat{\vx}^t_i\big),
\label{eq:twin}
\end{equation}
where $f$ is a differentiable simulator with material $\law$, rest offsets $\state_i$ and contacts $\mathcal{C}_i$, $R$ a differentiable renderer with appearance law $\phi$ and initial look $\cP_i$.

\ours sorts the unknowns of \cref{eq:twin} by the span over which they stay fixed (\cref{fig:overview}), as in system identification from multiple experiments~\cite{ljung1999system}. The appearance law $\phi$ is shared by all objects and the material $\law$ by all interactions of one object. The \emph{moment} of an interaction is what stays fixed within it and differs between interactions: its rest offsets $\state_i$, contacts $\mathcal{C}_i$ and initial look $\cP_i$. They describe the object as the interaction finds it: its shape under the loads of the grasp and the table, and its look. The shared quantities are learned once, the moment from the history of each interaction, in training and testing. With one recording, as on \phystwin, a rest length per spring (\cref{eq:rest}) is fitted with the material.

\subsection{Physics}
\label{sec:method_physics}
\label{sec:method_ttt}

\paragraph{Simulator.}
Following~\cite{zhong2024springgaus,jiang2025phystwin}, the simulator is a spring-mass system on a \emph{carrier} of nodes, cells and springs, which we construct as a Voronoi decomposition of the matter. About 1{,}000 nodes $\{\mathbf{n}_a\}$ are sampled from the observed matter $\Omega$ of one reference interaction, and node $a$ represents the cell
\begin{equation}
V_a = \big\{\mathbf{p}\in\Omega : d_\Omega(\mathbf{p},\mathbf{n}_a) \le d_\Omega(\mathbf{p},\mathbf{n}_b)\ \ \forall b\big\},
\label{eq:voronoi}
\end{equation}
where $d_\Omega$ is a geodesic or Euclidean distance (\cref{sec:s_impl}).
Node masses come from the matter of their cells, and springs $\cE$ connect nearby cells. All interactions of an object share this carrier, registered into each first frame~\cite{sorkine2007arap,oquab2024dinov2}, and we integrate with semi-implicit Euler in Warp~\cite{warp2022}, with hands as springs, grippers as rigid grasps and the table as contact.

\paragraph{Material from coarse to fine.}
The material $\law$ comprises the stiffness, damping and rest scale of every spring, the mass of every node and the global contact parameters. Each spring field $q \in \{k, c, \rho\}$ is parameterized from coarse to fine,
\begin{equation}
\log q_e = \log q^{0} + \kappa^{q} + \kappa^{q}_{b(e)} + \lambda^{q}_e,
\label{eq:material}
\end{equation}
with an initial value $q^0$, an object-wide value $\kappa^q$, a value $\kappa^q_{b}$ per class of springs of similar length and a value $\lambda^q_e$ per spring; a node mass has no class value.

\paragraph{Rest shape of an interaction.}
\label{sec:method_state}
The rest length of spring $e$ in interaction $i$ is
\begin{equation}
\ell_{e,i} = L_{e,i}\, \rho_e(\law)\, \exp(\delta_{e,i}),
\label{eq:rest}
\end{equation}
where $L_{e,i}$ is its length in the first frame of the interaction, $\rho_e$ the rest scale of the material, and $\delta_{e,i}$ the rest offset of the interaction. The offsets, free per spring and fixed within the interaction, correct the first frame from what the start of the motion reveals. Each interaction thus keeps its first frame as reference, which $\rho$ corrects alike in all interactions and $\state_i$ in this one. The experiments compare three variants: the \emph{first frame as rest shape}, as in \phystwin and \pgrd ($\rho = 1$, $\state_i = \mathbf{0}$), \emph{one correction for all interactions} ($\state_i = \mathbf{0}$) and \emph{offsets alone} ($\rho = 1$). The contacts $\mathcal{C}_i$ belong to the moment as well: the nodes on which the object rests at $t_h$, its footprint, receive a contact radius (\cref{sec:s_impl}).

\paragraph{Refinement through the simulator.}
With the material fixed, the offsets are refined by test-time training~\cite{sun2020ttt} through the simulator: starting at zero, they minimize
\begin{equation}
\cL_{\le t_h}(\state_i) = \sum_{t_0 < t \le t_h} d\big(\hat{\vx}^t_i, \cO^t_i\big) + \beta\, \state_i^{\top}(\mu \mathbf{I} + \mathbf{L}_\cE)\, \state_i,
\label{eq:ttt}
\end{equation}
where $d$ is the geometric training loss on the replayed history and $\mathbf{L}_\cE$ the Laplacian of the line graph of the springs, a weak smoothness prior ($\beta = 10^{-6}$, $\mu = 10^{-3}$). The ridge $\mu$ shrinks the offsets and leaves what all interactions share to the rest scale $\rho$.
Ten passes over the 0.2\,s history on \pgrd, with one Adam step at each frame after $t_0$, give the offsets $\mathcal{Q}_\law(\cH_i)$ as a Polyak average~\cite{polyak1992acceleration} (\cref{sec:s_impl}). Training interactions receive their offsets in the same way, so the material is trained with offsets obtained as at test time.

\subsection{Material-Bound Power Foam}
\label{sec:method_foam}
\label{sec:method_decomp}

\begin{figure}[t]
\centering
\includegraphics[width=\linewidth]{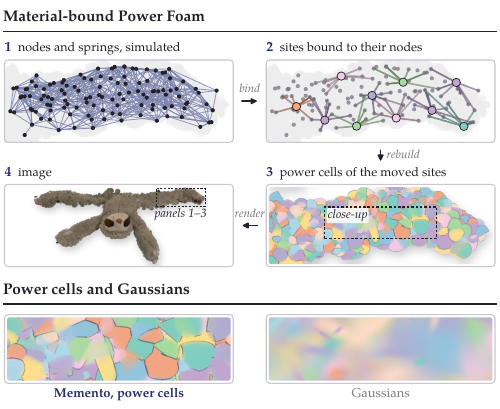}
\caption{\textbf{Material-bound Power Foam.} The pulled arm of the sloth in a synthetic stretch. Top: nodes joined by springs move (1), each site follows its nodes (2), and the power diagram of the moved sites is rebuilt (3, one color per cell) and rendered (4). Bottom: the cells partition the arm, while as many Gaussians carried by the same nodes overlap and smear.}
\label{fig:binding}
\end{figure}

Render primitives shaped by the first frame copy its moment into appearance, as copied rest lengths do in physics. A Power Foam~\cite{govindarajan2026powerfoam} represents a volume by a bounded power diagram~\cite{aurenhammer1987power}, which gives each site $j$ a radius $r_j$ besides its center $\mathbf{c}_j$: the cell of site $j$ holds the points whose power distance $\|\vx-\mathbf{c}_j\|^2 - r_j^2$ is non-positive and smallest among all sites. Its geometry is thus a function of its sites: when they move, every face follows. We bind such a foam to the sparse carrier (\cref{fig:binding}): \ours places up to 6{,}000 sites on the surface observed at $t_h$, each power cell belongs to the Voronoi cell that contains its site; the Voronoi cell carries mass and forces, the power cell density and color.

\paragraph{Material attachment.}
Each site $j$ attaches to its eight nearest nodes $\mathcal{N}_j$, its support, taken from its own Voronoi cell and the cells within two hops of it on the carrier graph, with partition-of-unity Gaussian weights $w_{jk}$ of the distances at $t_h$. Attachments thus follow the carrier graph rather than the ambient space, so a site moves with the matter it belongs to, even next to another limb (\cref{fig:binding}, step 2), and when springs break, it keeps only the support nodes still connected to it.

\paragraph{Drift-free transport.}
A site moves with the weighted center of its support at $t$ and turns by the proper rotation $\mathbf{R}^t_j$ closest to the weighted cross-covariance $\mathbf{A}^t_j$ of shape matching~\cite{muller2005meshless} between the support at $t_h$ and at $t$ (\cref{eq:covariance}). Its position is a function of the current nodes and the initial state alone, so transport does not drift and reproduces rigid motions exactly.

\paragraph{Rebuilt diagram.}
At every rendered frame, we rebuild the bounded power diagram of the moved sites. Its cells partition the union of their overlapping balls, so the surface stays closed under the stretches we test, whereas carried Gaussians keep their first-frame shapes and overlap or tear apart (\cref{fig:binding}, bottom, \cref{fig:foam}). Each cell is volume-rendered in closed form as in~\cite{govindarajan2026powerfoam}, and its faces are piecewise differentiable functions of the sites, so the gradient of a pixel flows to the sites, to the nodes and through the simulator to the material.

\begin{table*}[t]
\centering
\caption{\textbf{Comparison with the state of the art.} \ours: physics and appearance trained jointly. Left: \phystwin~\cite{jiang2025phystwin}, CD and tracking error in mm. Right: \pgrd benchmark~\cite{patel2026pgrd}, MDE, CD and EMD in cm over six objects, $\mathcal{J}$, $\mathcal{F}$ in \% and LPIPS over the five with images. Spring-mass baselines as in~\cite{patel2026pgrd}, others as published. $^{a}$\,As evaluated in~\cite{aim2026}. $^{b}$\,Without the teddy. $^{c}$\,Material and rest lengths fitted together on the first 70\% of each scene (\cref{sec:method_problem}). Best and second best: \bestbox{}, \secondbox{}.}
\label{tab:main}
\scriptsize
\setlength{\tabcolsep}{1.0pt}
\resizebox{\textwidth}{!}{%
\begin{tabular}[t]{l cccccc cccccc}
\toprule
\multicolumn{13}{c}{\phystwin} \\
\cmidrule(lr){1-13}
& \multicolumn{6}{c}{Reconstruction} & \multicolumn{6}{c}{Future prediction} \\
\cmidrule(lr){2-7}\cmidrule(lr){8-13}
Method & CD$\downarrow$ & Track$\downarrow$ & IoU$\uparrow$ & PSNR$\uparrow$ & SSIM$\uparrow$ & LPIPS$\downarrow$ & CD$\downarrow$ & Track$\downarrow$ & IoU$\uparrow$ & PSNR$\uparrow$ & SSIM$\uparrow$ & LPIPS$\downarrow$ \\
\midrule
Spring-Gaus~\cite{zhong2024springgaus} & 41 & 50 & 57.6 & 23.45 & 0.928 & 0.102 & 62 & 94 & 46.4 & 22.49 & 0.924 & 0.113 \\
GS-Dynamics~\cite{zhang2024gsdynamics} & 14 & 22 & 72.1 & 26.26 & 0.940 & 0.052 & 41 & 70 & 49.8 & 22.54 & 0.924 & 0.097 \\
\phystwin~\cite{jiang2025phystwin} & 5.3 & 9.0 & 84.4 & 28.21 & 0.945 & 0.034 & 11.6 & 22.0 & 72.5 & 25.62 & 0.941 & 0.055 \\
PGND~\cite{zhang2025pgnd}$^{a}$ & 9 & 13 & 82.1 & 28.23 & 0.949 & 0.033 & 24 & 44 & 60.3 & 24.43 & 0.938 & 0.069 \\
PhysWorld~\cite{physworld2025} & -- & -- & -- & -- & -- & -- & 10 & 21 & 73.3 & 25.94 & 0.941 & 0.055 \\
PhySPRING~\cite{physpring2026} & 4.4 & 8.0 & 85.3 & 28.91 & 0.950 & 0.028 & 9.6 & 19.7 & 72.6 & 26.24 & 0.945 & 0.049 \\
NeuSpring~\cite{neuspring2026} & \second{4.3} & 7.7 & 86.2 & 28.66 & 0.947 & 0.031 & 8.7 & 17.5 & 75.9 & 26.36 & 0.944 & 0.049 \\
MatPhys~\cite{matphys2026} & 6 & 9 & 84.1 & 28.38 & 0.943 & 0.036 & \second{8} & \second{15} & \second{79.8} & \second{26.72} & \second{0.946} & \second{0.046} \\
AIM~\cite{aim2026} & 6 & \second{7} & \second{87.0} & \second{29.47} & \second{0.952} & \second{0.025} & 14 & 20 & 69.8 & 25.92 & 0.943 & 0.055 \\
\midrule
\textbf{\ours}$^{c}$ & \best{\ptRecCD} & \best{\ptRecTrk} & \best{\ptRecIoU} & \best{\ptRecPSNR} & \best{\ptRecSSIM} & \best{\ptRecLPIPS} & \best{\ptFutCD} & \best{\ptFutTrk} & \best{\ptFutIoU} & \best{\ptFutPSNR} & \best{\ptFutSSIM} & \best{\ptFutLPIPS} \\
\bottomrule
\end{tabular}\hspace{8pt}
\begin{tabular}[t]{l ccc ccc}
\toprule
\multicolumn{7}{c}{\pgrd} \\
\cmidrule(lr){1-7}
& \multicolumn{3}{c}{Dynamics} & \multicolumn{3}{c}{Appearance} \\
\cmidrule(lr){2-4}\cmidrule(lr){5-7}
Method & MDE$\downarrow$ & CD$\downarrow$ & EMD$\downarrow$ & $\mathcal{J}\uparrow$ & $\mathcal{F}\uparrow$ & LPIPS$\downarrow$ \\
\midrule
Spring-mass & 4.20 & 4.67 & 2.57 & 57.6 & 45.2 & 0.064 \\
MPM~\cite{stomakhin2013mpmsnow}$^{b}$ & 11.86 & 11.36 & 8.28 & 48.6 & 43.4 & 0.075 \\
GS-Dynamics~\cite{zhang2024gsdynamics} & 8.95 & 12.70 & 6.05 & 54.0 & 45.8 & 0.067 \\
PGND~\cite{zhang2025pgnd} & 3.00 & 3.00 & 1.53 & 64.5 & 52.3 & 0.058 \\
Diff.\ spring-mass & 3.50 & 3.77 & 2.15 & 60.4 & 47.5 & 0.058 \\
\pgrd~\cite{patel2026pgrd} & \second{2.33} & \second{2.60} & \second{1.37} & \second{67.7} & \second{56.9} & \second{0.053} \\
\multicolumn{7}{c}{} \\
\multicolumn{7}{c}{} \\
\multicolumn{7}{c}{} \\
\midrule
\textbf{\ours} & \best{\pgMeanMDE} & \best{\pgMeanCD} & \best{\pgMeanEMD} & \best{\pgMeanJ} & \best{\pgMeanF} & \best{\pgMeanLP} \\
\bottomrule
\end{tabular}}
\end{table*}

\subsection{Initial Look and Appearance Law}
\label{sec:method_app}

\paragraph{Initial look of an interaction.}
The look of an object at the start belongs to the moment, since lighting, creases and the visible side change between interactions. A learned optimizer~\cite{chen2024g3r,liu2025quicksplat} reads it from the RGB-D frame at $t_h$: starting from power cells lifted from this frame, it takes 64 render-and-compare steps of Adam, each scaled by a gate $G_\gamma$ computed from gradient statistics and the step index, and returns $\cP_i = \mathcal{A}_\gamma(\cH_i)$. The gates start at one, and the prediction loss trains them through all 64 steps (\cref{sec:s_appearance}).

\paragraph{Appearance law.}
One law, shared by all objects, corrects the texture, density, radius, orientation and position of every cell as the simulated matter deforms, which reproduces effects such as the shading of a fold or the thinning of a stretched print,
\begin{equation}
\Delta_j(t) = g_\phi\big(\hat{\vx}^t, \cP_i\big)_j - g_\phi\big(\hat{\vx}^{t_h}, \cP_i\big)_j .
\label{eq:law}
\end{equation}
The network $g_\phi$ has four message-passing blocks over the neighbor graph of the cells and eight heads, four for texture (\cref{fig:overview}). Its inputs are, per cell, the deformation of its support in the frame of the cell ($\mathbf{A}^{t\top}_j\mathbf{A}^t_j$, \cref{eq:covariance}), the stretch and the affine-fit residual of the support (all frame-indifferent~\cite{truesdell2004nonlinear}) and the cell normal, the only one in the world frame. The corrections vanish at $t_h$, and those of position are bounded by the support radius, so the cell geometry of every step is the rebuilt diagram of the matter up to a bounded shift.

\subsection{Joint Training}
\label{sec:method_joint}
The material $\law$, the appearance law $\phi$ and the optimizer weights $\gamma$ minimize the prediction error on the moments that the refinement returns,
\begin{equation}
\min_{\law,\phi,\gamma}\ \sum_i \cL_{>t_h}\big(\law, \sg[\mathcal{Q}_\law(\cH_i)], \phi, \mathcal{A}_\gamma(\cH_i)\big),
\label{eq:outer}
\end{equation}
where $\sg$ is the stop-gradient operator and $\cL_{>t_h}$ combines a geometric loss on the tracked points with photometric, mask and perceptual losses on the images.
With the stop-gradient, training through the physical refinement is first-order~\cite{finn2017maml,nichol2018reptile}, while appearance gradients pass through the 64 optimizer steps.
We update after every frame with gradients truncated to it and the state carried over, so every update sees the accumulated error at constant memory.

\subsection{The Twin as a World Model}
\label{sec:method_wm}
With the pose of a gripper as its control $\vu^t$, \cref{eq:twin} predicts the points and images of an object under any sequence of actions: the twin is an action-conditioned world model with a 3D state. A robot uses the twin twice: to learn a policy on the object and to imagine from the moment (\cref{fig:overview}, right).

\paragraph{Policy from play.}
The object alone suffices for play: from its carrier, placed where the object rests, with the rest scale of its material and zero offsets, the twin plays episodes of random grasp-and-move actions, whose later states serve as goals in hindsight~\cite{andrychowicz2017her,lynch2020play}. On this play we train a goal-conditioned policy on Point Transformer V3~\cite{wu2024ptv3} that predicts point flow, as DefFlow~\cite{singh2026defflow} does: it reads the twin's nodes with their colors and displacements to the goal, and predicts the grasp and where the action moves every node.

\paragraph{Re-taking the moment.}
The policy knows the object, not the moment of the real one. Before every action, the twin registers to the frames since the gripper last opened, in which the object settles, and re-takes the moment from them as from a recorded history; the material stays fixed.

\paragraph{Imagination.}
For a goal point cloud, the policy proposes an action. The twin imagines candidates, half around the proposal and half by a goal-directed rule that moves a far point toward the goal, each for one action from the re-taken moment, and scores every outcome by its distance to the goal in position and color. The robot executes the best.

\section{Experiments}
\label{sec:experiments}

\subsection{Experimental Setup}
\label{sec:exp_setup}

\paragraph{Benchmarks.}
\phystwin~\cite{jiang2025phystwin} contains 22 scenes, one recording each, in which hands stretch, lift and push cloth, ropes, plush toys and a package before three RGB-D cameras. A twin is identified on the first 70\% of a scene, which it reproduces from frame $t_h{=}0$ (reconstruction), and predicts the rest (future prediction).
The \pgrd benchmark~\cite{patel2026pgrd} contains six objects (paper, flag, duster, sloth, teddy, rope) that a gripper manipulates before four RGB-D cameras, in 100 training clips per object (48 for the teddy) and 20 test clips of 4\,s (120 frames, 2\,s overlap), each an interaction. A model receives frames 0, 3 and $t_h{=}6$ and is scored on 37 predicted frames.

\paragraph{Metrics.}
We use the official evaluation of \phystwin and the metrics of the \pgrd benchmark: the mean distance error (MDE) of 1000 tracked points, the Chamfer distance (CD, both directions summed), the earth mover's distance (EMD), and region and contour accuracy $\mathcal{J}$, $\mathcal{F}$~\cite{perazzi2016davis} and LPIPS~\cite{zhang2018lpips} on camera~1. All $p$-values are paired Wilcoxon tests.

\paragraph{Models.}
\Cref{tab:main} reports physics and appearance trained jointly (the \pgrd rope, without images, from points), the carrier registered to each test clip from its own history. The analyses of \cref{sec:exp_moment,sec:exp_freq} train the physics from points alone (10 epochs on \pgrd) and register each clip from the preceding clip (\cref{sec:s_impl}); each variant changes one setting (\cref{sec:s_moment}). On \pgrd, points alone give \psMeanTTT{}\,cm (\cref{fig:evidence}), the joint model \pgMeanMDE{}\,cm with either registration (\cref{tab:main}, \cref{sec:s_choices}).

\subsection{Comparison with the State of the Art}
\label{sec:exp_main}

\paragraph{\phystwin.}
\ours leads all twelve metrics of \cref{tab:main}. It lowers the best published tracking error from 7 to \ptRecTrk{}\,mm in reconstruction and from 15 to \ptFutTrk{}\,mm in future prediction, and raises the IoU from 87.0 to \ptRecIoU{} and from 79.8 to \ptFutIoU{} (\cref{fig:foam}, top, and \cref{fig:s_recorded}).
Identification and rest shape both contribute. With rest lengths still copied from the first frame, our identification of the object from points reaches a future tracking error of \fixRestFutTrk{}\,mm against the 22.0\,mm of \phystwin in \cref{tab:main}; damping and mass per spring and node, which \phystwin keeps global, contribute \ablDMGain{}\,mm (\cref{sec:s_sota}). Fitting the rest lengths lowers it to \poFutTrk{}\,mm (\cref{sec:exp_moment}); trained jointly with its appearance, the twin of \cref{tab:main} tracks at \ptFutTrk{}\,mm. Against \phystwin as released, its future IoU is higher on 16 of the 22 scenes (\cref{fig:s_recorded}).

\paragraph{\pgrd benchmark.}
Against \pgrd~\cite{patel2026pgrd}, the strongest published method, \ours lowers the mean MDE from 2.33 to \pgMeanMDE{}\,cm and the EMD by \pgEMDgain{}, raises $\mathcal{J}$ and $\mathcal{F}$ by \pgJgain{} and \pgFgain{} points and lowers LPIPS by \pgLPgain{}. \pgrd also copies the rest lengths of every clip from its first frame. The gain has two sources: the object (an identified material in place of a learned velocity residual, a foam bound to the matter) and the moment, kept out of the object (\cref{sec:exp_moment}). \ours is best in \pgBestDyn{} of 18 per-object dynamics entries and \pgBestApp{} of 15 appearance entries (\cref{tab:s_pgrd3d,tab:s_pgrdimg}).

\subsection{Object and Moment}
\label{sec:exp_moment}
\label{sec:exp_state}

This section changes only how the rest lengths of \cref{eq:rest} are set, and measures what keeping the moment apart does to the object and to prediction.

\paragraph{One correction for all interactions.}
Trained and tested with the shared rest scale $\rho$ alone, without offsets, \ours on \pgrd errs more on all six objects, \psNoRestMean{} against \psMeanTTT{}\,cm (\psNoRestGain{}, \cref{fig:evidence}), and on average more than with the first frame copied (\psCopyMean{}\,cm). A shared correction stores the training moments in the object, where a test interaction inherits them. Offsets alone bring nothing over the copy either (\coMean{}\,cm, \cref{fig:evidence}): the two corrections work together. Trained on one clip alone, the shared rest scale absorbs that clip's moment, and the copy then predicts the test clips best (\cref{tab:s_reference}).

\paragraph{The first frame as rest shape.}
On \pgrd, the copied first frame predicts worse than \ours, over a whole clip on \psCopyWholeClips{} of 120 clips (\psCopyMean{} against \psMeanTTT{}\,cm, $p{=}\psCopyWholeP$; \cref{tab:s_reference}), and learns a wider stiffness on \pgStiffWider{} of the six objects (median quartile ratio \pgStiffCopy{} against \pgStiffOurs{}, \cref{sec:s_moment}). The copy, whose springs start at rest, is level with \ours for the first 0.6\,s; \ours leads from then on, by 7 to 9\% (\cref{sec:s_moment}). On \phystwin, the copied twin fits the observed surface more closely, tracks the future worse (\fixRestFutTrk{} against \poFutTrk{}\,mm on average, \cref{tab:s_fixrest}), and its per-spring stiffness spreads wider on all \stiffWiderScenes{} scenes (median quartile ratio \stiffRatioCopy{} against \stiffRatioFit{}, $p{<}\stiffWiderP$, \cref{fig:evidence}): the material makes up for a loaded frame taken as rest.

\begin{figure}[t]
\centering
\includegraphics[width=\linewidth]{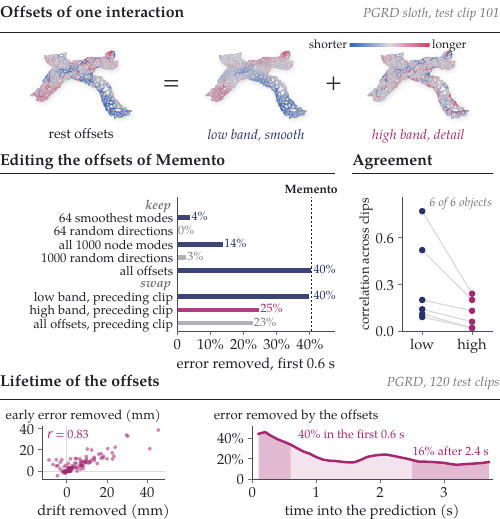}
\caption{\textbf{The rest offsets act at the scale of single springs and fade} (\pgrd, physics from points). Top: the offsets of one test clip as the sum of their low band (64 smoothest eigenmodes of the carrier graph) and high band. Middle: error of the first 0.6\,s that edited offsets remove against zero offsets (120 test clips), and median correlation of each band between training clips sharing no frames. Bottom: per clip, drift and early error removed by the offsets, and error removed at every scored frame.}
\label{fig:bands}
\end{figure}

\paragraph{Balance and lifetime.}
The offsets are small, \psStateRMS{} RMS of a rest length. Simulated for 0.2\,s from its first frame with the gripper held still, the twin drifts by \psHoldZero{}\,mm with zero offsets (rest scale kept) and by \psHoldOurs{}\,mm with them: the offsets remove two fifths of the imbalance left by the shared scale. The offsets lower the early error of a clip in proportion to the drift they remove ($r{=}\psHoldCorr$ over the 120 test clips, \cref{fig:bands}). Their effect fades: against the same twin with zero offsets, they remove \psLifeEarly{} of the error of the first 0.6\,s, on \psLifeEarlyClips{} of 120 clips ($p{<}\psLifeEarlyP$), and \psLifeLate{} of the error after 2.4\,s (\cref{tab:s_life}). Balance alone is not enough: offsets refined on a static history, the first frame repeated with the gripper held still as in inverse statics, predict worse (\isMean{} against \psMeanTTT{}\,cm, $p{=}\isWholeP$, \cref{tab:s_reference}). \Cref{sec:exp_freq} asks which part of the offsets carries to another interaction.

\subsection{Spatial Structure of the Rest Offsets}
\label{sec:exp_freq}
\label{sec:exp_object}

\begin{figure*}[t]
\centering
\includegraphics[width=0.955\textwidth]{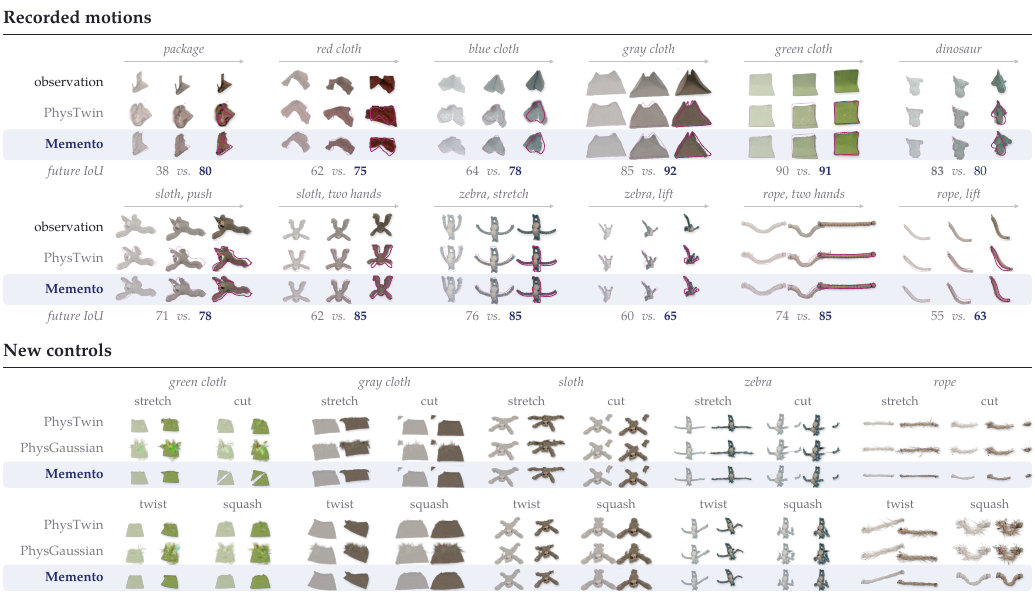}
\caption{\textbf{Beyond the recordings.} Top, future frames of twelve \phystwin scenes by \phystwin~\cite{jiang2025phystwin} and \ours, with observed silhouettes (magenta) and their future IoUs. Below, new controls: each motion rendered as in \phystwin, as in PhysGaussian~\cite{xie2024physgaussian} and by \ours.}
\label{fig:foam}
\end{figure*}

\paragraph{Bands.}
We project the offsets on the $K$ smoothest eigenmodes of the carrier graph (node modes averaged over a spring's ends) and edit them at test time (\cref{fig:bands}). In the first 0.6\,s, the offsets remove \psBandEarlyAll{}\% of the error, the 64 smoothest modes alone \psSweepSmoothSF{}\% and all 1000 node modes \psSweepSmoothAll{}\%, against \psSweepRandSF{}\% and \psSweepRandAll{}\% for random subspaces of these sizes (\cref{sec:s_freq}): the smooth part counts for more than its size, yet most of the effect lies at the scale of single springs. With these 64 modes as low band and the rest as high band, replacing only the low band by that of the preceding clip (2\,s overlap) still removes \psBandEarlySwL{}\%, whereas replacing the high band or all offsets removes \psBandEarlySwH{}\% and \psBandEarlySwap{}\%: two fifths of the gain is this clip's detail.

\paragraph{Agreement across interactions.}
Between training clips that share no frames, the median correlation of the low band is \psAgreeLowMin{} to \psAgreeLowMax{} over the objects, against \psAgreeHighMin{} to \psAgreeHighMax{} for the high band, higher on all six and above random subspaces of its size (\cref{sec:s_freq}): the smooth part of the offsets partly recurs.

\subsection{Appearance}
\label{sec:exp_app}

\paragraph{Geometry rebuilt from the matter.}
On our \phystwin physics of \cref{tab:main}, scored on every third future frame, anisotropic Gaussians on the nodes, fitted to the first frame with 64 Adam steps, reach a future IoU of \fgGsLowIoU{}, and of \fgGsHighIoU{} with 4096 steps, which render that frame better (\cref{tab:s_app}). As with a copied rest shape, a closer fit to the first frame predicts the future worse. With the same 64 steps and no appearance law, the foam bound to the matter reaches \fgFoamAdamIoU{}, against \fgIsoLowIoU{} for isotropic Gaussians; moving and scaling its cells with $F$~\cite{nguyen2026powersim} lowers it to \fgFoamDefIoU{}. The learned optimizer lifts the first-frame PSNR from \fgFoamAdamFirstPSNR{} to \fgFoamFirstPSNR{}\,dB and the future IoU to \fgFoamIoU{}; the shared appearance law lifts the future PSNR from \fgFoamPSNR{} to \fgFullPSNR{}\,dB and the IoU to \fgFullIoU{}. Stretched, cut, twisted and squashed by new controls, the rebuilt diagram stays closed, up to a stretch of about two (\cref{sec:s_impl}), and cracks sharply under a prescribed cut (\cref{fig:foam} and \cref{fig:s_foam}).

\subsection{The Twin as a World Model}
\label{sec:exp_robot}

\begin{figure}[!b]
\centering
\includegraphics[width=\linewidth]{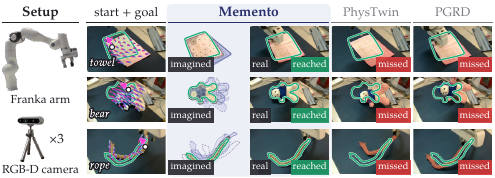}
\caption{\textbf{Goal shaping on the real robot.} Goals in green, first action from its grasp (white dot) with the predicted flow, imagined and real final states (red: outside the goal).}
\label{fig:robot}
\end{figure}

\paragraph{Setup.}
A \rbArm{} arm before three RGB-D cameras handles a new rope, towel and plush bear, one-, two- and three-dimensional (\cref{sec:s_robot}). \emph{Recording:} 4\,s clips as on \pgrd, 50 per object for training and 20 held out; \ours and \pgrd build their twins from the 50, and \phystwin from the one recording it needs. \emph{Training:} without further recording, each twin plays \rwEpisodes{} episodes per object and trains its policy. \emph{Test:} for \rwGoalsObj{} held-out goals per object, point clouds as in DefFlow~\cite{singh2026defflow}, every twin runs the loop of \cref{sec:method_wm} on colored points with \rwK{} candidates, up to three times; \phystwin and \pgrd re-initialize from new frames.

\begin{table}[t]
\centering
\caption{\textbf{The twin as a world model} on a real robot, in cm: mean and s.d.\ over \rwGoals{} goals, \rwGoalsObj{} per object. Imagined: CD of imagined to real outcome, first and last action. Goal: CD and EMD after the last action, successes (CD below \rwSuccThr). Not re-taken: zero offsets.}
\label{tab:robot}
\scriptsize
\setlength{\tabcolsep}{2pt}
\begin{tabular*}{\linewidth}{@{\extracolsep{\fill}}l cc ccc@{}}
\toprule
& \multicolumn{2}{c}{Imagined} & \multicolumn{3}{c}{Goal} \\
\cmidrule(lr){2-3}\cmidrule(l){4-6}
Method & 1st$\downarrow$ & Last$\downarrow$ & CD$\downarrow$ & EMD$\downarrow$ & Succ.$\uparrow$ \\
\midrule
\phystwin~\cite{jiang2025phystwin} & \rwImgOnePT\rwsd{2.4} & \rwImgThreePT\rwsd{2.0} & \rwCDPT\rwsd{3.3} & \rwEMDPT\rwsd{3.1} & \rwSuccPT \\
\pgrd~\cite{patel2026pgrd} & \rwImgOnePG\rwsd{3.3} & \rwImgThreePG\rwsd{2.3} & \rwCDPG\rwsd{2.6} & \rwEMDPG\rwsd{2.5} & \rwSuccPG \\
Goal-directed rule only & -- & -- & \rwCDRule\rwsd{5.5} & \rwEMDRule\rwsd{4.9} & \rwSuccRule \\
\ours, policy only & -- & -- & \rwCDPolOnly\rwsd{2.5} & \rwEMDPolOnly\rwsd{2.4} & \rwSuccPolOnly \\
\ours, without the policy & \second{\rwImgOneNoPol\rwsd{2.3}} & \best{\rwImgThreeNoPol\rwsd{1.0}} & \rwCDNoPol\rwsd{2.4} & \rwEMDNoPol\rwsd{2.3} & \rwSuccNoPol \\
\ours, offsets not re-taken & \second{\rwImgOneNoMom\rwsd{2.6}} & \rwImgThreeNoMom\rwsd{1.1} & \second{\rwCDNoMom\rwsd{2.5}} & \second{\rwEMDNoMom\rwsd{2.3}} & \second{\rwSuccNoMom} \\
\textbf{\ours} & \best{\rwImgOneOurs\rwsd{2.5}} & \second{\rwImgThreeOurs\rwsd{1.1}} & \best{\rwCDOurs\rwsd{2.4}} & \best{\rwEMDOurs\rwsd{1.8}} & \best{\rwSuccOurs} \\
\bottomrule
\end{tabular*}
\end{table}

\paragraph{Results.}
On held-out clips, \ours predicts with an MDE of \hoMDEOurs{}\,cm, against \hoMDEPT{} for \phystwin and \hoMDEPG{} for \pgrd (\cref{tab:s_play}). On the robot, it imagines the first and last action within \rwImgOneOurs{} and \rwImgThreeOurs{}\,cm of what happens, against \rwImgOnePT{} and \rwImgThreePT{}\,cm for \phystwin and \rwImgOnePG{} and \rwImgThreePG{}\,cm for \pgrd, and reaches \rwSuccOurs{} of \rwGoals{} goals against \rwSuccPT{} and \rwSuccPG{} (\cref{tab:robot,fig:robot}). Imagination lifts the goal-directed rule from \rwSuccRule{} to \rwSuccNoPol{} goals (without the policy) and the policy from \rwSuccPolOnly{} to \rwSuccOurs{}. With offsets not re-taken, at zero, the twin still imagines closer than both (\rwImgOneNoMom{} and \rwImgThreeNoMom{}\,cm; held-out MDE \hoMDENoMom{}\,cm) and reaches \rwSuccNoMom{} goals.

\section{Conclusion}
\label{sec:conclusion}

A recording of a deformable object holds the object and one moment of it, and \ours keeps them apart. The moment's offsets are spring-scale detail that fades over seconds. The object comes out cleaner, one method leads two benchmarks, and a policy learned on it carries to a real robot.

{
\small
\bibliographystyle{assets/plainnat}
\bibliography{paper}

\begin{thebibliography}{81}
\providecommand{\natexlab}[1]{#1}
\providecommand{\url}[1]{\texttt{#1}}
\expandafter\ifx\csname urlstyle\endcsname\relax
  \providecommand{\doi}[1]{doi: #1}\else
  \providecommand{\doi}{doi: \begingroup \urlstyle{rm}\Url}\fi

\bibitem[Amos(2023)]{amos2023amortized}
Brandon Amos.
\newblock Tutorial on amortized optimization.
\newblock \emph{Foundations and Trends in Machine Learning}, 16\penalty0
  (5):\penalty0 592--732, 2023.
\newblock \doi{10.1561/2200000102}.

\bibitem[Andrychowicz et~al.(2016)Andrychowicz, Denil, G{\'o}mez, Hoffman,
  Pfau, Schaul, Shillingford, and de~Freitas]{andrychowicz2016learning}
Marcin Andrychowicz, Misha Denil, Sergio G{\'o}mez, Matthew~W. Hoffman, David
  Pfau, Tom Schaul, Brendan Shillingford, and Nando de~Freitas.
\newblock Learning to learn by gradient descent by gradient descent.
\newblock In \emph{Advances in Neural Information Processing Systems
  (NeurIPS)}, volume~29, pages 3981--3989, 2016.

\bibitem[Andrychowicz et~al.(2017)Andrychowicz, Wolski, Ray, Schneider, Fong,
  Welinder, McGrew, Tobin, Abbeel, and Zaremba]{andrychowicz2017her}
Marcin Andrychowicz, Filip Wolski, Alex Ray, Jonas Schneider, Rachel Fong,
  Peter Welinder, Bob McGrew, Josh Tobin, Pieter Abbeel, and Wojciech Zaremba.
\newblock Hindsight experience replay.
\newblock In \emph{Advances in Neural Information Processing Systems
  (NeurIPS)}, 2017.

\bibitem[Aurenhammer(1987)]{aurenhammer1987power}
Franz Aurenhammer.
\newblock Power diagrams: Properties, algorithms and applications.
\newblock \emph{SIAM Journal on Computing}, 16\penalty0 (1):\penalty0 78--96,
  1987.

\bibitem[Bhat et~al.(2003)Bhat, Twigg, Hodgins, Khosla, Popovi{\'c}, and
  Seitz]{bhat2003cloth}
Kiran~S. Bhat, Christopher~D. Twigg, Jessica~K. Hodgins, Pradeep~K. Khosla,
  Zoran Popovi{\'c}, and Steven~M. Seitz.
\newblock Estimating cloth simulation parameters from video.
\newblock In \emph{Proceedings of the ACM SIGGRAPH/Eurographics Symposium on
  Computer Animation (SCA)}, pages 37--51, 2003.

\bibitem[Cai et~al.(2024)Cai, Yang, Yuan, He, Dong, Bo, Cheng, and
  Chen]{cai2024gic}
Junhao Cai, Yuji Yang, Weihao Yuan, Yisheng He, Zilong Dong, Liefeng Bo, Hui
  Cheng, and Qifeng Chen.
\newblock {GIC}: {Gaussian}-informed continuum for physical property
  identification and simulation.
\newblock In \emph{Advances in Neural Information Processing Systems
  (NeurIPS)}, volume~37, pages 75035--75063, 2024.
\newblock \doi{10.52202/079017-2388}.

\bibitem[Cen et~al.(2026)Cen, Xian, Sun, Liufu, Zhang, Chu, Cai, Zhang, and
  Fang]{realsimloop2026}
Zhihao Cen, Chuhua Xian, Hailin Sun, Yuliang Liufu, Zhen Zhang, Xiangyu Chu,
  Hongmin Cai, Yunbo Zhang, and Guoxin Fang.
\newblock {RealSimLoop}: Online real-to-sim adaptation via differentiable
  reduced-order simulation with vision feedback.
\newblock In \emph{SIGGRAPH Asia 2026 Conference Papers}, 2026.

\bibitem[Chen et~al.(2022)Chen, Tretschk, Stuyck, Kadlecek, Kavan, Vouga, and
  Lassner]{chen2022virtualelastic}
Hsiao-yu Chen, Edith Tretschk, Tuur Stuyck, Petr Kadlecek, Ladislav Kavan,
  Etienne Vouga, and Christoph Lassner.
\newblock Virtual elastic objects.
\newblock In \emph{Proceedings of the IEEE/CVF Conference on Computer Vision
  and Pattern Recognition (CVPR)}, pages 15827--15837, 2022.
\newblock \doi{10.1109/CVPR52688.2022.01537}.

\bibitem[Chen et~al.(2014)Chen, Zheng, Xu, and Zhou]{chen2014asymptotic}
Xiang Chen, Changxi Zheng, Weiwei Xu, and Kun Zhou.
\newblock An asymptotic numerical method for inverse elastic shape design.
\newblock \emph{ACM Transactions on Graphics}, 33\penalty0 (4):\penalty0
  95:1--95:11, 2014.
\newblock \doi{10.1145/2601097.2601189}.

\bibitem[Chen et~al.(2024)Chen, Wang, Yang, Manivasagam, and
  Urtasun]{chen2024g3r}
Yun Chen, Jingkang Wang, Ze~Yang, Sivabalan Manivasagam, and Raquel Urtasun.
\newblock {G3R}: Gradient guided generalizable reconstruction.
\newblock In \emph{European Conference on Computer Vision (ECCV)}, 2024.

\bibitem[Deng et~al.(2026)Deng, Song, Zhang, Wang, Wang, and Yue]{physreal2026}
Yinan Deng, Jianqiao Song, Yisi Zhang, Yuhan Wang, Jiahui Wang, and Yufeng Yue.
\newblock {PhysReal}: Learning real-world deformable object physics via hybrid
  constitutive modeling.
\newblock \emph{arXiv preprint arXiv:2609.07532}, 2026.

\bibitem[Derouet-Jourdan et~al.(2013)Derouet-Jourdan, Bertails-Descoubes,
  Daviet, and Thollot]{derouetjourdan2013inversehair}
Alexandre Derouet-Jourdan, Florence Bertails-Descoubes, Gilles Daviet, and
  Jo{\"e}lle Thollot.
\newblock Inverse dynamic hair modeling with frictional contact.
\newblock \emph{ACM Transactions on Graphics}, 32\penalty0 (6):\penalty0
  159:1--159:10, 2013.
\newblock \doi{10.1145/2508363.2508398}.

\bibitem[Du et~al.(2022)Du, Wu, Ma, Wah, Spielberg, Rus, and
  Matusik]{du2021diffpd}
Tao Du, Kui Wu, Pingchuan Ma, Sebastien Wah, Andrew Spielberg, Daniela Rus, and
  Wojciech Matusik.
\newblock {DiffPD}: Differentiable projective dynamics.
\newblock \emph{ACM Transactions on Graphics}, 41\penalty0 (2):\penalty0
  13:1--13:21, 2022.
\newblock \doi{10.1145/3490168}.

\bibitem[Edelsbrunner(1995)]{edelsbrunner1995union}
Herbert Edelsbrunner.
\newblock The union of balls and its dual shape.
\newblock \emph{Discrete \& Computational Geometry}, 13\penalty0
  (3--4):\penalty0 415--440, 1995.

\bibitem[Finn et~al.(2017)Finn, Abbeel, and Levine]{finn2017maml}
Chelsea Finn, Pieter Abbeel, and Sergey Levine.
\newblock Model-agnostic meta-learning for fast adaptation of deep networks.
\newblock In \emph{Proceedings of the 34th International Conference on Machine
  Learning (ICML)}, volume~70 of \emph{Proceedings of Machine Learning
  Research}, pages 1126--1135. PMLR, 2017.

\bibitem[Gao et~al.(2024)Gao, Yang, Zhang, Sun, Yuan, Fu, and
  Lai]{gao2024meshgs}
Lin Gao, Jie Yang, Bo-Tao Zhang, Jia-Mu Sun, Yu-Jie Yuan, Hongbo Fu, and Yu-Kun
  Lai.
\newblock Mesh-based {Gaussian} splatting for real-time large-scale
  deformation.
\newblock \emph{arXiv preprint arXiv:2402.04796}, 2024.

\bibitem[Gee et~al.(2010)Gee, F{\"o}rster, and Wall]{gee2010prestressing}
Michael~W. Gee, Christiane F{\"o}rster, and Wolfgang~A. Wall.
\newblock A computational strategy for prestressing patient-specific
  biomechanical problems under finite deformation.
\newblock \emph{International Journal for Numerical Methods in Biomedical
  Engineering}, 26\penalty0 (1):\penalty0 52--72, 2010.

\bibitem[Govindarajan et~al.(2025)Govindarajan, Rebain, Yi, and
  Tagliasacchi]{govindarajan2025radiantfoam}
Shrisudhan Govindarajan, Daniel Rebain, Kwang~Moo Yi, and Andrea Tagliasacchi.
\newblock {Radiant Foam}: Real-time differentiable ray tracing.
\newblock In \emph{Proceedings of the IEEE/CVF International Conference on
  Computer Vision (ICCV)}, pages 4135--4145, 2025.
\newblock \doi{10.1109/ICCV51701.2025.00394}.

\bibitem[Govindarajan et~al.(2026)Govindarajan, Rebain, Verbin, Yi, Prabhu, and
  Tagliasacchi]{govindarajan2026powerfoam}
Shrisudhan Govindarajan, Daniel Rebain, Dor Verbin, Kwang~Moo Yi, Anish Prabhu,
  and Andrea Tagliasacchi.
\newblock {Power Foam}: Unifying real-time differentiable ray tracing and
  rasterization.
\newblock \emph{arXiv preprint arXiv:2604.24994}, 2026.

\bibitem[Govindjee and Mihalic(1996)]{govindjee1996inverse}
Sanjay Govindjee and Paul~A. Mihalic.
\newblock Computational methods for inverse finite elastostatics.
\newblock \emph{Computer Methods in Applied Mechanics and Engineering},
  136\penalty0 (1--2):\penalty0 47--57, 1996.

\bibitem[Guo et~al.(2024)Guo, Wang, Ma, Zhang, Owens, Gan, Tenenbaum, He, and
  Matusik]{guo2024physcompatible}
Minghao Guo, Bohan Wang, Pingchuan Ma, Tianyuan Zhang, Crystal~Elaine Owens,
  Chuang Gan, Joshua~B. Tenenbaum, Kaiming He, and Wojciech Matusik.
\newblock Physically compatible {3D} object modeling from a single image.
\newblock In \emph{Advances in Neural Information Processing Systems
  (NeurIPS)}, 2024.

\bibitem[Hsu et~al.(2022)Hsu, Truong, Yuksel, and Wu]{hsu2022twostage}
Jerry Hsu, Nghia Truong, Cem Yuksel, and Kui Wu.
\newblock A general two-stage initialization for sag-free deformable
  simulations.
\newblock \emph{ACM Transactions on Graphics}, 41\penalty0 (4):\penalty0
  64:1--64:13, 2022.
\newblock \doi{10.1145/3528223.3530165}.

\bibitem[Hu et~al.(2019)Hu, Liu, Spielberg, Tenenbaum, Freeman, Wu, Rus, and
  Matusik]{hu2019chainqueen}
Yuanming Hu, Jiancheng Liu, Andrew Spielberg, Joshua~B. Tenenbaum, William~T.
  Freeman, Jiajun Wu, Daniela Rus, and Wojciech Matusik.
\newblock {ChainQueen}: A real-time differentiable physical simulator for soft
  robotics.
\newblock In \emph{International Conference on Robotics and Automation (ICRA)},
  pages 6265--6271, 2019.
\newblock \doi{10.1109/ICRA.2019.8794333}.

\bibitem[Hu et~al.(2020)Hu, Anderson, Li, Sun, Carr, Ragan-Kelley, and
  Durand]{hu2020difftaichi}
Yuanming Hu, Luke Anderson, Tzu-Mao Li, Qi~Sun, Nathan Carr, Jonathan
  Ragan-Kelley, and Fr{\'e}do Durand.
\newblock {DiffTaichi}: Differentiable programming for physical simulation.
\newblock In \emph{International Conference on Learning Representations
  (ICLR)}, 2020.

\bibitem[Huang et~al.(2026{\natexlab{a}})Huang, Wang, Ren, Xu, Zhou, Yu, Dai,
  and Pang]{soma2026}
Mu~Huang, Hui Wang, Kerui Ren, Linning Xu, Yunsong Zhou, Mulin Yu, Bo~Dai, and
  Jiangmiao Pang.
\newblock {SoMA}: A real-to-sim neural simulator for robotic soft-body
  manipulation.
\newblock In \emph{International Conference on Machine Learning (ICML)},
  2026{\natexlab{a}}.

\bibitem[Huang et~al.(2026{\natexlab{b}})Huang, Chao, Mousavian, Liu, Fox, Mo,
  and Fei-Fei]{huang2026pointworld}
Wenlong Huang, Yu-Wei Chao, Arsalan Mousavian, Ming-Yu Liu, Dieter Fox, Kaichun
  Mo, and Li~Fei-Fei.
\newblock {PointWorld}: Scaling {3D} world models for in-the-wild robotic
  manipulation.
\newblock In \emph{Proceedings of the IEEE/CVF Conference on Computer Vision
  and Pattern Recognition (CVPR)}, 2026{\natexlab{b}}.

\bibitem[Jiang et~al.(2025)Jiang, Hsu, Zhang, Yu, Wang, and
  Li]{jiang2025phystwin}
Hanxiao Jiang, Hao-Yu Hsu, Kaifeng Zhang, Hsin-Ni Yu, Shenlong Wang, and Yunzhu
  Li.
\newblock {PhysTwin}: Physics-informed reconstruction and simulation of
  deformable objects from videos.
\newblock In \emph{Proceedings of the IEEE/CVF International Conference on
  Computer Vision (ICCV)}, pages 7219--7230, 2025.
\newblock \doi{10.1109/ICCV51701.2025.00678}.

\bibitem[Jiang et~al.(2024)Jiang, Yu, Xie, Li, Feng, Wang, Li, Lau, Gao, Yang,
  and Jiang]{jiang2024vrgs}
Ying Jiang, Chang Yu, Tianyi Xie, Xuan Li, Yutao Feng, Huamin Wang, Minchen Li,
  Henry Lau, Feng Gao, Yin Yang, and Chenfanfu Jiang.
\newblock {VR-GS}: A physical dynamics-aware interactive {Gaussian} splatting
  system in virtual reality.
\newblock In \emph{ACM SIGGRAPH 2024 Conference Papers}, 2024.

\bibitem[Jing et~al.(2026{\natexlab{a}})Jing, Chen, Wang, Wysocki, Wu, and
  Sheil]{physpring2026}
Yixiong Jing, Xingyuan Chen, Guangming Wang, Olaf Wysocki, Haibing Wu, and
  Brian Sheil.
\newblock {PhySPRING}: Structure-preserving reduction of physics-informed
  digital twins via graph neural networks.
\newblock In \emph{Advances in Neural Information Processing Systems
  (NeurIPS)}, 2026{\natexlab{a}}.

\bibitem[Jing et~al.(2026{\natexlab{b}})Jing, Wang, Chen, Jiang, Wang, Wu,
  Wysocki, Ma, and Sheil]{bendtwin2026}
Yixiong Jing, Qi~Wang, Lin Chen, Junwei Jiang, Guangming Wang, Haibing Wu, Olaf
  Wysocki, Wanli Ma, and Brian Sheil.
\newblock {BendTwin}: Robust dense-to-sparse physical reconstruction with
  bending-aware differentiable spring-mass models.
\newblock \emph{arXiv preprint arXiv:2608.06164}, 2026{\natexlab{b}}.
\newblock NeurIPS 2026 Workshop on Physical Understanding for Decision-Making:
  Bridging Foundation Models and Reliable Agents.

\bibitem[Kerbl et~al.(2023)Kerbl, Kopanas, Leimk{\"u}hler, and
  Drettakis]{kerbl20233dgs}
Bernhard Kerbl, Georgios Kopanas, Thomas Leimk{\"u}hler, and George Drettakis.
\newblock {3D} {Gaussian} splatting for real-time radiance field rendering.
\newblock \emph{ACM Transactions on Graphics}, 42\penalty0 (4):\penalty0
  139:1--139:14, 2023.
\newblock \doi{10.1145/3592433}.

\bibitem[Li et~al.(2026)Li, Li, Li, Gu, Lei, Chen, and Sun]{deformmaster2026}
Can Li, Zhoujian Li, Ren Li, Jie Gu, Lei Lei, Jingmin Chen, and Lei Sun.
\newblock {DeformMaster}: An interactive physics-neural world model for
  deformable objects from videos.
\newblock In \emph{Advances in Neural Information Processing Systems
  (NeurIPS)}, 2026.

\bibitem[Li and Malik(2017)]{li2017learningtooptimize}
Ke~Li and Jitendra Malik.
\newblock Learning to optimize.
\newblock In \emph{International Conference on Learning Representations
  (ICLR)}, 2017.

\bibitem[Li et~al.(2023)Li, Qiao, Chen, Jatavallabhula, Lin, Jiang, and
  Gan]{li2023pacnerf}
Xuan Li, Yi-Ling Qiao, Peter~Yichen Chen, Krishna~Murthy Jatavallabhula, Ming
  Lin, Chenfanfu Jiang, and Chuang Gan.
\newblock {PAC-NeRF}: Physics augmented continuum neural radiance fields for
  geometry-agnostic system identification.
\newblock In \emph{International Conference on Learning Representations
  (ICLR)}, 2023.

\bibitem[Li et~al.(2024)Li, Chen, Larionov, Sarafianos, Matusik, and
  Stuyck]{li2024diffavatar}
Yifei Li, Hsiao-yu Chen, Egor Larionov, Nikolaos Sarafianos, Wojciech Matusik,
  and Tuur Stuyck.
\newblock {DiffAvatar}: Simulation-ready garment optimization with
  differentiable simulation.
\newblock In \emph{Proceedings of the IEEE/CVF Conference on Computer Vision
  and Pattern Recognition (CVPR)}, pages 4368--4378, 2024.

\bibitem[Li et~al.(2019)Li, Wu, Tedrake, Tenenbaum, and Torralba]{li2019dpinet}
Yunzhu Li, Jiajun Wu, Russ Tedrake, Joshua~B. Tenenbaum, and Antonio Torralba.
\newblock Learning particle dynamics for manipulating rigid bodies, deformable
  objects, and fluids.
\newblock In \emph{International Conference on Learning Representations
  (ICLR)}, 2019.

\bibitem[Liu et~al.(2025)Liu, H{\"o}llein, Nie{\ss}ner, and
  Dai]{liu2025quicksplat}
Yueh-Cheng Liu, Lukas H{\"o}llein, Matthias Nie{\ss}ner, and Angela Dai.
\newblock {QuickSplat}: Fast {3D} surface reconstruction via learned {Gaussian}
  initialization.
\newblock In \emph{IEEE/CVF International Conference on Computer Vision
  (ICCV)}, pages 27851--27861, 2025.

\bibitem[Ljung(1999)]{ljung1999system}
Lennart Ljung.
\newblock \emph{System Identification: Theory for the User}.
\newblock Prentice Hall, 2 edition, 1999.

\bibitem[Ly et~al.(2018)Ly, Casati, Bertails-Descoubes, Skouras, and
  Boissieux]{ly2018inverseshell}
Micka{\"e}l Ly, Romain Casati, Florence Bertails-Descoubes, M{\'e}lina Skouras,
  and Laurence Boissieux.
\newblock Inverse elastic shell design with contact and friction.
\newblock \emph{ACM Transactions on Graphics}, 37\penalty0 (6):\penalty0 201,
  2018.
\newblock \doi{10.1145/3272127.3275036}.

\bibitem[Lynch et~al.(2020)Lynch, Khansari, Xiao, Kumar, Tompson, Levine, and
  Sermanet]{lynch2020play}
Corey Lynch, Mohi Khansari, Ted Xiao, Vikash Kumar, Jonathan Tompson, Sergey
  Levine, and Pierre Sermanet.
\newblock Learning latent plans from play.
\newblock In \emph{Conference on Robot Learning (CoRL)}, pages 1113--1132,
  2020.

\bibitem[Macklin(2022)]{warp2022}
Miles Macklin.
\newblock Warp: A high-performance {Python} framework for {GPU} simulation and
  graphics.
\newblock NVIDIA GPU Technology Conference (GTC), March 2022.

\bibitem[M{\"u}ller et~al.(2005)M{\"u}ller, Heidelberger, Teschner, and
  Gross]{muller2005meshless}
Matthias M{\"u}ller, Bruno Heidelberger, Matthias Teschner, and Markus Gross.
\newblock Meshless deformations based on shape matching.
\newblock \emph{ACM Transactions on Graphics}, 24\penalty0 (3):\penalty0
  471--478, 2005.
\newblock \doi{10.1145/1073204.1073216}.

\bibitem[Mura(1987)]{mura1987micromechanics}
Toshio Mura.
\newblock \emph{Micromechanics of Defects in Solids}.
\newblock Martinus Nijhoff, Dordrecht, 2nd edition, 1987.

\bibitem[Nguyen and Bhattad(2026)]{nguyen2026powersim}
Trong-Tung Nguyen and Anand Bhattad.
\newblock {PowerSim}: Differentiable physics simulation and rendering with
  power diagrams.
\newblock \emph{arXiv preprint arXiv:2609.38153}, 2026.

\bibitem[Nichol et~al.(2018)Nichol, Achiam, and Schulman]{nichol2018reptile}
Alex Nichol, Joshua Achiam, and John Schulman.
\newblock On first-order meta-learning algorithms.
\newblock \emph{arXiv preprint arXiv:1803.02999}, 2018.

\bibitem[Oquab et~al.(2024)]{oquab2024dinov2}
Maxime Oquab et~al.
\newblock {DINOv2}: Learning robust visual features without supervision.
\newblock \emph{Transactions on Machine Learning Research}, 2024.

\bibitem[Patel et~al.(2026)Patel, Zhang, Pokkali, Lazebnik, and
  Li]{patel2026pgrd}
Shivansh Patel, Kaifeng Zhang, Sanjay Pokkali, Svetlana Lazebnik, and Yunzhu
  Li.
\newblock Learning physics-guided residual dynamics for deformable object
  simulation.
\newblock In \emph{Conference on Robot Learning (CoRL)}, 2026.

\bibitem[Perazzi et~al.(2016)Perazzi, Pont-Tuset, McWilliams, Van~Gool, Gross,
  and Sorkine-Hornung]{perazzi2016davis}
Federico Perazzi, Jordi Pont-Tuset, Brian McWilliams, Luc Van~Gool, Markus
  Gross, and Alexander Sorkine-Hornung.
\newblock A benchmark dataset and evaluation methodology for video object
  segmentation.
\newblock In \emph{Proceedings of the IEEE Conference on Computer Vision and
  Pattern Recognition (CVPR)}, pages 724--732, 2016.

\bibitem[Polyak and Juditsky(1992)]{polyak1992acceleration}
Boris~T. Polyak and Anatoli~B. Juditsky.
\newblock Acceleration of stochastic approximation by averaging.
\newblock \emph{SIAM Journal on Control and Optimization}, 30\penalty0
  (4):\penalty0 838--855, 1992.
\newblock \doi{10.1137/0330046}.

\bibitem[Ravi et~al.(2025)Ravi, Gabeur, Hu, Hu, Ryali, Ma, Khedr, R{\"a}dle,
  Rolland, Gustafson, Mintun, Pan, Alwala, Carion, Wu, Girshick, Doll{\'a}r,
  and Feichtenhofer]{ravi2025sam2}
Nikhila Ravi, Valentin Gabeur, Yuan-Ting Hu, Ronghang Hu, Chaitanya Ryali,
  Tengyu Ma, Haitham Khedr, Roman R{\"a}dle, Chloe Rolland, Laura Gustafson,
  Eric Mintun, Junting Pan, Kalyan~Vasudev Alwala, Nicolas Carion, Chao-Yuan
  Wu, Ross Girshick, Piotr Doll{\'a}r, and Christoph Feichtenhofer.
\newblock {SAM} 2: Segment anything in images and videos.
\newblock In \emph{International Conference on Learning Representations
  (ICLR)}, 2025.

\bibitem[Shi et~al.(2022)Shi, Xu, Huang, Li, and Wu]{shi2022robocraft}
Haochen Shi, Huazhe Xu, Zhiao Huang, Yunzhu Li, and Jiajun Wu.
\newblock {RoboCraft}: Learning to see, simulate, and shape elasto-plastic
  objects with graph networks.
\newblock In \emph{Proceedings of Robotics: Science and Systems (RSS)}, New
  York City, NY, USA, 2022.
\newblock \doi{10.15607/RSS.2022.XVIII.008}.

\bibitem[Singh et~al.(2026)Singh, Orozco, Duong, Akbulut, Konidaris, and
  Sridhar]{singh2026defflow}
Gaurav Singh, Sergio Orozco, Ryan Duong, Mete~Tuluhan Akbulut, George
  Konidaris, and Srinath Sridhar.
\newblock {DefFlow}: Goal-conditioned deformable object manipulation using {3D}
  point flows.
\newblock \emph{arXiv preprint arXiv:2610.22827}, 2026.

\bibitem[Sorkine and Alexa(2007)]{sorkine2007arap}
Olga Sorkine and Marc Alexa.
\newblock As-rigid-as-possible surface modeling.
\newblock In \emph{Eurographics Symposium on Geometry Processing}, pages
  109--116, 2007.

\bibitem[Stomakhin et~al.(2013)Stomakhin, Schroeder, Chai, Teran, and
  Selle]{stomakhin2013mpmsnow}
Alexey Stomakhin, Craig Schroeder, Lawrence Chai, Joseph Teran, and Andrew
  Selle.
\newblock A material point method for snow simulation.
\newblock \emph{ACM Transactions on Graphics}, 32\penalty0 (4):\penalty0
  102:1--102:10, 2013.
\newblock \doi{10.1145/2461912.2461948}.

\bibitem[Sun et~al.(2020)Sun, Wang, Liu, Miller, Efros, and Hardt]{sun2020ttt}
Yu~Sun, Xiaolong Wang, Zhuang Liu, John Miller, Alexei~A. Efros, and Moritz
  Hardt.
\newblock Test-time training with self-supervision for generalization under
  distribution shifts.
\newblock In \emph{Proceedings of the 37th International Conference on Machine
  Learning (ICML)}, volume 119 of \emph{Proceedings of Machine Learning
  Research}, pages 9229--9248. PMLR, 2020.

\bibitem[Sun et~al.(2025)Sun, Li, Dalal, Xu, Vikram, Zhang, Dubois, Chen, Wang,
  Koyejo, Hashimoto, and Guestrin]{sun2024learning}
Yu~Sun, Xinhao Li, Karan Dalal, Jiarui Xu, Arjun Vikram, Genghan Zhang, Yann
  Dubois, Xinlei Chen, Xiaolong Wang, Sanmi Koyejo, Tatsunori Hashimoto, and
  Carlos Guestrin.
\newblock Learning to (learn at test time): {RNNs} with expressive hidden
  states.
\newblock In \emph{Proceedings of the 42nd International Conference on Machine
  Learning (ICML)}, volume 267 of \emph{Proceedings of Machine Learning
  Research}, pages 57503--57522. PMLR, 2025.

\bibitem[Taveira et~al.(2026{\natexlab{a}})Taveira, Lindstr{\"o}m, Fatemi,
  Hammarstrand, and Kahl]{taveira2026scalablevoronoi}
Bernardo Taveira, Carl Lindstr{\"o}m, Maryam Fatemi, Lars Hammarstrand, and
  Fredrik Kahl.
\newblock Scalable {GPU} construction of {3D} {Voronoi} and power diagrams.
\newblock In \emph{ACM SIGGRAPH 2026 Conference Papers}, 2026{\natexlab{a}}.

\bibitem[Taveira et~al.(2026{\natexlab{b}})Taveira, Lindstr{\"o}m, Johnander,
  and Kahl]{taveira2026vorotracing}
Bernardo Taveira, Carl Lindstr{\"o}m, Joakim Johnander, and Fredrik Kahl.
\newblock Differentiable {Voronoi} ray tracing beyond rasterization speeds.
\newblock \emph{arXiv preprint arXiv:2608.17682}, 2026{\natexlab{b}}.

\bibitem[Truesdell and Noll(2004)]{truesdell2004nonlinear}
Clifford Truesdell and Walter Noll.
\newblock \emph{The Non-Linear Field Theories of Mechanics}.
\newblock Springer, 3 edition, 2004.

\bibitem[Twigg and Ka{\v{c}}i{\'c}-Alesi{\'c}(2011)]{twigg2011sagfree}
Christopher~D. Twigg and Zoran Ka{\v{c}}i{\'c}-Alesi{\'c}.
\newblock Optimization for sag-free simulations.
\newblock In \emph{Proceedings of the ACM SIGGRAPH/Eurographics Symposium on
  Computer Animation (SCA)}, pages 225--236. ACM, 2011.
\newblock \doi{10.1145/2019406.2019437}.

\bibitem[Wada et~al.(2026)Wada, Yamashita, Kawahara, and
  Nishino]{wada2025mphygs}
Norika Wada, Kohei Yamashita, Ryo Kawahara, and Ko~Nishino.
\newblock {M-PhyGs}: Multi-material object dynamics from video.
\newblock In \emph{Proceedings of the IEEE/CVF Conference on Computer Vision
  and Pattern Recognition (CVPR)}, 2026.

\bibitem[Wang et~al.(2015)Wang, Wu, Yin, Ascher, Liu, and
  Huang]{wang2015deformation}
Bin Wang, Longhua Wu, KangKang Yin, Uri Ascher, Libin Liu, and Hui Huang.
\newblock Deformation capture and modeling of soft objects.
\newblock \emph{ACM Transactions on Graphics}, 34\penalty0 (4):\penalty0
  94:1--94:12, 2015.

\bibitem[Wang et~al.(2026)Wang, Cui, Belongie, and
  Ramamoorthi]{wang2026physconvex}
Dan Wang, Xinrui Cui, Serge Belongie, and Ravi Ramamoorthi.
\newblock {PhysConvex}: Physics-informed {3D} dynamic convex radiance fields
  for reconstruction and simulation.
\newblock \emph{arXiv preprint arXiv:2602.18886}, 2026.

\bibitem[Wang et~al.(2025)Wang, Sun, Tandon, Gandelsman, Chen, Efros, and
  Wang]{wang2025tttvideo}
Renhao Wang, Yu~Sun, Arnuv Tandon, Yossi Gandelsman, Xinlei Chen, Alexei~A.
  Efros, and Xiaolong Wang.
\newblock Test-time training on video streams.
\newblock \emph{Journal of Machine Learning Research}, 26\penalty0
  (9):\penalty0 1--29, 2025.

\bibitem[Wu et~al.(2024)Wu, Jiang, Wang, Liu, Liu, Qiao, Ouyang, He, and
  Zhao]{wu2024ptv3}
Xiaoyang Wu, Li~Jiang, Peng-Shuai Wang, Zhijian Liu, Xihui Liu, Yu~Qiao, Wanli
  Ouyang, Tong He, and Hengshuang Zhao.
\newblock Point transformer {V3}: Simpler, faster, stronger.
\newblock In \emph{Proceedings of the IEEE/CVF Conference on Computer Vision
  and Pattern Recognition (CVPR)}, 2024.

\bibitem[Xie et~al.(2024)Xie, Zong, Qiu, Li, Feng, Yang, and
  Jiang]{xie2024physgaussian}
Tianyi Xie, Zeshun Zong, Yuxing Qiu, Xuan Li, Yutao Feng, Yin Yang, and
  Chenfanfu Jiang.
\newblock {PhysGaussian}: Physics-integrated {3D} {Gaussians} for generative
  dynamics.
\newblock In \emph{Proceedings of the IEEE/CVF Conference on Computer Vision
  and Pattern Recognition (CVPR)}, pages 4389--4398, 2024.
\newblock \doi{10.1109/CVPR52733.2024.00420}.

\bibitem[Xu et~al.(2026)Xu, Liu, Yu, Wang, Zhou, Zhou, Cui, Ong, and
  Zhang]{neuspring2026}
Qingshan Xu, Jiao Liu, Shangshu Yu, Yuxuan Wang, Yuan Zhou, Junbao Zhou,
  Jiequan Cui, Yew-Soon Ong, and Hanwang Zhang.
\newblock {NeuSpring}: Neural spring fields for reconstruction and simulation
  of deformable objects from videos.
\newblock \emph{Proceedings of the AAAI Conference on Artificial Intelligence},
  40\penalty0 (14):\penalty0 11361--11369, 2026.
\newblock \doi{10.1609/aaai.v40i14.38117}.

\bibitem[Yang et~al.(2026{\natexlab{a}})Yang, Chen, Chen, Liu, and
  Liu]{aim2026}
Tiancheng Yang, Dingshuo Chen, Tianle Chen, Zhaocheng Liu, and Qiang Liu.
\newblock {AIM}: Adaptive interaction modeling networks for real-to-sim
  soft-body simulation.
\newblock \emph{arXiv preprint arXiv:2610.07116}, 2026{\natexlab{a}}.

\bibitem[Yang et~al.(2026{\natexlab{b}})Yang, Wang, Liu, and
  Iwamoto]{matphys2026}
Yang Yang, Yiyan Wang, Zheming Liu, and Naoya Iwamoto.
\newblock {MatPhys}: Learning material-aware physics parameters for deformable
  object simulation from videos.
\newblock \emph{arXiv preprint arXiv:2605.19386}, 2026{\natexlab{b}}.

\bibitem[Yang et~al.(2025)Yang, Zhang, Zhang, Zeng, Li, and Zuo]{physworld2025}
Yu~Yang, Zhilu Zhang, Xiang Zhang, Yihan Zeng, Hui Li, and Wangmeng Zuo.
\newblock {PhysWorld}: From real videos to world models of deformable objects
  via physics-aware demonstration synthesis.
\newblock \emph{arXiv preprint arXiv:2510.21447}, 2025.

\bibitem[Yin et~al.(2026)Yin, Tao, Chen, and Gan]{physcore2026}
Haocheng Yin, Shuohan Tao, Yongsheng Chen, and Lu~Gan.
\newblock {PhysCoRe}: Physics-corrected residual world models for
  material-aware deformable dynamics.
\newblock In \emph{Conference on Robot Learning (CoRL)}, 2026.

\bibitem[Zhang et~al.(2026{\natexlab{a}})Zhang, Zheng, Zhang, Song, Patel, Hu,
  Li, Zheng, and Chen]{boxtwin2026}
Heng Zhang, Gehan Zheng, Kaifeng Zhang, Jay Song, Shivansh Patel, Sonny Hu,
  Yunzhu Li, Changxi Zheng, and Peter~Yichen Chen.
\newblock {BoxTwin}: Learning elastoplastic articulated object dynamics from
  videos.
\newblock \emph{arXiv preprint arXiv:2607.17132}, 2026{\natexlab{a}}.

\bibitem[Zhang et~al.(2024{\natexlab{a}})Zhang, Li, Hauser, and
  Li]{zhang2024adaptigraph}
Kaifeng Zhang, Baoyu Li, Kris Hauser, and Yunzhu Li.
\newblock {AdaptiGraph}: Material-adaptive graph-based neural dynamics for
  robotic manipulation.
\newblock In \emph{Proceedings of Robotics: Science and Systems (RSS)}, Delft,
  Netherlands, 2024{\natexlab{a}}.
\newblock \doi{10.15607/RSS.2024.XX.010}.

\bibitem[Zhang et~al.(2025)Zhang, Li, Hauser, and Li]{zhang2025pgnd}
Kaifeng Zhang, Baoyu Li, Kris Hauser, and Yunzhu Li.
\newblock Particle-grid neural dynamics for learning deformable object models
  from {RGB-D} videos.
\newblock In \emph{Proceedings of Robotics: Science and Systems (RSS)}, Los
  Angeles, CA, USA, 2025.
\newblock \doi{10.15607/RSS.2025.XXI.036}.

\bibitem[Zhang et~al.(2026{\natexlab{b}})Zhang, Sha, Jiang, Loper, Song, Cai,
  Xu, Hu, Zheng, and Li]{zhang2025realtosimeval}
Kaifeng Zhang, Shuo Sha, Hanxiao Jiang, Matthew Loper, Hyunjong Song, Guangyan
  Cai, Zhuo Xu, Xiaochen Hu, Changxi Zheng, and Yunzhu Li.
\newblock Real-to-sim robot policy evaluation with {G}aussian splatting
  simulation of soft-body interactions.
\newblock In \emph{IEEE International Conference on Robotics and Automation
  (ICRA)}, 2026{\natexlab{b}}.

\bibitem[Zhang et~al.(2024{\natexlab{b}})Zhang, Zhang, and
  Li]{zhang2024gsdynamics}
Mingtong Zhang, Kaifeng Zhang, and Yunzhu Li.
\newblock Dynamic {3D} {Gaussian} tracking for graph-based neural dynamics
  modeling.
\newblock In \emph{Proceedings of The 8th Conference on Robot Learning (CoRL)},
  volume 270 of \emph{Proceedings of Machine Learning Research}, pages
  1851--1862. PMLR, 2024{\natexlab{b}}.

\bibitem[Zhang et~al.(2018)Zhang, Isola, Efros, Shechtman, and
  Wang]{zhang2018lpips}
Richard Zhang, Phillip Isola, Alexei~A. Efros, Eli Shechtman, and Oliver Wang.
\newblock The unreasonable effectiveness of deep features as a perceptual
  metric.
\newblock In \emph{Proceedings of the IEEE Conference on Computer Vision and
  Pattern Recognition (CVPR)}, pages 586--595, 2018.
\newblock \doi{10.1109/CVPR.2018.00068}.

\bibitem[Zhang et~al.(2024{\natexlab{c}})Zhang, Yu, Wu, Feng, Zheng, Snavely,
  Wu, and Freeman]{zhang2024physdreamer}
Tianyuan Zhang, Hong-Xing Yu, Rundi Wu, Brandon~Y. Feng, Changxi Zheng, Noah
  Snavely, Jiajun Wu, and William~T. Freeman.
\newblock {PhysDreamer}: Physics-based interaction with {3D} objects via video
  generation.
\newblock In \emph{Computer Vision -- ECCV 2024}, Lecture Notes in Computer
  Science, pages 388--406. Springer, 2024{\natexlab{c}}.
\newblock \doi{10.1007/978-3-031-72627-9_22}.

\bibitem[Zhang et~al.(2026{\natexlab{c}})Zhang, Xu, and Pan]{zhang2026physldm}
Yu~Zhang, Xudong Xu, and Xingang Pan.
\newblock {PhysLDM}: Latent diffusion for high-fidelity deformable simulation.
\newblock \emph{arXiv preprint arXiv:2610.07609}, 2026{\natexlab{c}}.

\bibitem[Zheng et~al.(2024)Zheng, Zhao, Yang, Yifan, Xiang, Dubost, Lagun,
  Beeler, Tombari, Guibas, and Wetzstein]{zheng2024physavatar}
Yang Zheng, Qingqing Zhao, Guandao Yang, Wang Yifan, Donglai Xiang, Florian
  Dubost, Dmitry Lagun, Thabo Beeler, Federico Tombari, Leonidas Guibas, and
  Gordon Wetzstein.
\newblock {PhysAvatar}: Learning the physics of dressed {3D} avatars from
  visual observations.
\newblock In \emph{European Conference on Computer Vision (ECCV)}, 2024.

\bibitem[Zhong et~al.(2024)Zhong, Yu, Wu, and Li]{zhong2024springgaus}
Licheng Zhong, Hong-Xing Yu, Jiajun Wu, and Yunzhu Li.
\newblock Reconstruction and simulation of elastic objects with spring-mass
  {3D} {Gaussians}.
\newblock In \emph{Computer Vision -- ECCV 2024}, Lecture Notes in Computer
  Science, pages 407--423. Springer, 2024.
\newblock \doi{10.1007/978-3-031-72627-9_23}.

\end{thebibliography}
}

\setcounter{section}{0}\setcounter{figure}{0}\setcounter{table}{0}\setcounter{equation}{0}
\renewcommand{\thesection}{S\arabic{section}}\renewcommand{\theHsection}{S\arabic{section}}
\renewcommand{\thefigure}{S\arabic{figure}}\renewcommand{\theHfigure}{S\arabic{figure}}
\renewcommand{\thetable}{S\arabic{table}}\renewcommand{\theHtable}{S\arabic{table}}
\renewcommand{\theequation}{S\arabic{equation}}\renewcommand{\theHequation}{S\arabic{equation}}

{\huge\sffamily\bfseries Appendix\par}

\noindent This appendix gives the implementation details of \ours (\cref{sec:s_impl}), the benchmark protocols (\cref{sec:s_protocol}), and then follows the experiments of \cref{sec:experiments} in their order, each with its protocol and its complete results: the comparison with the state of the art (\cref{sec:s_sota}), object and moment (\cref{sec:s_moment}), the spatial structure of the rest offsets (\cref{sec:s_freq}), appearance (\cref{sec:s_appres}) and the twin as a world model (\cref{sec:s_robot}). It closes with the design decisions we evaluated (\cref{sec:s_choices}) and incomplete observations (\cref{sec:s_failures}).

\section{Implementation details}
\label{sec:s_impl}

\subsection{Carrier, registration and simulator}
\paragraph{Carrier.}
On \phystwin, 1024 nodes are drawn by farthest-point sampling, separately on the surface and the interior of the released frame-0 point cloud. Springs follow \phystwin's hybrid neighborhood query (radius 2\,cm, at most 29 neighbors), and $d$ in \cref{eq:voronoi} is the geodesic distance on the graph of the fine points, so the cells are graph-geodesic Voronoi cells.
A node's mass is initialized from the number of points in its cell, and the quadrature weight $w_e$ of a spring counts the fine springs that cross between its two cells.
On \pgrd and on the robot, 1000 nodes are farthest-point samples of the voxelized first RGB-D point cloud of one training interaction of the object, the \emph{reference interaction}. Each node is connected to candidates among its 48 nearest neighbors within $\max(4h, 1.25\, d_{6})$, where $h$ is the sample spacing and $d_6$ the distance to the sixth neighbor, subject to a geodesic consistency check (21--23k springs). Here $d$ in \cref{eq:voronoi} is the Euclidean distance, node masses come from the number of points of the Euclidean Voronoi cell of each node, normalized to a mean of one, and $w_e = 1$.
Springs connect only nodes that are neighbors in the reference interaction, so the two layers of a folded towel are never bonded. Self-contact is not simulated.

\paragraph{Registration.}
The carrier of an object is placed into the first frame of every interaction. We first align the carrier rigidly to the fused first-frame point cloud from correspondences between DINOv2 features~\cite{oquab2024dinov2} of its images and of those of the reference interaction (the rope, without camera frames: from its points).
As-rigid-as-possible registration~\cite{sorkine2007arap} then deforms the carrier to minimize its distance to the fused points and to these correspondences.
The registered node positions define the first-frame spring lengths $L_{e,i}$. For the later frames of the history, the carrier is registered in the same way to the points tracked from the first frame of the same recording.
The start of a clip uses no frame after its history. On the robot, a configuration arranged by hand is registered from its own first frame.
A twin of every interaction therefore contains the matter of the carrier, including parts that the first frame does not show, which the registration places by its rigidity term. On the robot, every variant of \ours is built on this registered carrier.

A clip is registered in one of two ways. \emph{From its own history}: from its own frames alone, as for every interaction on the robot and every test clip in the \ours row of \cref{tab:main} and of \cref{tab:s_pgrd3d,tab:s_pgrdimg}. \emph{Along the recording}: starting from the registered first frame of the preceding clip, as a twin that watches the whole recording would. This is used for the training clips of \pgrd, the rows marked $^{\ast}$ in \cref{tab:s_pgrd3d,tab:s_pgrdimg} and every variant of \cref{sec:exp_moment,sec:exp_freq}. The joint model of \cref{tab:main} reaches \pgTrkMDE{}\,cm either way.

\paragraph{Forces and integration.}
A spring $e = (a,b)$ with rest length $\ell_{e,i}$ (\cref{eq:rest}), stiffness $k_e$, damping $c_e$ and quadrature weight $w_e$ exerts
\begin{equation}
\mathbf{F}_e = w_e \Big[ k_e \Big( \frac{\|\vx_b - \vx_a\|}{\ell_{e,i}} - 1 \Big) + c_e\, (\vv_b - \vv_a)^{\!\top}\mathbf{d}_e \Big]\, \mathbf{d}_e ,
\end{equation}
with $\mathbf{d}_e$ the unit spring direction.
We integrate with semi-implicit Euler, $\vv \leftarrow (\vv + \Delta t\,(\mathbf{F}/m + \mathbf{g}))\, e^{-3\Delta t}$, $\vx \leftarrow \vx + \Delta t\, \vv$, at $\Delta t = 5\cdot 10^{-5}$\,s (667 substeps per 30\,Hz frame).
Before every rollout, stiffness and damping of each spring are scaled jointly by $\min(s_a, s_b)$ with $s_a = \min\!\big(1, 3.996\, m_a / \sum_{e \ni a} 2 w_e (\Delta t^2 k_e / \ell_{e,i} + 2 \Delta t c_e)\big)$, which keeps the explicit integrator inside its stability region ($\Delta t^2 \lambda_K + 2 \Delta t \lambda_C < 4$).
The ground follows \phystwin's impact law with a learned restitution (initialized at 0.5) and friction (0.3).
Scaling $k$, $c$ and $m$ by a common factor leaves every trajectory unchanged, so stiffness is identified up to this common scale, which leaves the interquartile range of the log stiffness unchanged.

\paragraph{Controls.}
On \phystwin, 30 hand points are connected by control springs to their 50 nearest nodes at the first frame.
On \pgrd, a closed gripper carries the nodes inside a sphere of radius 4\,cm (10\,cm for the duster) rigidly. The teddy is pushed by a repulsive sphere and the flag by 66 driven nodes, as in the benchmark's controller definitions.

\subsection{Material, rest offsets and their refinement}
\paragraph{Material.}
For $q \in \{k, c, \rho\}$, every edge field is parameterized in log space as
\begin{equation}
\log q_e = \log q^{0} + \kappa^{q} + \kappa^{q}_{b(e)} + \lambda^{q}_e,
\label{eq:s_law}
\end{equation}
where $q^0$ is a fixed initialization, $\kappa^q$, $\kappa^q_b$ and $\lambda^q_e$ are learned, $b(e)$ assigns each spring to one of four equal-count bins of its first-frame length in the reference interaction, and the bin term is centered.
Masses use a constant and a centered per-node term.
The variant on smooth modes replaces $\lambda^q_e$ by $\sum_{j=1}^{64} \alpha^{q}_j\, \psi_j(e)$, where the $\psi_j$ are the 64 lowest eigenvectors of the unweighted Laplacian of the carrier graph, averaged over the two endpoints of each spring and orthonormalized (\cref{tab:s_perspring}); their span defines the low band of \cref{sec:exp_freq}.
Initial values and bounds: $k^0 = 3\cdot10^4 \in [10^{-6}, 10^{6}]$, $c^0 = 100 \in [10^{-3}, 5\cdot10^{4}]$, $m \in [0.2, 5]$ (relative).
On \phystwin (\cref{sec:exp_main}), every scene is identified from its own recording, so material and rest lengths are identified jointly on its reconstruction segment.
Over the first six frames (0.2\,s), the geometric loss also compares every observed carrier node with its tracked point, with unit weight, and the fitted per-spring log rest lengths carry the smoothness prior of \cref{eq:ttt} in every update, with $\beta = 1$ instead of the $10^{-6}$ of the refinement, since they are fitted together with the material.

\paragraph{Rest offsets.}
The rest length of \cref{eq:rest}, $\ell_{e,i} = L_{e,i}\,\rho_e(\law)\exp(\delta_{e,i})$, is clamped to $[0.5, 1.5]\,L_{e,i}$.
In the language of continuum mechanics, the rest lengths define a discrete eigenstrain of spring $e$ in interaction $i$~\cite{mura1987micromechanics}, projected onto the spring direction. With $\rho = 1$, the offset that puts the first frame in balance is minus the elastic (logarithmic) strain of spring $e$ in that frame, the sum of the strain due to its load and the strain due to any permanent set of the object.

\paragraph{Refinement through the simulator.}
On \pgrd the released history consists of frames 0, 3 and 6.
Each of the $N = 10$ passes simulates from frame 0 at rest and takes one Adam step (rate 0.01, gradient clip 10) at frames 3 and 6 on the squared distance of tracked points at that frame plus the prior of \cref{eq:ttt} over the $T$ supervised frames, $(\beta/T)\, \bm{\delta}^\top (\mu \mathbf{I} + \mathbf{L}_\cE)\bm{\delta}$ ($\beta = 10^{-6}$, $\mu = 10^{-3}$), and the state is detached between frames.
The offsets are the average of the twenty iterates that follow the steps.
Training interactions receive their offsets by the same procedure before each batch, and the offsets are then frozen while frames 7--119 train the material, with no gradient through the refinement.

\paragraph{Footprint contacts.}
For volumetric objects (the sloth, duster and teddy of \pgrd and the plush bear of the robot study) we compute at the last frame of the history the median node spacing $h$.
If the lowest node is within $3h$ of the table, the nodes within $3h$ of the lowest point form the footprint (for the teddy, all nodes: its whole horizontal extent).
We select 35 anchors in the footprint by farthest-point sampling in the horizontal plane. In each anchor's horizontal Voronoi region, the lowest node receives a contact radius equal to its height, so that it rests on the table through a one-sided impact contact.
The rule completes the contact model for every interaction from its own configuration at $t_h$. For the variant with the material on 64 smooth modes (\cref{sec:s_choices}), point contact in place of the footprint raises the MDE of the teddy from \abTETTeddy{} to \ctTeddy{}\,cm and of the sloth from \abTETSloth{} to \ctSloth{}\,cm.

\paragraph{Training of the material.}
On \pgrd, the simulator starts at frame 6 with the finite-difference velocity $(\vx^6 - \vx^3)/0.1$\,s. The material takes one Adam step after each of the 113 subsequent frames, with gradients truncated to that frame and the configuration carried over without reset to the observations. Training from points simulates four interactions in parallel (2825 steps per epoch), and joint training one at a time (11{,}300 steps per epoch on 100 clips). One-frame truncation keeps the memory of the backward pass constant over the 113 frames, and the carried configuration exposes every update to the error that the material accumulates over the whole prediction.
The geometric loss is the squared distance of the 1000 tracked points, read out from the nodes by inverse-distance weighting.
On \phystwin, it is $\big[\mathrm{CD}^2(\text{target}\!\to\!\text{prediction}) + \tfrac12(\mathrm{MSE}_\text{dense} + \mathrm{MSE}_\text{track})\big]/\bar{L}^2$ with $\bar{L}$ the median rest length (1666 steps per epoch, 300 epochs).
Adam uses $\beta = (0.9, 0.99)$ and per-field learning rates (\cref{tab:s_lr}) with a linear warm-up over five epochs followed by cosine decay to $1\%$.
On \pgrd, training runs for 10 epochs, from points or jointly.

\begin{table}[t]
\centering
\caption{\textbf{Learning rates of the material.} \pgrd and the robot use one tenth of the \phystwin rates for every object.}
\label{tab:s_lr}
\setlength{\tabcolsep}{3pt}
\footnotesize
\begin{adjustbox}{max width=\linewidth}
\begin{tabular}{l ccccc}
\toprule
& stiffness & damping & rest & mass & contact \\
\midrule
\phystwin & $10^{-2}$ & $2\cdot10^{-3}$ & $5\cdot10^{-4}$ & $2\cdot10^{-3}$ & $10^{-3}$ \\
\pgrd     & $10^{-3}$ & $2\cdot10^{-4}$ & $5\cdot10^{-5}$ & $2\cdot10^{-4}$ & $10^{-4}$ \\
\bottomrule
\end{tabular}
\end{adjustbox}
\end{table}

\subsection{Appearance}
\label{sec:s_appearance}

\paragraph{Power Foam.}
In a power diagram~\cite{aurenhammer1987power}, cell $j$, given by a ball with center $\mathbf{c}_j$ and radius $r_j$, contains the points of this ball whose power distance $\|\mathbf{x}-\mathbf{c}_j\|^2 - r_j^2$ is smallest among all cells.
The cells are convex power cells clipped by their balls, which together partition the union of the balls~\cite{edelsbrunner1995union}, and carry a density and a textured color that are volume-rendered in closed form~\cite{govindarajan2025radiantfoam,govindarajan2026powerfoam}.
Each site belongs to the Voronoi cell of the carrier that contains its center (the cell of its nearest fine point on \phystwin and of its nearest node on \pgrd) and attaches to the eight nearest nodes among this cell and the cells within two hops on the carrier graph. With $\mathbf{X}_k = \hat{\vx}^{t_h}_k$ the nodes at $t_h$ and $\bar{\mathbf{X}}_j$, $\bar{\vx}^t_j$ the weighted centers of the support at $t_h$ and at $t$, the weighted cross-covariance of shape matching is
\begin{equation}
\mathbf{A}^t_j = \sum_{k\in\mathcal{N}_j} w_{jk}\big(\hat{\vx}^t_k - \bar{\vx}^t_j\big)\big(\mathbf{X}_k - \bar{\mathbf{X}}_j\big)^{\top},
\label{eq:covariance}
\end{equation}
and a site moves to $\mathbf{c}^t_j = \bar{\vx}^t_j + \mathbf{R}^t_j(\mathbf{c}_j - \bar{\mathbf{X}}_j)$, its local frame and texture axes rotating with $\mathbf{R}^t_j$. Its rotation is the proper rotation closest to $\mathbf{A}^t_j$, computed by a singular value decomposition with the sign of the last axis corrected. Supports whose initial covariance has rank one, as on a rope, use the minimal rotation that takes their principal axis to its current direction.
On real data, the median ball reaches \foamReach{} times the spacing between neighboring centers, so the balls overlap and are clipped by their neighbors (\cref{fig:teaser}). Holes open once the circumradius of neighboring centers exceeds their radius, which at this reach happens at a stretch of 2.0 on a square lattice and 2.4 on a triangular one. At every rendered frame, the bounded power diagram and the adjacency of its cells are rebuilt from the moved balls.
We differentiate the rendering of the diagram built at the current step, so gradients flow to the cell centers and radii and through them to the node positions, and a change of adjacency between steps changes only which faces enter the next rendering.

\paragraph{Initial cells.}
We sample up to 6000 points of the released colored point cloud at $t_h$ (frame 0 on \phystwin, frame 6 on \pgrd) near the carrier by farthest-point sampling.
Each becomes a ball with radius equal to its mean neighbor distance ($k = 8$), density $1/r$ (unit optical depth across one radius), a PCA normal facing the cameras, and a texture initialized to the observed color with 8 texel sites and 8 spherical-Voronoi directions per site.

\begin{figure}[t]
\centering
\includegraphics[width=\linewidth]{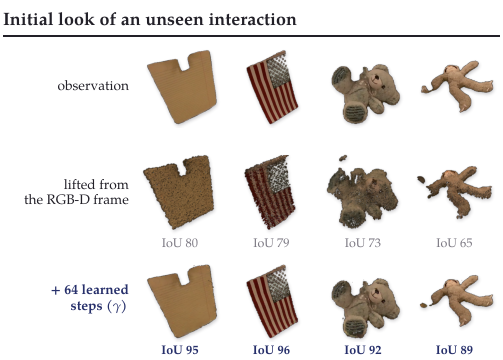}
\caption{\textbf{Initial look} on \pgrd test interactions.
The initial cells from the RGB-D frame are coarse, and 64 steps of the learned render-and-compare optimizer recover print, stripes and fur.
Mask IoU at $t_h$ rises from \aPZeroLiftIoU{} to \aPZeroRefIoU{}, averaged over five objects, three interactions each and four cameras.}
\label{fig:s_p0}
\end{figure}

\paragraph{Learned optimizer.}
For every field $f$ (position, density, radius, orientation, texel sites, texture axes, texture colors, texel heights), a three-layer MLP (width 64) maps eight per-site features, namely the logarithms of the gradient RMS and peak, of the displacement from the initial cells, of the current value and of the Adam step, the active fraction of the gradient, and the step clock $\tau$ and $1-\tau$, to gates $G = \exp(2 \tanh h_f)$.
Positions enter as offsets from the centroid of the initial cells, so translating a recording leaves its gates unchanged.
The update is $\vx' = \vx - \eta_f\, G \odot \hat{\mathbf{m}}/(\sqrt{\hat{\mathbf{v}}} + \epsilon)$ with Adam moments of the stopped rendering gradient and $\epsilon = 10^{-15}$.
A trial step $\vx + 2^{-a}(\vx' - \vx)$, $a = 0, \dots, 7$, is accepted if it does not increase the loss, and sites are then projected to within a fixed distance, the binding distance, of their nearest physical node.
The heads are zero-initialized, so the untrained optimizer is Adam. The meta-gradient flows through all 64 steps into the gates. \Cref{fig:s_p0} shows initial looks on \pgrd test interactions.

\paragraph{Appearance law.}
The network predicts corrections to the texture, density, radius, orientation and position of every cell,
\begin{equation}
\Delta_j(t) = g_\phi\big(\vx^t, \cP_i\big)_j - g_\phi\big(\vx^{t_h}, \cP_i\big)_j ,
\label{eq:s_applaw}
\end{equation}
so the correction vanishes in the configuration at which the initial look was read, and every frame is decoded from $\cP_i$ and the simulated positions.
Except for the normal, every vector that $g_\phi$ reads is expressed in the frame of its cell, given by the cell's normal and tangents.
The initial attributes of a cell are its position relative to the object centroid, its log radius and log density, and its 8 texel sites with their heights, colors and view directions.
The dynamic features (11 values) describe its attachment nodes $k$ with weights $w_k$, positions $\mathbf{X}_k$ at $t_h$ and current positions $\vx_k$, centered at their weighted means.
With the support cross-covariance $\mathbf{A} = \sum_k w_k \vx_k \mathbf{X}_k^{\top}$ and the radius $r^2 = \sum_k w_k \|\mathbf{X}_k\|^2$, they are the six entries of $\mathbf{A}^{\top}\mathbf{A}/r^4$, which is unchanged by any rotation of the current configuration, the log ratio of the current to the initial support radius, the residual of the best affine fit of the support divided by $r$, and the current normal of the cell in world coordinates, the only quantity that sees the world, which we keep because the illumination is fixed in the world.
A translation of the object therefore leaves every input unchanged, and a rotation changes only the normal: the deformation inputs are frame-indifferent~\cite{truesdell2004nonlinear}. Through the world-frame normal, the corrections learn the shading of the training lights, while the initial look carries the lights of each recording.
Two MLPs (width 256) encode the two groups, a normalized fusion combines them, and four message-passing blocks over the 8-nearest-neighbor graph of cells propagate them.
Each edge carries its length and its direction in the frame of the cell that receives the message.
Global pooling and eight zero-initialized output heads follow.
Position corrections are expressed in the cell's frame, squashed by $\tanh$ along each axis and scaled to its attachment radius, which combines the cell radius with its initial distance to its attachment nodes. Texture-direction corrections are also expressed in the cell's frame and turn with it. Radius and density corrections are log-scale (factor 0.35), orientation corrections are axis-angle (0.5) and act in the cell's frame, and color corrections are additive.

\paragraph{Losses and optimization.}
Each rendered view is compared with the observation by
$3\,\mathrm{MSE}_\text{rgb} + 0.25\,\mathrm{MSE}_\alpha + 0.02\,(1 - \mathrm{IoU}_\text{soft}) + 0.2\,(1 - \mathrm{SSIM}) + 0.1\,\mathrm{LPIPS} + 0.02\,\mathcal{L}_\text{cov}$,
where $\mathcal{L}_\text{cov}$ penalizes observed foreground that is not covered.
The same loss drives the 64 steps of the learned optimizer (on all cameras of the frame at $t_h$) and the joint training (on every released frame after $t_h$, with three cameras on \phystwin and one rotating camera on \pgrd), where it is added to the geometric loss.
We use AdamW (learning rate $4\cdot10^{-4}$, two warm-up epochs, cosine decay to $5\%$, gradient clip 10).
On \phystwin, one appearance model serves the 22 scenes. On \pgrd, one serves the five objects with images: each update averages the gradients of one interaction per object.

\paragraph{Costs.}
Runs use one GPU (RTX 5090 or RTX PRO 6000), except the joint training on \pgrd, which uses two. An epoch of the material takes 12 to 31 minutes on \pgrd.

\section{Benchmark protocols}
\label{sec:s_protocol}

\paragraph{\phystwin.}
We use the official 22 scenes, split, evaluator and image masks: the first 70\% of the frames of each scene form the reconstruction segment and the remainder the future segment.
Geometry is read out from the nodes to the evaluation vertices by inverse-distance weighting over 16 neighbors, and the images of camera 0 are compared after removing the hand with the released masks.

\paragraph{\pgrd.}
We follow the released split (training interactions 0 to 99 and test interactions 100 to 119, or 0 to 47 and 48 to 67 for the teddy) and the metrics of the benchmark.
Each interaction has 120 frames. The history is frames 0, 3 and 6, the twin simulates frames 7--119, and 37 frames (9, 12, \dots, 117) are scored.
The MDE is the mean distance of the 1000 tracked points of the benchmark to their predictions, EMD matches the prediction to the dense observed cloud, and image metrics use camera 1.
CD is bidirectional, as the benchmark defines it: the sum of the mean distance from prediction to observation and from observation to prediction.
\ours predicts the tracked points by attaching each to its four nearest nodes at the first frame with inverse-distance weights ($w \propto d^{-2}$), $\mathbf{p}(t) = \mathbf{p}(t_0) + \sum_k w_k (\vx_k(t) - \vx_k(t_0))$.

\paragraph{Clips of a recording.}
In the official chronological split of \pgrd, consecutive clips of a recording overlap by 2\,s. The agreement analysis of \cref{sec:exp_freq} uses training clips at least \agreeGap{} clips apart, which share no frames.

\paragraph{Twin per experiment.}
\Cref{tab:s_variants} lists the configuration of \ours behind every result of the paper. Every model uses one training seed; the one-clip models on the teddy, whose training is unstable, use two (\cref{tab:s_reference}). All $p$-values are two-sided Wilcoxon signed-rank tests on paired test clips, scenes or goals.

\begin{table*}[t]
\centering
\caption{\textbf{Twin per experiment.} Material parameterization, how the rest lengths of an interaction are set, training data and whether images train the physics.}
\label{tab:s_variants}
\footnotesize
\setlength{\tabcolsep}{6pt}
\begin{adjustbox}{max width=\linewidth}
\begin{tabular}{l l l l c}
\toprule
Result & Material & Rest lengths & Training & Images \\
\midrule
\cref{tab:main}, \phystwin & \cref{eq:material} & fitted with the material & 300 ep. & yes \\
\cref{tab:main}, \pgrd & \cref{eq:material} & offsets refined on frames 0, 3, 6 & all clips, 10 ep. & yes (rope: no) \\
\cref{fig:evidence}, \cref{tab:s_fixrest} & \cref{eq:material} & fitted or copied & 300 ep. & no \\
\cref{fig:evidence,fig:bands}, \cref{tab:s_reference} top and bottom & \cref{eq:material} & per variant & all clips, 10 ep. & no \\
\cref{tab:s_reference} middle & \cref{eq:material} & per variant & first clip, 100 epochs & no \\
\cref{tab:s_app} & \cref{eq:material} & physics of \cref{tab:main} fixed & appearance only & no (fixed) \\
\cref{tab:robot} & \cref{eq:material} & per interaction & 50 robot clips & no \\
\bottomrule
\end{tabular}
\end{adjustbox}
\end{table*}

\section{Comparison with the state of the art}
\label{sec:s_sota}

\paragraph{Per-object and per-scene results.}
\Cref{tab:s_phystwin_all} compares every method on \phystwin in reconstruction and future prediction, and \cref{tab:s_phystwin} lists every scene.
\Cref{tab:s_pgrd3d,tab:s_pgrdimg} give every metric of every method on every \pgrd object.
Against the published baselines, \ours is best in \pgBestDyn{} of the 18 per-object MDE, CD and EMD entries and \pgBestApp{} of the 15 appearance entries. On the sloth, its $\mathcal{J}$ is \pgsSlothJ{} against 62.1 for \pgrd, and \cref{sec:s_failures} gives the cause.

\begin{table*}[t]
\centering
\caption{\textbf{\phystwin, all methods,} CD and tracking error in mm. Numbers of other methods are copied from their papers ($^{a}$\,as evaluated in~\cite{aim2026}, $^{b}$\,future prediction only, $^{c}$\,with the decimals of~\cite{physpring2026}). \ours: material and rest lengths identified per spring on the reconstruction segment, as in \cref{tab:main}. Points only: physics trained from tracked points, appearance trained afterwards on the frozen physics (\cref{sec:s_choices}). --: not reported or not evaluated. In all tables, best and second best: \bestbox{}, \secondbox{}.}
\label{tab:s_phystwin_all}
\setlength{\tabcolsep}{3pt}
\footnotesize
\begin{adjustbox}{max width=\linewidth}
\begin{tabular}{l cccccc cccccc}
\toprule
& \multicolumn{6}{c}{Reconstruction} & \multicolumn{6}{c}{Future prediction} \\
\cmidrule(lr){2-7}\cmidrule(lr){8-13}
Method & CD$\downarrow$ & Track$\downarrow$ & IoU$\uparrow$ & PSNR$\uparrow$ & SSIM$\uparrow$ & LPIPS$\downarrow$ & CD$\downarrow$ & Track$\downarrow$ & IoU$\uparrow$ & PSNR$\uparrow$ & SSIM$\uparrow$ & LPIPS$\downarrow$ \\
\midrule
Spring-Gaus~\cite{zhong2024springgaus} & 41 & 50 & 57.6 & 23.45 & 0.928 & 0.102 & 62 & 94 & 46.4 & 22.49 & 0.924 & 0.113 \\
GS-Dynamics~\cite{zhang2024gsdynamics} & 14 & 22 & 72.1 & 26.26 & 0.940 & 0.052 & 41 & 70 & 49.8 & 22.54 & 0.924 & 0.097 \\
\phystwin~\cite{jiang2025phystwin}$^{c}$ & 5.3 & 9.0 & 84.4 & 28.21 & 0.945 & 0.034 & 11.6 & 22.0 & 72.5 & 25.62 & 0.941 & 0.055 \\
PGND~\cite{zhang2025pgnd}$^{a}$ & 9 & 13 & 82.1 & 28.23 & 0.949 & 0.033 & 24 & 44 & 60.3 & 24.43 & 0.938 & 0.069 \\
PhysWorld~\cite{physworld2025}$^{b}$ & -- & -- & -- & -- & -- & -- & 10 & 21 & 73.3 & 25.94 & 0.941 & 0.055 \\
PhySPRING~\cite{physpring2026} & 4.4 & 8.0 & 85.3 & 28.91 & 0.950 & 0.028 & 9.6 & 19.7 & 72.6 & 26.24 & 0.945 & 0.049 \\
NeuSpring~\cite{neuspring2026} & 4.3 & 7.7 & 86.2 & 28.66 & 0.947 & 0.031 & 8.7 & 17.5 & 75.9 & 26.36 & 0.944 & 0.049 \\
MatPhys~\cite{matphys2026} & 6 & 9 & 84.1 & 28.38 & 0.943 & 0.036 & 8 & 15 & \second{79.8} & \second{26.72} & \second{0.946} & \second{0.046} \\
AIM~\cite{aim2026} & 6 & 7 & 87.0 & \second{29.47} & \second{0.952} & \second{0.025} & 14 & 20 & 69.8 & 25.92 & 0.943 & 0.055 \\
\ours, points only & \second{\geoRecCD} & \best{\geoRecTrk} & \second{\geoRecIoU} & -- & -- & \geoRecLP & \second{\geoFutCD} & \best{\geoFutTrk} & \geoFutIoU & -- & -- & \geoFutLP \\
\midrule
\textbf{\ours} & \best{\ptRecCD} & \second{\ptRecTrk} & \best{\ptRecIoU} & \best{\ptRecPSNR} & \best{\ptRecSSIM} & \best{\ptRecLPIPS} & \best{\ptFutCD} & \second{\ptFutTrk} & \best{\ptFutIoU} & \best{\ptFutPSNR} & \best{\ptFutSSIM} & \best{\ptFutLPIPS} \\
\bottomrule
\end{tabular}
\end{adjustbox}
\end{table*}

\begin{table}[t]
\centering
\caption{\textbf{Per-scene results of \ours on \phystwin} (mm; release names, colors as in \cref{fig:s_recorded}). The aggregate in \cref{tab:main} is frame-weighted, as in the official evaluator.}
\label{tab:s_phystwin}
\setlength{\tabcolsep}{3pt}
\scriptsize
\begin{adjustbox}{max width=\linewidth}
\begin{tabular}{l cc cc}
\toprule
& \multicolumn{2}{c}{Reconstruction} & \multicolumn{2}{c}{Future} \\
\cmidrule(lr){2-3}\cmidrule(lr){4-5}
Scene & CD & Track & CD & Track \\
\midrule
double\_lift\_cloth\_1 (green) & 2.99 & 1.41 & 5.93 & 10.04 \\
double\_lift\_cloth\_3 (gray) & 2.26 & 1.47 & 6.55 & 7.17 \\
double\_lift\_sloth & 2.93 & 1.80 & 8.97 & 12.67 \\
double\_lift\_zebra & 3.21 & 2.27 & 12.10 & 23.54 \\
double\_stretch\_sloth & 3.53 & 2.23 & 4.63 & 5.43 \\
double\_stretch\_zebra & 3.43 & 2.38 & 4.27 & 6.18 \\
rope\_double\_hand & 3.18 & 3.07 & 3.78 & 7.45 \\
single\_clift\_cloth\_1 & 2.80 & 1.14 & 5.07 & 7.01 \\
single\_clift\_cloth\_3 & 1.85 & 2.22 & 4.02 & 7.54 \\
single\_lift\_cloth (red) & 5.18 & 5.08 & 12.13 & 22.20 \\
single\_lift\_cloth\_1 & 3.79 & 2.71 & 11.60 & 17.16 \\
single\_lift\_cloth\_3 & 3.67 & 2.38 & 8.08 & 21.51 \\
single\_lift\_cloth\_4 (blue) & 4.33 & 3.57 & 13.68 & 27.62 \\
single\_lift\_dinosor & 3.79 & 3.36 & 14.24 & 19.58 \\
single\_lift\_rope & 3.01 & 2.35 & 5.46 & 9.75 \\
single\_lift\_sloth & 2.89 & 1.66 & 18.49 & 28.23 \\
single\_lift\_zebra & 2.80 & 1.77 & 16.14 & 16.13 \\
single\_push\_rope & 3.35 & 2.76 & 3.93 & 5.98 \\
single\_push\_rope\_1 & 2.75 & 2.33 & 5.20 & 6.71 \\
single\_push\_rope\_4 & 2.81 & 3.89 & 3.80 & 6.62 \\
single\_push\_sloth & 3.72 & 2.99 & 6.90 & 8.65 \\
weird\_package & 4.68 & 3.51 & 7.17 & 14.58 \\
\midrule
All (frame-weighted) & \ptRecCD & \ptRecTrk & \ptFutCD & \ptFutTrk \\
\bottomrule
\end{tabular}
\end{adjustbox}
\end{table}

\begin{table*}[t]
\centering
\caption{\textbf{\pgrd benchmark, dynamics of all methods} (cm, 20 test interactions per object). Baselines as reported by \pgrd~\cite{patel2026pgrd}. \ours registers every test clip from its own history; $^{\ast}$along the recording, from the preceding clip (\cref{sec:s_impl}).}
\label{tab:s_pgrd3d}
\setlength{\tabcolsep}{2.4pt}
\scriptsize
\begin{adjustbox}{max width=\linewidth}
\begin{tabular}{l ccc ccc ccc ccc ccc ccc}
\toprule
& \multicolumn{3}{c}{Paper} & \multicolumn{3}{c}{Flag} & \multicolumn{3}{c}{Duster} & \multicolumn{3}{c}{Sloth} & \multicolumn{3}{c}{Teddy} & \multicolumn{3}{c}{Rope} \\
\cmidrule(lr){2-4}\cmidrule(lr){5-7}\cmidrule(lr){8-10}\cmidrule(lr){11-13}\cmidrule(lr){14-16}\cmidrule(lr){17-19}
Method & MDE & CD & EMD & MDE & CD & EMD & MDE & CD & EMD & MDE & CD & EMD & MDE & CD & EMD & MDE & CD & EMD \\
\midrule
Spring-mass & 2.3 & 1.7 & 1.8 & 5.7 & 9.1 & 4.9 & 3.8 & 4.7 & 1.9 & 3.2 & 2.9 & 1.5 & 5.8 & 5.1 & 2.9 & 4.4 & 4.5 & 2.4 \\
MPM & 15.5 & 14.8 & 11.4 & 23.1 & 23.6 & 19.4 & 6.0 & 5.2 & 2.8 & 7.4 & 7.1 & 3.9 & -- & -- & -- & 7.3 & 6.1 & 3.9 \\
GS-Dynamics & 3.0 & 5.0 & 2.1 & 30.9 & 49.1 & 24.5 & 5.1 & 6.3 & 2.8 & 7.7 & 6.5 & 3.1 & 1.5 & 2.7 & 0.8 & 5.5 & 6.6 & 3.0 \\
PGND & 2.1 & 2.2 & 1.5 & 3.2 & 4.3 & 2.3 & 3.8 & 4.0 & 1.6 & 4.0 & 3.2 & 1.6 & 1.6 & 1.6 & 0.8 & 3.3 & 2.7 & 1.4 \\
Diff.\ Spring-mass & 1.9 & \second{1.5} & 1.6 & 4.6 & 6.8 & 3.9 & 3.5 & 4.3 & 1.6 & \second{2.9} & 2.8 & 1.6 & 4.6 & 3.8 & 2.3 & 3.5 & 3.4 & 1.9 \\
\pgrd & 1.7 & \best{1.3} & 1.4 & 2.8 & 4.3 & 2.2 & 2.9 & 3.8 & 1.4 & \best{2.7} & \second{2.6} & \second{1.4} & 1.3 & 1.3 & 0.6 & 2.6 & 2.3 & 1.2 \\
\midrule
\textbf{\ours} & \second{\pgsPaperMDE} & \pgsPaperCD & \second{\pgsPaperEMD} & \best{\pgsFlagMDE} & \best{\pgsFlagCD} & \best{\pgsFlagEMD} & \best{\pgsDusterMDE} & \best{\pgsDusterCD} & \best{\pgsDusterEMD} & \pgsSlothMDE & \pgsSlothCD & \pgsSlothEMD & \best{\pgsTeddyMDE} & \best{\pgsTeddyCD} & \best{\pgsTeddyEMD} & \best{\pgsRopeMDE} & \second{\pgsRopeCD} & \second{\pgsRopeEMD} \\
\ours$^{\ast}$ & \best{\pgPaperMDE} & \pgPaperCD & \best{\pgPaperEMD} & \second{\pgFlagMDE} & \second{\pgFlagCD} & \second{\pgFlagEMD} & \second{\pgDusterMDE} & \second{\pgDusterCD} & \second{\pgDusterEMD} & \pgSlothMDE & \best{\pgSlothCD} & \best{\pgSlothEMD} & \second{\pgTeddyMDE} & \second{\pgTeddyCD} & \second{\pgTeddyEMD} & \second{\pgRopeMDE} & \best{\pgRopeCD} & \best{\pgRopeEMD} \\
\bottomrule
\end{tabular}
\end{adjustbox}
\end{table*}

\begin{table*}[t]
\centering
\caption{\textbf{\pgrd benchmark, appearance of all methods} (camera~1, 37 predicted frames, $\mathcal{J}$ and $\mathcal{F}$ in \%). Baselines as reported by \pgrd~\cite{patel2026pgrd}. The rope is released without camera frames, so \ours is not evaluated on it. $^{\ast}$As in \cref{tab:s_pgrd3d}.}
\label{tab:s_pgrdimg}
\setlength{\tabcolsep}{2.4pt}
\scriptsize
\begin{adjustbox}{max width=\linewidth}
\begin{tabular}{l ccc ccc ccc ccc ccc ccc}
\toprule
& \multicolumn{3}{c}{Paper} & \multicolumn{3}{c}{Flag} & \multicolumn{3}{c}{Duster} & \multicolumn{3}{c}{Sloth} & \multicolumn{3}{c}{Teddy} & \multicolumn{3}{c}{Rope} \\
\cmidrule(lr){2-4}\cmidrule(lr){5-7}\cmidrule(lr){8-10}\cmidrule(lr){11-13}\cmidrule(lr){14-16}\cmidrule(lr){17-19}
Method & $\mathcal{J}$ & $\mathcal{F}$ & LPIPS & $\mathcal{J}$ & $\mathcal{F}$ & LPIPS & $\mathcal{J}$ & $\mathcal{F}$ & LPIPS & $\mathcal{J}$ & $\mathcal{F}$ & LPIPS & $\mathcal{J}$ & $\mathcal{F}$ & LPIPS & $\mathcal{J}$ & $\mathcal{F}$ & LPIPS \\
\midrule
Spring-mass & 68.2 & 47.1 & 0.056 & 46.0 & 20.8 & 0.099 & 66.6 & 53.2 & 0.070 & 53.0 & 57.6 & 0.059 & 54.3 & 47.3 & 0.036 & 31.7 & 65.9 & 0.026 \\
MPM & 45.1 & 47.3 & 0.065 & 37.8 & 24.9 & 0.091 & 59.2 & 50.0 & 0.068 & 52.2 & 51.3 & 0.077 & -- & -- & -- & 24.4 & 49.2 & 0.038 \\
GS-Dynamics & 55.7 & 49.5 & 0.057 & 50.8 & 25.4 & 0.088 & 51.3 & 41.1 & 0.064 & 37.0 & 35.9 & 0.105 & 75.2 & 77.1 & 0.022 & 5.3 & 19.5 & 0.052 \\
PGND & 70.8 & 53.9 & 0.052 & 54.7 & 26.5 & 0.089 & 66.9 & 52.9 & 0.066 & \second{58.6} & 55.3 & 0.065 & 71.3 & 72.7 & 0.020 & 31.8 & 58.7 & 0.026 \\
Diff.\ Spring-mass & 71.0 & 49.8 & 0.050 & 49.8 & 22.2 & 0.089 & 67.0 & 54.5 & 0.064 & 55.8 & 60.3 & 0.054 & 58.2 & 50.5 & 0.033 & \second{34.5} & \second{69.5} & \second{0.024} \\
\pgrd & 75.3 & 59.1 & 0.049 & 55.4 & 26.8 & 0.085 & 67.7 & 55.1 & 0.059 & \best{62.1} & \best{63.0} & 0.054 & 78.2 & 80.3 & 0.017 & \best{39.5} & \best{73.8} & \best{0.023} \\
\midrule
\textbf{\ours} & \second{\pgsPaperJ} & \best{\pgsPaperF} & \best{\pgsPaperLP} & \best{\pgsFlagJ} & \best{\pgsFlagF} & \best{\pgsFlagLP} & \best{\pgsDusterJ} & \best{\pgsDusterF} & \best{\pgsDusterLP} & \pgsSlothJ & \pgsSlothF & \second{\pgsSlothLP} & \best{\pgsTeddyJ} & \best{\pgsTeddyF} & \best{\pgsTeddyLP} & -- & -- & -- \\
\ours$^{\ast}$ & \best{\pgPaperJ} & \second{\pgPaperF} & \second{\pgPaperLP} & \second{\pgFlagJ} & \second{\pgFlagF} & \second{\pgFlagLP} & \second{\pgDusterJ} & \second{\pgDusterF} & \second{\pgDusterLP} & \pgSlothJ & \second{\pgSlothF} & \best{\pgSlothLP} & \second{\pgTeddyJ} & \second{\pgTeddyF} & \best{\pgTeddyLP} & -- & -- & -- \\
\bottomrule
\end{tabular}
\end{adjustbox}
\end{table*}

\paragraph{Sources of the gain on \phystwin.}
Against the 22.0\,mm published for \phystwin, our identification with copied rest lengths, trained from points, reaches a future tracking error of \fixRestFutTrk{}\,mm after 300 epochs and \fixRestThirtyFutTrk{}\,mm after 30 epochs. Thirty epochs give as many updates per frame as the 200 iterations of \phystwin. This gain includes the spatial identification of damping and mass, which \phystwin keeps global: with one object-wide value each, instead of one per spring and per node, the error averaged over the evaluations at epochs 20 to \ablDMEpochs{} rises from \ablDMBase{} to \ablDMFut{}\,mm, and it rises at every one of these epochs. Fitting the rest lengths, all else equal, then lowers the error from \fixRestFutTrk{} to \poFutTrk{}\,mm (\cref{sec:s_moment}).

\begin{figure*}[t]
\centering
\includegraphics[width=\textwidth]{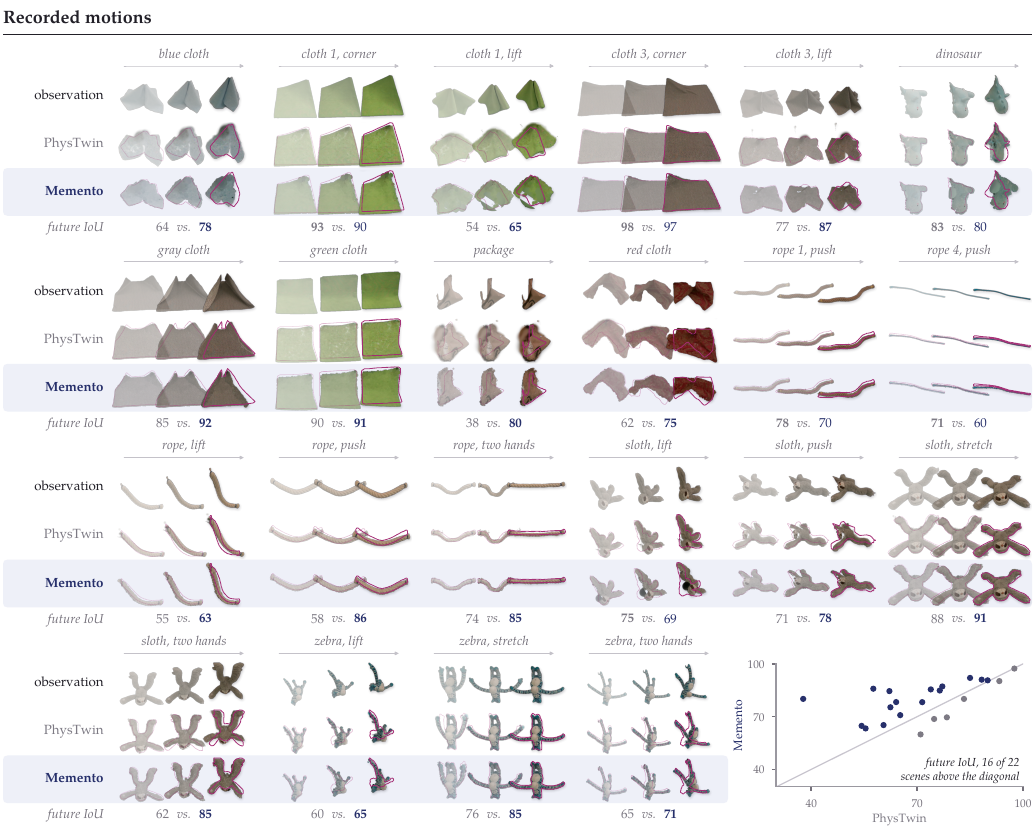}
\caption{\textbf{\phystwin as released and \ours.} Predicted future frames of all 22 \phystwin scenes, left to right in time, up to the last frame of each, outlined by the observed silhouette, with the future IoU of \phystwin and of \ours under each scene. Every prediction is rendered at twice the camera resolution.}
\label{fig:s_recorded}
\end{figure*}

\paragraph{\phystwin as released.}
\Cref{fig:s_recorded} compares \ours with \phystwin as its authors released it~\cite{jiang2025phystwin}: its trained physics and its Gaussians, fitted to the first frame for 10{,}000 iterations, moved by its own interpolation along its predicted trajectory and rendered as its renderer does. On every third future frame of all 22 scenes, with the official image metric, the future IoU averaged over scenes is 71.8 for \phystwin and 79.2 for \ours (\cref{tab:main} weights scenes by their frames instead), higher for \ours on 16 scenes, and the mean LPIPS 0.052 and 0.040, lower for \ours on 15.

\paragraph{Images and the physics.}
\Cref{tab:s_joint} compares the joint model of \cref{tab:main} with the same physics trained from points alone. Training with images lowers the reconstruction Chamfer distance from \poRecCD{} to \ptRecCD{}\,mm, and the future metrics stay within half a millimeter.

\begin{table}[t]
\centering
\caption{\textbf{Images and the physics.} \phystwin, official evaluation, CD and tracking error in mm, 300 epochs. Points only: physics trained from tracked points. Points and pixels: the joint model of \cref{tab:main}.}
\label{tab:s_joint}
\setlength{\tabcolsep}{2.4pt}
\footnotesize
\begin{adjustbox}{max width=\linewidth}
\begin{tabular}{l cc cc}
\toprule
& \multicolumn{2}{c}{Reconstruction} & \multicolumn{2}{c}{Future prediction} \\
\cmidrule(lr){2-3}\cmidrule(lr){4-5}
Trained on & CD$\downarrow$ & Track$\downarrow$ & CD$\downarrow$ & Track$\downarrow$ \\
\midrule
points only & \poRecCD & \best{\poRecTrk} & \poFutCD & \best{\poFutTrk} \\
\textbf{points and pixels} & \best{\ptRecCD} & \ptRecTrk & \best{\ptFutCD} & \ptFutTrk \\
\bottomrule
\end{tabular}
\end{adjustbox}
\end{table}

\section{Object and moment}
\label{sec:s_moment}

\paragraph{Variants of \cref{tab:s_reference} and \cref{fig:evidence}.}
For every \pgrd object, every variant, like the reference \ours, is trained from points with the recipe and schedule of \ours, for 10 epochs on all clips or 100 epochs on the first training clip, and tested as it is trained.
\emph{One correction for all interactions}: $\state_i = \mathbf{0}$ in training and test, so the rest length of spring $e$ in interaction $i$ is $L_{e,i}\,\rho_e$, with the rest scale $\rho_e$ learned with the material and shared by all interactions. It differs from \ours only in the offsets.
\emph{Offsets alone}: $\rho = 1$, no rest scale, and the offsets refined as in \ours, the offsets-only case of \cref{eq:rest}. It predicts no better than the copied first frame ($p{=}\coCopyP$), and \ours errs less on \coMementoTenClips{} of the 120 clips ($p{=}\coMementoTenP$): the rest scale and the offsets work together.
\emph{First frame as rest shape}: $\rho = 1$ and $\state_i = \mathbf{0}$, so every spring rests at its first-frame length. It is the assumption of \phystwin, of the spring-mass core of \pgrd and of the spring-mass baselines.
\emph{Offsets from a static history}: \ours with one change, in training and test: the history that refines the offsets is the first frame repeated, with the gripper held at its first-frame pose. The offsets are then refined toward a balance of the twin at its first frame under the shared material, the aim of inverse statics~\cite{twigg2011sagfree,chen2014asymptotic}, with the same refinement and the same number of passes instead of a direct solve.
\emph{One clip} (middle block): every variant is trained on the first training clip alone and tested on the 20 test clips. The rest scale learned there holds the moment of that one clip and carries it into every test clip, so copying, which learns no rest scale, predicts the test clips best on average. Even so, \ours errs less than the rest scale without offsets on \psKOneNoRestObjects{} objects. The teddy shows why offsets matter: without them, its training loss rises, twofold over the 10 epochs with all clips and three- to thirteenfold with one clip (two seeds), whereas that of \ours falls with all clips.
\emph{Test-time edits}: the offsets of the 10-epoch \ours are removed, replaced by those of the preceding test clip of the same object (the first takes those of the last), reduced to their low or high band alone, or given the low or high band of that clip in place of their own. Consecutive clips of a recording share 2\,s, and all test clips share one carrier.

\begin{table}[t]
\centering
\caption{\textbf{Rest shapes on \pgrd, per object.} MDE (cm), physics from points, material per spring. Top: all clips. Middle: one clip. Bottom: test-time edits of the offsets of \ours (top block). Low band: span of the 64 smoothest modes of the carrier graph. High band: its complement. $^\dagger$Training diverges for both seeds. Seed 1 is shown, seed 0 gives 8.54. $^\ddagger$Seed 1 is shown, seed 0 diverges and gives \prov{2.52}.}
\label{tab:s_reference}
\scriptsize
\setlength{\tabcolsep}{1.6pt}
\begin{adjustbox}{max width=\linewidth}
\begin{tabular}{@{}l cccccc c@{}}
\toprule
Twin & Paper & Flag & Duster & Sloth & Teddy & Rope & Mean \\
\midrule
One correction for all interactions & \psNoRestPaper & \psNoRestFlag & \psNoRestDuster & \psNoRestSloth & \psNoRestTeddy & \psNoRestRope & \psNoRestMean \\
Offsets alone & \coPaper & \coFlag & \coDuster & \best{\coSloth} & \coTeddy & \coRope & \coMean \\
First frame as rest shape & \psCopyPaper & \psCopyFlag & \psCopyDuster & \psCopySloth & \second{\psCopyTeddy} & \best{\psCopyRope} & \second{\psCopyMean} \\
Offsets from a static history & \best{\isPaper} & \second{\isFlag} & \second{\isDuster} & \isSloth & \isTeddy & \isRope & \second{\isMean} \\
\textbf{\ours} & \best{\psPaper} & \best{\psFlag} & \best{\psDuster} & \second{\psSloth} & \best{\psTeddy} & \second{\psRope} & \best{\psMean} \\
\midrule
One correction for all interactions & \psKOneNoStatePaper & \psKOneNoStateFlag & \psKOneNoStateDuster & \psKOneNoStateSloth & \psKOneNoStateTeddy$^\dagger$ & \psKOneNoStateRope & \psKOneNoStateMean \\
First frame as rest shape & \best{\psKOneCopyPaper} & \second{\psKOneCopyFlag} & \best{\psKOneCopyDuster} & \best{\psKOneCopySloth} & \best{\psKOneCopyTeddy} & \second{\psKOneCopyRope} & \best{\psKOneCopyMean} \\
\textbf{\ours} & \second{\psKOnePaper} & \best{\psKOneFlag} & \second{\psKOneDuster} & \second{\psKOneSloth} & \second{\psKOneTeddy$^\ddagger$} & \best{\psKOneRope} & \second{\psKOneMean} \\
\midrule
Offsets removed & \psTrOnlyPaper & \psTrOnlyFlag & \psTrOnlyDuster & \psTrOnlySloth & \psTrOnlyTeddy & \psTrOnlyRope & \psTrOnlyMean \\
Offsets of the preceding clip & \psSwapPaper & \psSwapFlag & \psSwapDuster & \psSwapSloth & \psSwapTeddy & \psSwapRope & \psSwapMean \\
Low band only & \psBandLowPaper & \psBandLowFlag & \psBandLowDuster & \psBandLowSloth & \psBandLowTeddy & \psBandLowRope & \psBandLowMean \\
High band only & \psBandHighPaper & \psBandHighFlag & \psBandHighDuster & \psBandHighSloth & \psBandHighTeddy & \psBandHighRope & \psBandHighMean \\
Low band of the preceding clip & \psBandSwLPaper & \psBandSwLFlag & \psBandSwLDuster & \psBandSwLSloth & \psBandSwLTeddy & \psBandSwLRope & \psBandSwLMean \\
High band of the preceding clip & \psBandSwHPaper & \psBandSwHFlag & \psBandSwHDuster & \psBandSwHSloth & \psBandSwHTeddy & \psBandSwHRope & \psBandSwHMean \\
\bottomrule
\end{tabular}
\end{adjustbox}
\end{table}

\paragraph{Copied and fitted rest lengths on \phystwin.}
\Cref{tab:s_fixrest} compares, trained from points for 300 epochs with the same configuration otherwise, rest lengths copied from the first frame (every spring rests at its frame-0 length, as in \phystwin) with rest lengths fitted per spring together with the material. Copying lowers the reconstruction Chamfer distance, raises the tracking error in reconstruction and future prediction, and widens the identified stiffness on every scene (\cref{fig:evidence}). Fitted rest lengths track the future better on \fitBetterScenes{} of the 22 scenes.

\begin{table}[t]
\centering
\caption{\textbf{Copied and fitted rest lengths on \phystwin.} Official evaluation, CD and tracking error in mm, physics trained from points for 300 epochs. Stiffness spread: median over scenes of the interquartile range of the natural-log stiffness per spring, whose exponential is the quartile ratio of \cref{sec:exp_moment}.}
\label{tab:s_fixrest}
\setlength{\tabcolsep}{2.6pt}
\footnotesize
\begin{adjustbox}{max width=\linewidth}
\begin{tabular}{l cc cc c}
\toprule
& \multicolumn{2}{c}{Reconstruction} & \multicolumn{2}{c}{Future} & \\
\cmidrule(lr){2-3}\cmidrule(lr){4-5}
Rest lengths & CD$\downarrow$ & Track$\downarrow$ & CD$\downarrow$ & Track$\downarrow$ & Spread \\
\midrule
\phystwin, published & 5.3 & 9.0 & 11.6 & 22.0 & -- \\
first frame as rest shape & \best{\fixRestRecCD} & \second{\fixRestRecTrk} & \second{\fixRestFutCD} & \second{\fixRestFutTrk} & \stiffIQRCopy \\
\textbf{fitted} & \second{\poRecCD} & \best{\poRecTrk} & \best{\poFutCD} & \best{\poFutTrk} & \stiffIQRFit \\
\bottomrule
\end{tabular}
\end{adjustbox}
\end{table}

\paragraph{Stiffness spread.}
For every scene, the stiffness of every spring follows \cref{eq:s_law} (object-wide value, length-class value and per-spring term) and is clipped to the bounds of the solver, $[10^{-6}, 10^{6}]$. The spread is the interquartile range of its natural logarithm over the springs of the scene, at epoch 300. On \pgrd, the models of \cref{tab:s_reference} show the same at epoch 10. Over paper, flag, duster, sloth, teddy and rope, the spread is 1.04, 0.59, 1.78, 1.38, 0.52, 1.54 for \ours and 2.24, 0.75, 2.15, 3.23, 0.49, 2.23 with the first frame copied, wider on five of the six (median quartile ratio \pgStiffCopy{} against \pgStiffOurs{} for \ours).

\paragraph{Against the copied first frame.}
Against the twin that copies its first frame as rest shape, whose springs start at rest, \ours is level in the first 0.6\,s (it errs \psCopyEarlyLoss{} more, $p{=}\psCopyEarlyP$) and errs less from then on: \prov{8.6\%} from 0.6 to 1.2\,s ($p{=}\prov{0.047}$), \psCopyLateGain{} from 1.2 to 2.4\,s ($p{=}\psCopyLateP$), \prov{7.1\%} after 2.4\,s ($p{=}\prov{0.0001}$) and \psCopyWholeGain{} over a whole clip (better on \psCopyWholeClips{} clips, $p{=}\psCopyWholeP$). Over a whole clip, the copy errs more on five objects, from 4\% on the sloth to 17\% on the flag, and 3\% less on the rope, where it leads for the first 2.4\,s (\cref{tab:s_reference}).

\begin{figure}[t]
\centering
\includegraphics[width=0.95\linewidth]{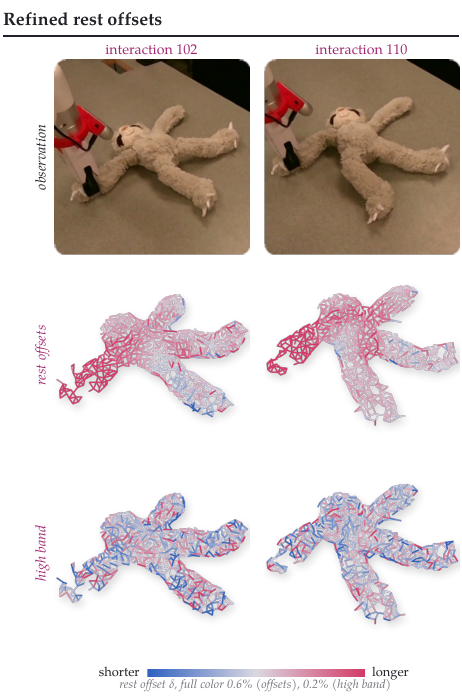}
\caption{\textbf{Refined rest offsets} of two \pgrd sloth test interactions: the observation at $t_h$ and, on the registered first frame of each interaction, every drawn spring colored by its rest offset $\delta$, which shortens (blue) or lengthens (rose) the rest length given by the rest scale. The offsets differ between interactions of one object, most clearly in their high band (bottom), the part outside the 64 smoothest modes of the carrier graph, drawn on its own scale.}
\label{fig:s_slothstate}
\end{figure}

\paragraph{Magnitude of the offsets.}
The offsets are small, \psStateRMS{} RMS of a rest length, whereas the first-frame length of a spring varies across the clips of an object by \lenSpreadMin{} to \lenSpreadMax{}. \Cref{fig:s_slothstate} shows the offsets of two sloth clips.

\paragraph{Hold test.}
Every test clip is simulated for 0.2\,s from its first frame with the gripper held still, without and with the offsets, and the mean displacement of the nodes is its drift. The offsets lower the drift from \psHoldZero{} to \psHoldOurs{}\,mm, on \psHoldClips{} of the 120 clips: from 28.5 to 10.1\,mm on the rope, 18.4 to 7.7 on the sloth, 11.5 to 8.5 on the duster, 18.6 to 17.2 on the flag, which swings at its first frame, 5.3 to 4.8 on the teddy, and not on the paper (5.9 and 5.9). Per clip, the drift removed and the error removed in the first 0.6\,s correlate with $r{=}\psHoldCorr$ (Spearman 0.72): the offsets help where they bring the first frame closer to a balance of the twin.

\paragraph{Lifetime of the offsets (\cref{tab:s_life}).}
For every test clip of the six \pgrd objects, the 10-epoch \ours of \cref{tab:s_reference} (material per spring) predicts once with the refined rest offsets and once without them, and the official MDE is taken per scored frame. Pooled over the 120 clips, the offsets lower the error of the first 0.6\,s by \psLifeEarly{} (on \psLifeEarlyClips{} clips, Wilcoxon $p{<}\psLifeEarlyP$) and that after 2.4\,s by \psLifeLate{} (on \psLifeLateClips{} clips, $p{<}\psLifeLateP$). The effect is largest in the first 0.6\,s on all objects but the paper, where it is as large from 1.2 to 2.4\,s, and lasts longest on the rope, where it still removes \prov{41\%} after 2.4\,s.

\paragraph{Offsets from a static history.}
Refined on a static history instead of the recorded one, the offsets predict worse. Over a whole clip, \ours errs less (\psMeanTTT{} against \isMean{}\,cm, on \isWholeClips{} of the 120 clips, $p{=}\isWholeP$): on five objects, with a tie on the paper. In the first 0.6\,s it errs \isEarlyGain{} less (on \isEarlyClips{} clips, $p{=}\isEarlyP$); the static history leads only on the paper. Over a whole clip, the static history predicts no better than copying (\isCopyGain{} less error, on \isCopyClips{} clips, $p{=}\isCopyP$). A balance of the first frame is thus not the whole moment: the motion of the recorded history refines the offsets beyond it. \ours and the static history both keep the correction per interaction and improve on a correction shared by all interactions (\psNoRestMean{}\,cm).

\begin{table}[t]
\centering
\caption{\textbf{Lifetime of the rest offsets.} Reduction of the MDE by the refined rest offsets (\%, negative: increase), by time after $t_h$, and the number of the 20 test clips whose MDE in the first 0.6\,s the offsets lower.}
\label{tab:s_life}
\footnotesize
\setlength{\tabcolsep}{4pt}
\begin{adjustbox}{max width=\linewidth}
\begin{tabular}{l rrrr c}
\toprule
& 0--0.6\,s & 0.6--1.2\,s & 1.2--2.4\,s & 2.4--3.7\,s & Clips \\
\midrule
Paper & 14 & 3 & 15 & 9 & 12 \\
Flag & 33 & 5 & 12 & 0 & 20 \\
Duster & 19 & 12 & 6 & 7 & 20 \\
Sloth & 47 & 24 & 16 & 10 & 20 \\
Teddy & 16 & 12 & 7 & 4 & 14 \\
Rope & 61 & 53 & 43 & 41 & 20 \\
\midrule
All clips & 40 & 23 & 21 & 16 & 106 of 120 \\
\bottomrule
\end{tabular}
\end{adjustbox}
\end{table}

\section{Spatial structure of the rest offsets}
\label{sec:s_freq}

\paragraph{Where the split is placed.}
\Cref{tab:s_sweep} moves the split between the low and the high band and compares it with a random split. For every test clip, the offsets refined by \ours are projected on the $K$ smoothest modes of the carrier graph (the eigenvectors of the graph Laplacian of the carrier, averaged over the two nodes of each spring and orthonormalized), on a random subspace of the same dimension, or on the complement of either, and the twin predicts with the result. With $K = 1000$, the number of nodes, the smooth subspace holds every offset field that a field on the nodes can express. The smooth modes remove several times more error than random directions at every $K$ and on all six objects, and at every $K$ most of the effect lies in the complement: the offsets act at the scale of single springs, and none of these smooth subspaces holds their effect.

\begin{table}[t]
\centering
\caption{\textbf{Where the split is placed.} Error of the first 0.6\,s removed by projected offsets on \pgrd, in \% of the error without offsets (120 test clips, all offsets: \prov{39.3} in the runs of this table). Smooth: the $K$ smoothest modes of the carrier graph. Random: a random subspace of dimension $K$ (two draws for $K = 64$).}
\label{tab:s_sweep}
\footnotesize
\setlength{\tabcolsep}{5pt}
\begin{adjustbox}{max width=\linewidth}
\begin{tabular}{r cc cc}
\toprule
& \multicolumn{2}{c}{Projection} & \multicolumn{2}{c}{Complement} \\
\cmidrule(lr){2-3}\cmidrule(lr){4-5}
$K$ & Smooth & Random & Smooth & Random \\
\midrule
16 & \prov{2.7} & \prov{0.0} & \prov{37.8} & \prov{39.2} \\
64 & \prov{4.0} & \prov{$-$0.1} & \prov{37.2} & \prov{39.3} \\
256 & \prov{6.7} & \prov{0.5} & \prov{36.5} & \prov{38.9} \\
1000 & \prov{13.8} & \prov{2.7} & \prov{33.4} & \prov{38.9} \\
\bottomrule
\end{tabular}
\end{adjustbox}
\end{table}

\paragraph{Agreement of the offsets across clips.}
For every \pgrd object, we take the offsets $\state_i$ of all training clips from the 10-epoch \ours of \cref{tab:s_reference}, center each over its springs, and split it into its projection on the 64 edge-averaged smoothest modes of the carrier graph (low band) and the remainder (high band). For every pair of clips at least \agreeGap{} clips apart, which share no frames, we compute the Pearson correlation of the two low bands and of the two high bands, and report the median over pairs (\cref{tab:s_agree}). The control projects the same offsets on random 64-dimensional subspaces of the spring space. On all six objects, the low band agrees more than the high band and more than every random draw. Overlapping clip pairs give the same ordering.

\begin{table}[t]
\centering
\caption{\textbf{Agreement of the offsets across clips} on \pgrd, median Pearson correlation over pairs of training clips at least \agreeGap{} clips apart. Random: random 64-dimensional subspaces, mean and range over draws.}
\label{tab:s_agree}
\setlength{\tabcolsep}{3pt}
\footnotesize
\begin{adjustbox}{max width=\linewidth}
\begin{tabular}{l ccc c}
\toprule
Object & Low band & High band & Random & Range \\
\midrule
Paper & 0.77 & 0.24 & 0.58 & 0.57--0.61 \\
Flag & 0.52 & 0.20 & 0.37 & 0.30--0.42 \\
Duster & 0.14 & 0.06 & 0.08 & 0.06--0.12 \\
Sloth & 0.20 & 0.13 & 0.16 & 0.13--0.19 \\
Teddy & 0.11 & 0.02 & 0.05 & 0.02--0.06 \\
Rope & 0.09 & 0.02 & 0.03 & 0.03--0.04 \\
\bottomrule
\end{tabular}
\end{adjustbox}

\end{table}

\paragraph{Offsets changed at test time.}
\Cref{tab:s_state} supports \cref{sec:exp_freq}: the gain of the offsets is tied to each spring and to the rest lengths. It applies the edits of \cref{sec:s_moment} to the 10-epoch \ours whose material is held on the 64 smooth modes (\cref{tab:s_perspring}, \cref{sec:s_choices}). As in \cref{tab:s_reference}, removing the offsets raises the mean error, here to \trOnlyMean{}\,cm, and the offsets of the preceding clip give \abSwapMean{}\,cm, as no offsets do, whereas with the material per spring they keep part of the gain (\cref{tab:s_reference}). Offsets permuted over the springs and offsets refined for stiffness and damping instead of rest lengths perform like no offsets, and adding material offsets to the rest offsets brings no gain.

\begin{table}[t]
\centering
\caption{\textbf{Offsets changed at test time on \pgrd.} MDE in cm on the 20 test clips per object, for the 10-epoch \ours trained from points with the material on the 64 smooth modes (\cref{tab:s_perspring}).}
\label{tab:s_state}
\setlength{\tabcolsep}{2.2pt}
\footnotesize
\begin{adjustbox}{max width=\linewidth}
\begin{tabular}{l ccccccc}
\toprule
Offsets at test time & Paper & Flag & Duster & Sloth & Teddy & Rope & Mean \\
\midrule
\textbf{refined} & \second{\abTETPaper} & \best{\abTETFlag} & \best{\abTETDuster} & \best{\abTETSloth} & \abTETTeddy & \best{\abTETRope} & \best{\abTETMean} \\
removed & \trOnlyPaper & \trOnlyFlag & \trOnlyDuster & \trOnlySloth & \best{\trOnlyTeddy} & \trOnlyRope & \trOnlyMean \\
of the preceding clip & \abSwapPaper & \abSwapFlag & \abSwapDuster & \abSwapSloth & \abSwapTeddy & \abSwapRope & \abSwapMean \\
permuted over springs & \abPermPaper & \abPermFlag & \second{\abPermDuster} & \abPermSloth & \best{\abPermTeddy} & \abPermRope & \abPermMean \\
material instead of rest & \abMatPaper & \abMatFlag & \abMatDuster & \abMatSloth & \best{\abMatTeddy} & \abMatRope & \abMatMean \\
material and rest & \best{\abMatRestPaper} & \second{\abMatRestFlag} & \second{\abMatRestDuster} & \second{\abMatRestSloth} & \abMatRestTeddy & \second{\abMatRestRope} & \second{\abMatRestMean} \\
\bottomrule
\end{tabular}
\end{adjustbox}
\end{table}

\section{Appearance}
\label{sec:s_appres}

\paragraph{Appearance under the same physics.}
\Cref{tab:s_app} compares appearances on the physics of \ours, from the same initial cells, with the same number of primitives and loss.
Render primitives repeat the pattern of copied rest lengths: fitted from 64 to 4096 steps, anisotropic Gaussians explain the fitted views better (first-frame PSNR from \fgGsLowFirstPSNR{} to \fgGsHighFirstPSNR{}\,dB), and their future IoU falls from \fgGsLowIoU{} to \fgGsHighIoU{}.
With the same 64 Adam steps, the foam reaches a future IoU of \fgFoamAdamIoU{}. The gates of the learned optimizer raise it to \fgFoamIoU{} with the same 64 steps, and the appearance law of the joint model to \fgFullIoU{}, at a future LPIPS of \fgFullLP{}.

\begin{table}[t]
\centering
\caption{\textbf{Appearance under the same physics} on \phystwin, official camera, from the same initial cells with the same number of primitives and loss, fitted with Adam unless stated. Future: every third future frame, scene means weighted by their official frame counts (\cref{tab:main} averages all frames; the last row is its model). A foam cell has \fgParamsFoam{} parameters and a Gaussian \fgParamsGs{}. Motion: rigid with the rotation of the support, or with the deformation gradient of the containing carrier tetrahedron ($F$), which scales the radius of a foam cell by $(\det F)^{1/3}$.}
\label{tab:s_app}
\setlength{\tabcolsep}{2.4pt}
\footnotesize
\begin{adjustbox}{max width=\linewidth}
\begin{tabular}{l c cc ccc}
\toprule
& & \multicolumn{2}{c}{First frame} & \multicolumn{3}{c}{Future} \\
\cmidrule(lr){3-4}\cmidrule(lr){5-7}
Appearance & Motion & IoU$\uparrow$ & PSNR$\uparrow$ & IoU$\uparrow$ & PSNR$\uparrow$ & LPIPS$\downarrow$ \\
\midrule
Gaussians, 64 steps & rigid & \fgGsLowFirstIoU & \fgGsLowFirstPSNR & \fgGsLowIoU & \fgGsLowPSNR & \fgGsLowLP \\
Gaussians, 4096 steps & rigid & \fgGsHighFirstIoU & \best{\fgGsHighFirstPSNR} & \fgGsHighIoU & \fgGsHighPSNR & \fgGsHighLP \\
Isotropic, 64 steps & rigid & \fgIsoLowFirstIoU & \fgIsoLowFirstPSNR & \fgIsoLowIoU & \fgIsoLowPSNR & \fgIsoLowLP \\
Gaussians, 64 steps & $F$ & -- & -- & \fgCageLowIoU & \fgCageLowPSNR & \fgCageLowLP \\
Gaussians, 4096 steps & $F$ & -- & -- & \fgCageHighIoU & \fgCageHighPSNR & \fgCageHighLP \\
\midrule
Foam, 64 steps & rigid & \fgFoamAdamFirstIoU & \fgFoamAdamFirstPSNR & \fgFoamAdamIoU & \fgFoamAdamPSNR & \fgFoamAdamLP \\
Foam, 64 steps & $F$ & -- & -- & \fgFoamDefIoU & \fgFoamDefPSNR & \fgFoamDefLP \\
Foam, 64 learned steps & rigid & \best{\fgFoamFirstIoU} & \second{\fgFoamFirstPSNR} & \second{\fgFoamIoU} & \second{\fgFoamPSNR} & \second{\fgFoamLP} \\
\textbf{+ appearance law} & rigid & \best{\fgFoamFirstIoU} & \second{\fgFoamFirstPSNR} & \best{\fgFullIoU} & \best{\fgFullPSNR} & \best{\fgFullLP} \\
\bottomrule
\end{tabular}
\end{adjustbox}
\end{table}

\paragraph{Protocol of \cref{tab:s_app}.}
Both representations start from the same initial cells at the first frame and keep their number of primitives, without densification or pruning.
The foam is the set of initial cells itself, and the Gaussians take their centers and colors and the standard initialization of 3D Gaussian splatting~\cite{kerbl20233dgs}, an isotropic scale equal to the mean distance to the three nearest points, an opacity of 0.1 and spherical harmonics of degree three whose degree grows every 1000 steps.
Both are fitted to the first-frame images of all supervision cameras with the loss of \cref{sec:s_appearance}.
The foam takes 64 steps of plain Adam (untrained gates) or of the learned optimizer.
The Gaussians take 64 or 4096 Adam steps with the learning rates of Gaussian splatting scaled by the best of $\{4, 16, 64\}$ and $\{1, 4\}$ for the two budgets, chosen by the final training loss, with the position rate decaying to 1\%.
After every step, Gaussian centers are projected to within the binding distance of their nearest physical node, exactly as the foam sites, so both representations stay bound to the same physics however long they are fitted.
The isotropic control keeps one scale per Gaussian and no orientation.
The $F$ binding embeds each Gaussian in the tetrahedron of the carrier (Delaunay tetrahedra of the nodes restricted to the object) that contains its center and moves it, and stretches its covariance to $F \Sigma F^{\top}$, with the deformation gradient $F$ of that element, as in~\cite{jiang2024vrgs,xie2024physgaussian}.
The rigid rule moves a primitive with the rotation and the center of its support and keeps its size.
Scaling a foam radius by $(\det F)^{1/3}$ with the same $F$, as in~\cite{nguyen2026powersim}, gives a future IoU of \fgFoamDefIoU{}, below the rigid rule of \cref{tab:s_app}.
Metrics follow the official \phystwin image evaluation, at the first frame and on every third future frame.

\begin{figure}[t]
\centering
\includegraphics[width=\linewidth]{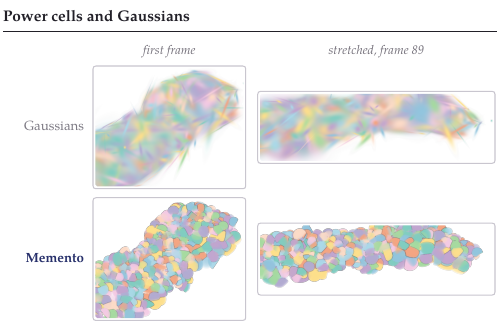}
\caption{\textbf{Cells fill, Gaussians overlap.} The arm of the sloth at the first frame and at frame 89 of a synthetic pull, at the same scale, one flat color per primitive. The Gaussians, fitted with 64 steps and carried rigidly by the nodes, overlap and keep their extent, so they smear and send needles across the stretched arm, while the power cells of \ours tile it.}
\label{fig:s_schematic}
\end{figure}

\paragraph{Coverage of a carried Gaussian.}
\Cref{fig:s_schematic} shows power cells and carried Gaussians on the sloth. Along the major axis of a Gaussian, let frame $t$ stretch the matter of its patch by $s$ relative to the first frame, read from the deformation gradient of the containing carrier tetrahedron. A Gaussian fitted to the patch keeps its first-frame extent and is carried rigidly, so along this axis it overlaps the patch in the fraction $\min(s,1/s)$ of their union. Neighboring Gaussians overlap, so the silhouette opens a gap only once the stretch exceeds their overlap margin, and where the patch is compressed, the Gaussians overhang the matter.

\begin{figure*}[t]
\centering
\includegraphics[width=\textwidth]{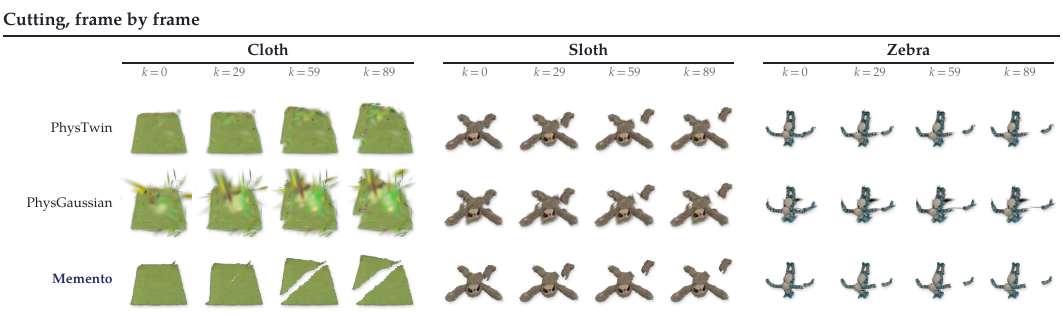}
\caption{\textbf{Deformations beyond the recordings, frame by frame.} A cloth, a sloth and a zebra of \phystwin, with one physics, one program and one first frame for each object, at frames $k = 0, 29, 59, 89$ of the program. One hand pulls and the springs across one plane break. The foam cells are recut by their neighbors at every frame, so the object opens a sharp crack, whereas Gaussians carried as in \phystwin keep the shapes they were fitted with and smear, and Gaussians stretched with the matter as in PhysGaussian~\cite{xie2024physgaussian} explode. Rows are named by the renderer of each method, all on the same physics.}
\label{fig:s_foam}
\end{figure*}

\paragraph{New controls (\cref{fig:s_foam} and \cref{fig:foam}).}
The identified physics of a \phystwin object is driven by a synthetic program of its hands instead of the recorded one. One hand holds, and the other pulls along the line from the center of the object through its grip over 90 frames. The springs that cross one plane perpendicular to this line are marked at the first frame, and all of them break once one of them is stretched beyond 1.08 times its rest length, a rule used only for the cut. Each primitive then follows only the support nodes on the same fragment as its nearest node, for foam and Gaussians alike, and all are fitted with the same 64 steps. In the twist, one hand turns a full revolution about the line between the hands, and in the squash each hand moves toward the other by 30\% of their distance, both over the same 90 frames and with no spring broken.

\section{The twin as a world model: protocol and results}
\label{sec:s_robot}

The task is that of DefFlow~\cite{singh2026defflow}: an object is to be shaped into a goal given as a point cloud, and the result is scored by its Chamfer and earth mover's distances to the goal.

\paragraph{Objects and hardware.}
Three new objects, one-, two- and three-dimensional: a rope of about 52\,cm, a towel of about $31{\times}26$\,cm and a plush bear of about 32\,cm with long limbs. A \rbArm{} arm with a parallel gripper works before three Intel RealSense RGB-D cameras (D455, D435i and L515), recorded at $848{\times}480$ and 30\,Hz. Image credits for the arm and the camera in \cref{fig:overview,fig:robot}: Wikimedia Commons, CC BY-SA 4.0 (``Franka Emika2'' by Ims, ``Intel Realsense depth camera D435'' by Marc Auledas). The object points of a frame are fused from the three cameras, with the gripper removed by its segmentation mask~\cite{ravi2025sam2}.

\paragraph{Actions.}
Every imagined or executed action has one form. The gripper closes on a point of the object, moves by $\Delta x, \Delta y \in [-15, 15]$\,cm along a smooth path that rises to between 2 and 25\,cm, in 1 to 3.5\,s, opens and withdraws, and the object settles for 1\,s. A random action draws the grasp point uniformly from the visible upper surface of the object and the other parameters uniformly from their ranges.

\paragraph{Recordings and world models.}
As on \pgrd, the recordings of an object are cut into clips of 4\,s, 50 for training and 20 held out (\cref{tab:s_play}). \ours is trained on the 50 clips from points with its recipe for the \pgrd benchmark (\cref{tab:s_variants}), the \pgrd model~\cite{patel2026pgrd} on the same clips with its released code and recipe, and \phystwin~\cite{jiang2025phystwin} with its released code on one recording, which is what it builds a twin from. The loop of \cref{sec:method_wm} scores colored points, not images, so on the robot a twin runs its physics alone: 1000 points keep the colors observed at the re-taken moment, and the foam is not rendered. Before an action, each twin takes the frames since the last release its own way. \ours registers its carrier to the fused points and re-takes the moment, with the material fixed. \pgrd receives the frames as the history of a new clip and copies its rest lengths from their first frame. \phystwin is initialized again from the last frame, with rest lengths copied from it, both as released.

\paragraph{Play and policy.}
Every twin plays and trains its own policy, and play involves no recording. All twins start from the same frame, in which the object lies at rest: \ours as its carrier, with the rest scale of its material and zero rest offsets, \phystwin and \pgrd from 1000 points sampled in it. An episode consists of one to three random actions, and its final state is the goal of each of them, by hindsight relabeling~\cite{andrychowicz2017her}. Every twin plays \rwEpisodes{} episodes per object. The policy network is our own, built on the open Point Transformer V3~\cite{wu2024ptv3}. Like DefFlow~\cite{singh2026defflow}, it predicts point flow toward a goal point cloud, here per action and on the points of the twin: it reads the points of the twin, each with its color and its displacement to its corresponding point in the registered goal. Per point, a head predicts its displacement at the end of the next action and a grasp logit, and a second head generates the table-plane move, the apex and the duration of the action by flow matching, conditioned on the features of the grasped point, so the move is that of the chosen grasp even when a goal needs several actions. One network is trained per object and twin, on the play of that twin, with the same architecture, loss and number of episodes. The goal is registered with the same registration for every twin, on its own points.

\paragraph{Imagination.}
Before every action, the policy of each twin proposes an action from the state of that twin. The twin then imagines $C{=}\rwK$ candidates, one action each, rolled out from the re-taken moment until 1\,s after the release. Half of them are the proposal itself and perturbations of its grasp point (standard deviation 1.5\,cm on the surface) and of its displacement (2\,cm). The other half follow a goal-directed rule: a grasp point from the object points with probability proportional to their distance to the goal, moved by the displacement to its nearest goal point with Gaussian noise of 4\,cm. The score of a candidate is the Chamfer distance of the imagined object points to the goal over position and color, a color difference of 1 counting as \rwColorW{}. Outcome and goal are both 3D points, so the score needs no training. Matter that an action does not move lies where it lay for every candidate, so the candidates are ranked by what this action moves. How several actions reach a goal is left to the policy. The robot executes the best candidate and looks again. Without the policy, all $C$ candidates follow the rule. Policy only: the proposal is executed without imagination. Goal-directed rule only: one candidate of the rule is executed without imagination. Both take up to three actions, like every other condition. Per action, registration (on the CPU) and re-taking the moment take 7.4\,s and the $C$ rollouts 2.4\,s on one RTX~5090, on average over the three objects.

\paragraph{Trials and metrics.}
The goals are recorded separately and used in no training: the object is laid out by hand, undergoes one to three random actions and rests, and the first and the last frame are the start and the goal. Each object has \rwGoalsObj{} goals, and a trial allows up to three actions from the restored start. The seven conditions of \cref{tab:robot} run on every goal, so all comparisons are paired. Without re-taking the moment, \ours registers its carrier to the fused points as before and keeps zero rest offsets. After the last action, the fused object points, reduced to 2048 by farthest point sampling, are compared with those of the goal: the Chamfer distance (CD, the sum of the two directed mean nearest-point distances, as on \pgrd) and the earth mover's distance (EMD), in cm, and success when the CD is below \rwSuccThr{}, a threshold fixed before the trials. The imagination error of an executed action is the CD between the object points its twin imagined for it and the observed ones, 1\,s after the release.

\begin{table}[t]
\centering
\caption{\textbf{Before the robot.} Each twin predicts the twenty held-out clips per object from their first frames and the recorded gripper (cm, mean over the three objects): MDE of the tracked points and CD, both directions summed.}
\label{tab:s_play}
\footnotesize
\setlength{\tabcolsep}{4pt}
\begin{adjustbox}{max width=\linewidth}
\begin{tabular}{l cc}
\toprule
World model & MDE$\downarrow$ & CD$\downarrow$ \\
\midrule
\phystwin & \hoMDEPT & \hoCDPT \\
\pgrd & \hoMDEPG & \hoCDPG \\
\ours, offsets not re-taken & \second{\hoMDENoMom} & \second{\hoCDNoMom} \\
\textbf{\ours} & \best{\hoMDEOurs} & \best{\hoCDOurs} \\
\bottomrule
\end{tabular}
\end{adjustbox}
\end{table}

\section{Design decisions}
\label{sec:s_choices}

\begin{figure}[t]
\centering
\includegraphics[width=\linewidth]{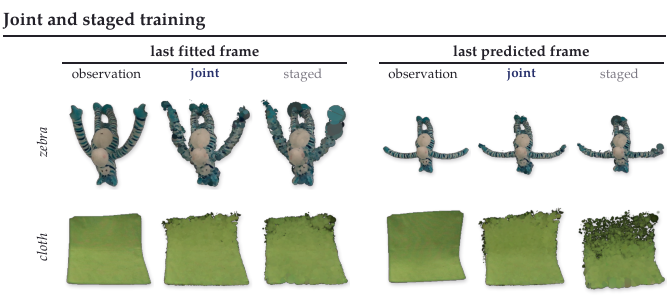}
\caption{\textbf{Cell size before and after freezing the physics.} \phystwin scenes at their last fitted and last predicted frame, rendered by a joint model after 40 epochs (Joint) and, on its frozen physics, after 110 epochs of appearance training (Staged), more than this joint model received. On the frozen physics the appearance law inflates cells into discs that cover matter in the wrong place, and the lifted cloth falls apart into scattered cells. Trained jointly, the simulator moves the matter instead.}
\label{fig:s_staged}
\end{figure}

\begin{figure}[t]
\centering
\includegraphics[width=\linewidth]{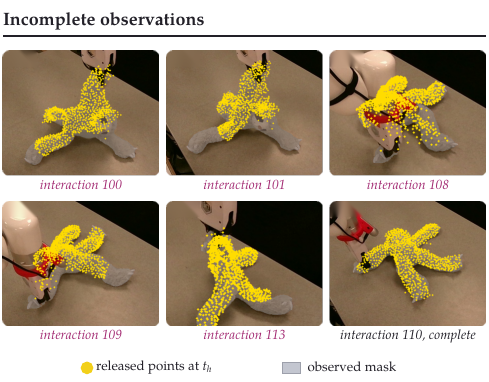}
\caption{\textbf{Incomplete observations on the \pgrd sloth.} Released points at $t_h$ (yellow) over the observed mask in camera 1. In five of the 20 test interactions (0100, 0101, 0108, 0109, 0113) a limb lying on the table has no points at $t_h$. The registered carrier still contains the limb, but the initial look has no cells there. Interaction 0110 is a complete example.}
\label{fig:s_gaps}
\end{figure}

\paragraph{Local term of the shared material on \pgrd.}
The \pgrd models of the paper identify the local term of \cref{eq:material} per spring, as on \phystwin. Held on the 64 smoothest modes of the carrier graph instead, 64 numbers per field, with every other setting of \cref{tab:s_reference} unchanged, it raises the mean MDE from \psMean{} to \abTETMean{}\,cm and the EMD from \psEMD{} to \prov{1.09}\,cm, on five of the six objects and on \psClips{} of the 120 test clips (\cref{tab:s_perspring}). The material that interactions share holds detail as well.

\begin{table}[t]
\centering
\caption{\textbf{Local term of the shared material on \pgrd} (MDE in cm, physics from points, 10 epochs).}
\label{tab:s_perspring}
\footnotesize
\setlength{\tabcolsep}{3pt}
\begin{adjustbox}{max width=\linewidth}
\begin{tabular}{@{}l cccccc c@{}}
\toprule
Local term & Paper & Flag & Duster & Sloth & Teddy & Rope & Mean \\
\midrule
\textbf{Per spring} & \best{\psPaper} & \best{\psFlag} & \best{\psDuster} & \best{\psSloth} & \psTeddy & \best{\psRope} & \best{\psMean} \\
64 smooth modes & \abTETPaper & \abTETFlag & \abTETDuster & \abTETSloth & \best{\abTETTeddy} & \abTETRope & \abTETMean \\
\bottomrule
\end{tabular}
\end{adjustbox}
\end{table}

\paragraph{Per-spring identification on \phystwin.}
\phystwin scores a twin on the interaction it was identified on, so the twin observes the whole reconstruction segment of the scored interaction, no material is shared across interactions, and \ours fits rest lengths and stiffness together, per spring, to all reconstruction frames.

\paragraph{Joint versus staged training.}
Training in two stages, the physics from tracked points and then the appearance on the frozen physics, is the alternative to joint training.
At equal epochs the staged physics matches the joint one in future CD on \phystwin and tracks better (\cref{tab:s_joint}; on \pgrd, \psMeanTTT{} against \pgMeanMDE{}\,cm), but its appearance law learns to inflate cells into blurred discs that cover misplaced matter.
We therefore train jointly on both benchmarks, for 300 epochs on \phystwin and 10 on \pgrd.
\Cref{fig:s_staged} shows the effect of freezing: a joint model after 40 epochs, and the same model after 110 more epochs of appearance training alone on its frozen physics.

\section{Incomplete observations}
\label{sec:s_failures}

This section concerns the two sloth entries of \cref{tab:s_pgrdimg} that \ours does not lead. The carrier is built from the benchmark's point clouds.
On the sloth, a limb lying flat on the table is missing from the released points of five test interactions (\cref{fig:s_gaps}). The carrier of \ours contains the limb and simulates it, placed by the registration, but the initial look is built from the observed surface, so the limb is not rendered and its silhouette is missing from the prediction.

\end{document}